\pdfoutput=1
\documentclass{article}

\PassOptionsToPackage{numbers,compress}{natbib}
\usepackage[dblblindworkshop,final]{neurips_2026}
\workshoptitle{Managing Agents that Manage Agents:
  Workshop on Responsible Use of Meta-Agents}

\newif\ifmetaagents\metaagentstrue
\newif\ifiab
\newif\ifshort
\newif\iftemplatelayout

\usepackage[utf8]{inputenc}
\usepackage[T1]{fontenc}
\usepackage{hyperref}
\usepackage{url}
\usepackage{booktabs}
\usepackage{amsfonts}
\usepackage{amsmath}
\usepackage{amssymb}
\usepackage{nicefrac}
\usepackage{microtype}
\usepackage{xcolor}
\usepackage{graphicx}
\usepackage{float}
\usepackage{wrapfig}
\usepackage{placeins}
\usepackage{multirow}
\usepackage{enumitem}
\usepackage{bbm}
\usepackage{alltt}
\usepackage{subcaption}
\iftemplatelayout\else
\fi

\providecommand{\mainfigwidth}{0.92\textwidth}
\providecommand{\hypergraphfigwidth}{0.99\textwidth}

\newcommand{\metaevalref}[1]{\ifshort Appendix~\ref{#1}\else Section~\ref{#1}\fi}
\newcommand{\metaevalS}[1]{\ifshort Appendix~\ref{#1}\else\S\ref{#1}\fi}

\newcommand{\alphaEvolveErdos}{0.380924}

\newcommand{\bestRootErdos}{0.381955}

\newif\ifanonymousnames
\anonymousnamesfalse
\ifanonymousnames
  \newcommand{\sysname}{\textsc{Anon-System}}
  \newcommand{\pkgname}{\textsc{Anon-Toolkit}}
\else
  \newcommand{\sysname}{\textsc{nanodiscover}}
  \newcommand{\pkgname}{\textsc{ADSInspector}}
\fi

\newcommand{\nonstrictMean}{0.380956394}
\newcommand{\strictMean}{0.380949960}
\newcommand{\baselineMean}{0.380915524}
\newcommand{\ancestorMean}{0.380913322}
\newcommand{\todoMean}{0.380927828}
\newcommand{\tttdRef}{0.380932}

\newcommand{\baseAncRRrate}{0.58\%}
\newcommand{\baseNonRRrate}{1.29\%}
\newcommand{\basePGNSrate}{73.56\%}
\newcommand{\ancAncRRrate}{0.22\%}
\newcommand{\ancNonRRrate}{0.82\%}
\newcommand{\ancPGNSrate}{65.41\%}
\newcommand{\todoAncRRrate}{4.48\%}
\newcommand{\todoNonRRrate}{2.18\%}
\newcommand{\todoPGNSrate}{74.29\%}

\newcommand{\querySampleRate}{25\%}

\newcommand{\baseLocPooled}{0.660\%}
\newcommand{\basePessPooled}{1.980\%}
\newcommand{\ancLocPooled}{0.213\%}
\newcommand{\ancPessPooled}{0.999\%}
\newcommand{\todoLocPooled}{4.615\%}
\newcommand{\todoPessPooled}{6.020\%}

\newcommand{\baseNonRRpessCurve}{1.74\%}
\newcommand{\ancPessCurve}{1.04\%}
\newcommand{\todoPessCurve}{5.81\%}
\newcommand{\strictPessCurve}{0.14\%}
\newcommand{\strictLocPooled}{0.130\%}
\newcommand{\strictPessPooled}{0.142\%}

\newcommand{\nonstrictFail}{65.4\%}
\newcommand{\strictFail}{55.8\%}
\newcommand{\baselineFail}{57.4\%}
\newcommand{\ancestorFail}{46.3\%}
\newcommand{\todoFail}{53.5\%}

\newcommand{\pgnsPessN}{32{,}638}
\newcommand{\pgnsPessStrictLoc}{56.5}   \newcommand{\pgnsPessStrictPes}{87.8}
\newcommand{\pgnsPessBaseLoc}{74.4}     \newcommand{\pgnsPessBasePes}{96.1}
\newcommand{\pgnsPessAncLoc}{65.3}      \newcommand{\pgnsPessAncPes}{95.0}
\newcommand{\pgnsPessTodoLoc}{74.8}     \newcommand{\pgnsPessTodoPes}{79.9}
\newcommand{\pgnsPessShiftStrict}{+31.3} \newcommand{\pgnsPessShiftBase}{+21.8}
\newcommand{\pgnsPessShiftAnc}{+29.7}   \newcommand{\pgnsPessShiftTodo}{+5.1}
\newcommand{\pgnsPessRenderBound}{98.8} \newcommand{\pgnsPessShown}{1.63}
\newcommand{\pgnsPessMcNemar}{5{,}641}

\newcommand{\ancSpeedup}{28\%}
\newcommand{\ancReachN}{18{,}432}
\newcommand{\baseReachN}{25{,}600}
\newcommand{\ancSpeedupRef}{30\%}

\newcommand{\ancGenPerSol}{0.92}    \newcommand{\ancFlopsPerSol}{1.27}
\newcommand{\todoGenPerSol}{1.16}   \newcommand{\todoFlopsPerSol}{2.14}
\newcommand{\ancGenAtReach}{0.67}   \newcommand{\ancFlopsAtReach}{0.91}
\newcommand{\ancGenAtRef}{0.68}     \newcommand{\ancFlopsAtRef}{0.86}

\title{Search Pathology Diagnosis for Automated Discovery}

\author{%
  Alistair Cheong Liang Chuen$^{1}$\thanks{Equal contribution.}\quad
  Zerui Chen$^{2}$\footnotemark[1]\quad
  Soham Raychaudhuri$^{1}$\\
  \textbf{Seungone Kim$^{1}$}\quad
  \textbf{Young-Jun Lee$^{3}$}\quad
  \textbf{Dongyeop Kang$^{3}$}\\
  $^{1}$Carnegie Mellon University\quad
  $^{2}$University of Cambridge\quad
  $^{3}$University of Minnesota\\
  \texttt{acheong@andrew.cmu.edu}, \texttt{zc402@cam.ac.uk}
}

\begin{document}

\maketitle

\begin{abstract}
Automated Discovery Systems (ADSes) search for solution artifacts that optimize a task-specific metric.
They are usually compared on the score of their best artifact, which reveals little about pathologies in the search.
Reading the search trace can motivate targeted fixes and explain whether a change helped.
We therefore introduce the \emph{provenance hypergraph}, a system-agnostic abstraction for ADS search traces. A node is a generated solution; a directed hyperedge points from a \emph{set} of prior solutions to the new solution they could have influenced.
On this hypergraph, we define detectors that locate and count two search pathologies: \emph{redundant rediscovery} (RR), an exploration failure, and \emph{poorly grounded next steps} (PGNS), an exploitation failure.
We release five meta-evaluation datasets for grading detector implementations, and \sysname{}, an open re-implementation of TTT-Discover.
On the Erd\H{o}s minimum overlap problem, the detector readings helped us design a memory intervention that reaches the baseline's final score with \ancSpeedup{} fewer solutions on the mean curve of three runs, and diagnose a second intervention that failed.
\end{abstract}

\section{Introduction}
\label{sec:intro}

The rapid advancement of large language model (LLM) capabilities has fueled increasing interest in building systems that discover new knowledge with minimal human supervision. A common kind of system relies on an external party to define the problem by providing a solution space, an evaluator that scores candidate solutions, and optionally a set of starting solutions. Then, the system iteratively proposes candidates, evaluates them, and retains some in an archive that informs later proposals. We call such systems \emph{Automated Discovery Systems} (ADSes).      

ADSes typically pair one or more proposer LLMs with an evolving archive and a harness that guides the search.
They have advanced the frontier in several domains
\citep{funsearch,alphaevolve,shinkaevolve}.
Some freeze the proposer and adapt only the harness \citep{adaevolve,evox,metaharness,lee2026evoduet}; others train the proposer during the search itself \citep{thetaevolve,tttdiscover}, or before it on search trajectories from many tasks \citep{lee2026eft}. Another line of work searches over more complex solution objects (e.g., agents), and has those objects improve themselves, by self-editing \citep{darwingodel,huxleygodel,hyperagents} or by recursively stacking meta-layers \citep{kim2026metan}. The harness can also be a coding agent that runs the loop directly \citep{autoresearch}.

It is important that ADS creators have an effective way to choose among these designs, because running an ADS is expensive and we want maximum performance for the least resources. Yet, ADSes are usually compared on the score of their best artifact \citep{yang2026efficiency,gupta2026harness}. 
While the best artifact is what a user of an ADS ultimately wants, its score alone does not reveal much about whether the search was done wisely.
Analyzing the search trace alongside the score can reveal pathologies that motivate a targeted change to the system, or retrospectively explain why a change worked or did not.

Prior work has made the same observation \citep{yang2026efficiency,pelleriti2026evolve}, but it does not provide a reusable toolkit for studying ADS search traces (e.g., an abstraction general enough to describe traces from ADSes with different designs, detectors that localize search pathologies, and a procedure to measure how robust those detectors are). Thus, we created such a toolkit and applied it to a real system.

\begin{figure}[t]
  \centering
  \includegraphics[width=\mainfigwidth]{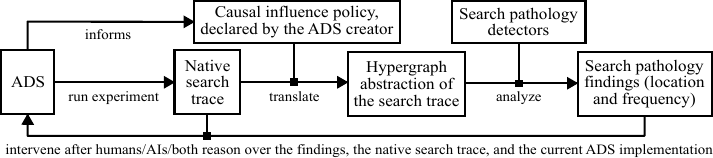}
  \caption{A loop from trace to intervention. A native trace is translated into a provenance hypergraph under a declared influence policy. Detectors evaluate the hypergraph and report where and how frequently pathologies occur. These findings, the trace, and the system's implementation motivate an intervention. The same reading can also retrospectively explain why a change helped or did not.}
  \label{fig:loop}
\end{figure}

\paragraph{Contributions.}
\begin{enumerate}
  \item We introduce the \textbf{provenance hypergraph}, a system-agnostic abstraction of ADS search traces. It uses a causal influence policy declared by the ADS creator to track the flow of information through the search (Section~\ref{sec:hypergraph}).
  \item On this hypergraph, we define \textbf{detectors} for two search pathologies: \textbf{redundant rediscovery} (RR), an exploration failure that we score using ancestor and non-ancestor scopes, and \textbf{poorly grounded next steps} (PGNS), an exploitation failure. Each detector reports where and how often its pathology occurs (Section~\ref{sec:detectors}).
  \item We conduct a \textbf{case study} on the Erd\H{o}s minimum overlap problem using \sysname{}, our open-source re-implementation of TTT-Discover~\citep{tttdiscover}. The detector readings helped to design a memory intervention that reaches the baseline's final score with \ancSpeedup{} fewer solutions on the mean curve, and diagnose a second intervention that did not work (Section~\ref{sec:case}).
  \item We release five \textbf{meta-evaluation datasets} with silver labels for grading of detector implementations; they selected the implementations used in the case study (\metaevalref{sec:metaeval}).
  \item \textbf{\sysname{}} replaces TTT-Discover's Tinker dependency (about \$500 per problem) with local inference and training, and is released openly.\footnote{\url{https://github.com/cheongalc/nanodiscover}} 
\end{enumerate}

The abstraction, detectors and datasets are released as \textbf{\pkgname{}}, an ADS-agnostic Python package for interpreting ADS search traces.\footnote{\url{https://github.com/adsinspector}}
\section{Related Work}
\label{sec:related}

ADSes are typically compared on the score of their best artifact \citep{yang2026efficiency, gupta2026harness}. Improvements to ADSes (e.g., to the harness, or to the proposer via test-time training) \citep{funsearch,alphaevolve,reevo,hsevo,adaevolve,evox,thetaevolve,helix,tttdiscover} tend to be justified in a similar manner. However, the final score reveals little about pathologies in the search, so a smaller body of work reads the search trace at various depths. \citet{yang2026efficiency} summarize the curve of best score against solutions generated into efficiency measures. This shows whether a search stagnated, but not why. A second group goes deeper to analyze the semantic content of solutions by embedding the archive and reporting the entropy of its clusters \citep{hsevo}, or scoring each solution by its distance to the nearest earlier one \citep{zhang2026optimizer}. Both can detect mode collapse, but they treat the archive as an unordered set. This ignores that the ADS's mechanics impose structure on how the archive is populated, so it overlooks an important source of clues. A third group solves this problem by defining structures to model search traces, such as graphs whose edges link each program to the programs derived from it \citep{vanstein2025ceg, liu2025landscape}, or a trace schema with parent-child edges labeled by the operator that produced the child \citep{pelleriti2026evolve}. Yet, these structures derive their edges from whatever the ADS logged, so an edge means something different on every ADS. Moreover, a pairwise edge cannot represent a solution generated from several parents at once. Thus, we give each generation attempt a set-valued tail, and require whoever is analyzing the trace to declare a causal influence policy so that they are clear on what an edge means (Section~\ref{sec:hypergraph}). Appendix~\ref{app:related} contains further discussion.
\section{The Provenance Hypergraph}
\label{sec:hypergraph}

ADSes vary widely in their designs and trace formats. We therefore define the \emph{provenance hypergraph}, a system-agnostic abstraction of an ADS trace which the detectors of Section~\ref{sec:detectors} operate on. Appendix~\ref{app:example_hypergraph} walks through a small hypergraph built from one of our runs on the Erd\H{o}s minimum overlap problem (abbrev. Erd\H{o}s). A \emph{node} represents a generated solution object. We scope to the case where each solution object is a single program scored by a task-specific evaluator. This covers tasks where the ADS must generate a program that outputs some deliverable (e.g. a mathematical construction), and tasks where the generated program is itself the deliverable (e.g. a GPU kernel). See Appendix~\ref{app:hypergraph_solution_object} for why we made this decision. A directed \emph{hyperedge} represents an attempt by the ADS to generate a solution. Its head is the solution produced, and its tail is the set of earlier solutions whose content could have influenced that new solution. The tail is a set because some ADSes condition each generation on several earlier solutions at once \citep{alphaevolve,openevolve}, and we model each generation attempt as one hyperedge rather than splitting it into pairwise edges, so that a detector for poorly grounded next steps (Section~\ref{sec:detectors}) has a single object to grade (Appendix~\ref{app:hypergraph_tail}).

To decide what a hyperedge corresponds to in an ADS's native search trace, and which earlier solutions enter its tail, we require whoever translates that trace into a hypergraph to declare a \emph{causal influence policy}. This is because no rule can track causal influence exactly. Influence can travel through context windows, shared memory, and model weights, and taken to the limit every earlier solution influences every later one. This forces a trade-off. A \textbf{pessimistic} policy admits every strictly earlier solution and maximizes causal recall, but its tails grow to the whole archive, so a finding cannot be localized as effectively. Meanwhile, a \textbf{regular} policy intentionally omits some influence, but still meaningfully tracks the ADS's mechanics, so its tails stay small and the detectors have better resolution. We use a regular policy for our case study and repeat the analysis under a pessimistic policy in Appendix~\ref{app:pessimistic}.

\begin{figure}[t]
  \centering
  \includegraphics[width=\hypergraphfigwidth]{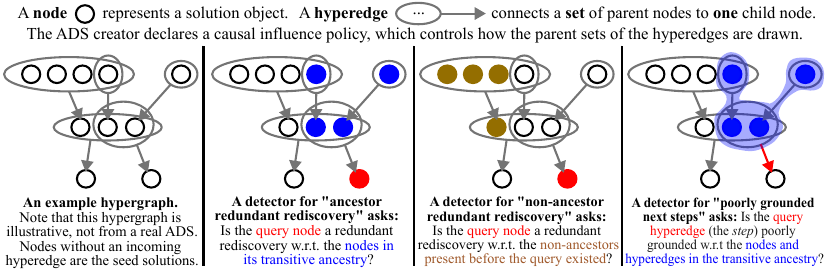}
  \caption{Illustration of the provenance hypergraph and the search pathology detectors under study. Redundant rediscovery
    asks if a query node has reinvented what the search already found in some reference set of existing nodes. Poorly grounded next steps asks if a
    query hyperedge is a logical continuation of the information that could have influenced it.}
  \label{fig:hypergraph}
\end{figure}

\section{Two Detectors on the Hypergraph}
\label{sec:detectors}

On this hypergraph, we define detectors for two search pathologies: \textbf{redundant rediscovery (RR)}, an exploration failure, and \textbf{poorly grounded next steps (PGNS)}, an exploitation failure (Figure~\ref{fig:hypergraph}).

\subsection{Redundant rediscovery (RR)}

We loosely define RR as follows. Let a solution object (the \textit{query}) be a redundant rediscovery with respect to some \textit{reference set} of other solutions, if the query reinvents what the search has already found in that reference set. See Appendix~\ref{app:pathology_clarification_defs} for further elaboration on the definition and its operationalization, and Appendix~\ref{app:example_rr} for qualitative examples. Let an \textbf{RR detector} be a function of the family $\mathrm{RR}\bigl(q,\; S,\; [\ast]\bigr) \longrightarrow \mathbb{R}$, where $q$ is a query node, $S$ is the reference set containing other nodes, and $[\ast]$ represents optional calibration parameters. The codomain is $\mathbb{R}$, allowing both continuous and binary output.

\paragraph{Ancestor vs. non-ancestor reference sets.} We studied two ways of choosing the reference set $S$ given a query $q$. Note that for all subsequent definitions, we further assume that $q$ and $S$ came from the subset of hypergraph nodes that have an evaluator-assigned score. See Appendix~\ref{app:tools_why} for more details. In the first way, $S$ is all of \textbf{$q$'s transitive ancestors}. Then, RR implies that the ADS is not learning from past experiences that should have influenced $q$. In the second way, $S$ is $q$'s \textbf{non-ancestors} (nodes that existed prior to $q$ in the hypergraph, minus $q$'s transitive ancestors). RR among non-ancestors implies that disjoint lineages are independently converging to the same solution, which may indicate inefficient exploration.

\paragraph{Existential RR detectors.} These detectors ask if $S$ contains a solution that is ``too similar'' to $q$. Let $\operatorname{RR}^e_{\operatorname{sim}}\bigl(q,\; S,\; [\theta]\bigr) = \max \bigl( \{ \mathbbm1 [\operatorname{sim}(q, s) \ge \theta] \mid s \in S \} \bigr)$ where $\operatorname{sim}(q, s) \in \mathbb R$ is a similarity measure and $\theta$ is a fixed threshold for ``too similar''. We evaluated three classes of similarity measures. (1) Cosine similarity of code embeddings, denoted as $\operatorname{cos}$. (2) A modification of $\operatorname{cos}$, with a penalty when the pair has identical abstract syntax tree skeletons, but slightly different node contents. We denote this as $\operatorname{cos_{\mathrm{ast}}}$. (3) A binary LLM verdict, denoted as $\operatorname{llm}$. For each similarity measure, we evaluate both the ancestor and non-ancestor versions of that existential RR detector. See Appendix~\ref{app:tools_sim_measures} for the details.

\paragraph{Calibrated-waste RR detectors.} These detectors ask how \emph{unusually close and unimproved} $q$ is with respect to $S$: $\mathrm{RR}^c_{\Phi,\operatorname{sim}}\bigl(q,\; S,\; [\varepsilon,\tau]\bigr) = \Phi\bigl(\{\, \sigma_{\operatorname{sim}, \varepsilon}(q,s) \mid s \in S \,\}\bigr)$ where $\Phi$ aggregates the pairwise contributions $\sigma_{\operatorname{sim},\varepsilon}(q, s) \in [0, 1]$ of query $q$ against the references $S$ into a value in $[0,1]$. The continuous score may be binarized into a verdict against a chosen threshold: $\mathrm{RR}^c \ge \tau$. The pairwise contribution $\sigma_{\operatorname{sim},\varepsilon}(q, s)$ is zero unless $q$ fails to improve on $s$ by more than $\varepsilon$, otherwise it is the rank of $s$ among all of $q$'s references by $\operatorname{sim}$, scaled to $[0,1]$ with the closest reference near 1. Ranking instead of thresholding lets a cosine and an $\operatorname{llm}$ verdict enter the same detector, with closeness judged against $q$'s own archive (Appendix~\ref{app:tools_rrc}).
 Thus the design space of $\operatorname{RR}^c$ is defined by the product between $\Phi \in \{ \max, \operatorname{mean} \}$ and the similarity measure $\operatorname{sim} \in \{ \cos, \cos_{\mathrm{ast}}, \operatorname{llm} \}$, which yields six variants. Unlike $\theta$, the calibration parameters $\varepsilon$ (non-improvement threshold) and $\tau$ (decision threshold) are fitted per task by end-to-end RR meta-evaluations (\metaevalref{sec:metaeval}).

\paragraph{Strategies to increase scalability.} An $\operatorname{llm}$ verdict costs one complete generation by the LLM per pair, so it is impractical to compute exhaustively over the non-ancestor reference sets with sizes on the order of $10^4$ nodes. Therefore, we choose a tiered strategy balancing recall with efficiency: the $\cos_{\mathrm{ast}}$-ranked head of the non-ancestor set is judged in full up to a cap, and the rest is sampled uniformly in similarity bands. $\mathrm{RR}^{c}$ is then estimated over the tiers by Horvitz--Thompson \citep{horvitz1952generalization}. In contrast $\mathrm{RR}^{e}$ returns 1 on any positive verdict, 0 only when the sample bounds the probability of a missed witness below 0.05, and \emph{undetermined} otherwise. For additional details see Appendix~\ref{app:budgeted_llm}.

\subsection{Poorly grounded next steps (PGNS)}

PGNS asks whether a generation attempt made sense given what the search knew when it took it. Where RR grades a node, PGNS grades a \emph{hyperedge}. Let a \textbf{PGNS detector} be a function of the family $\mathrm{PGNS}\bigl(e,\; A(e),\; [\ast]\bigr) \longrightarrow \mathbb{R}$, where $e$ is a query hyperedge, $A(e)$ is the reference history it is judged against, and $[\ast]$ represents optional calibration parameters. The output is a real value that quantifies how poorly grounded the step is, where higher is more pathological, and a threshold may subsequently be applied to obtain a binary verdict. Unlike RR, the reference set is not a choice. A step can only be grounded in history the search actually had (there is no analogue of non-ancestors in RR), so $A(e)$ is always the ancestral sub-hypergraph of $e$: the transitive ancestors of its tail under the declared influence policy (Section~\ref{sec:hypergraph}). Here $e$ ranges over every hyperedge that carries the reasoning the ADS recorded while proposing it, including those whose heads failed evaluation, since a well-motivated step can still crash due to poor implementation. Only hyperedges from the seeds, which have no history to be grounded in, are excluded. We study one family of PGNS detectors.

\paragraph{LLM-judge PGNS detectors.} These detectors render the history leading up to the query as text, and ask an LLM judge for a binary verdict: $\operatorname{PGNS}_{\operatorname{view},\operatorname{llm}}\bigl(e,\; A(e),\; [k]\bigr) = \operatorname{llm}\bigl(\operatorname{view}(e, A(e))\bigr)$ where $\operatorname{view}(e, A(e)) \to \text{text}$ is a deterministic rendering of the query and its history, $\operatorname{llm}(\cdot) \in \{0, 1\}$ is the verdict of the LLM judge ($1$ means poorly grounded), and $k$ is the number of independent judge draws, the verdict being their majority vote ($k=1$ unless stated). The deterministic rendering operator renders the history at different granularities, which form the design space of $\operatorname{PGNS}$: the solution view $\operatorname{sol} \in \{ \operatorname{code}, \operatorname{score} \}$ (either the node's verbatim code alongside its score, or the score alone), and the transition view $\operatorname{tr} \in \{ \operatorname{top}, \operatorname{cot} \}$ (either the edge endpoints only, or with the verbatim reasoning included), which yields four views, $\operatorname{view} = (\operatorname{sol}, \operatorname{tr})$. Each view can be driven by any judge $\operatorname{llm}$, and all views share the same linearization of $A(e)$, which is a post-order walk that follows the nodes' creation order. For the full rendering template, see Appendix~\ref{app:pgns}. Briefly, the judge's rubric is as follows: A step is grounded if the judge can name the entries in the history that make the move worth trying now. A step is poorly grounded if the history does not warrant it, either because it ignores the apparent trajectory or it commits to a move that cannot be justified by the trajectory. See Appendix~\ref{app:pgns} for the full rubric, and Appendix~\ref{app:example_pgns} for qualitative PGNS examples.
\section{Case Study: \sysname{} on the Erd\H{o}s Minimum Overlap Problem}
\label{sec:case}

\begin{figure}[H]
  \centering
  \includegraphics[width=\mainfigwidth]{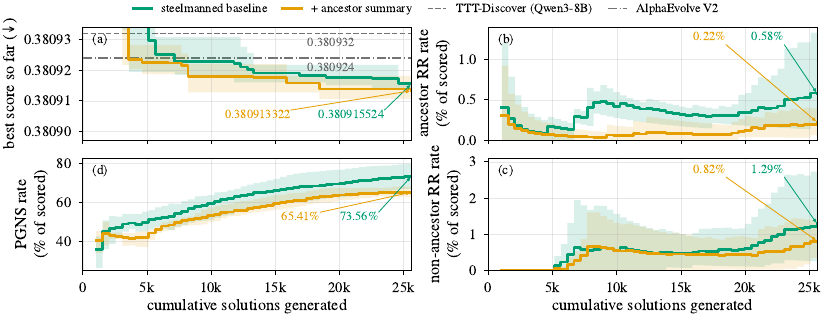}
  \caption{Main result. Ancestor-summary memory against the baseline on the
    Erd\H{o}s minimum overlap problem, three replicates per condition. (a) best score
    reached against cumulative solutions generated; (b) and (c) the share of scored
    solutions flagged as rediscoveries against ancestor and non-ancestor
    reference sets; (d) the share whose creating step was judged poorly grounded. Thick
    lines are condition means and bands are the min--max over replicates. Lower is
    better in every panel.}
  \label{fig:results}
\end{figure}

We ran the loop in Figure~\ref{fig:loop} to improve \sysname{} on the Erd\H{o}s task. Ancestor-summary memory, an intervention that the detector readings helped to design, reached the baseline's final score with \ancSpeedup{} fewer solutions on the mean curve (Figure~\ref{fig:results}, Section~\ref{sec:main_result}). A second intervention stacked on it made every reading worse, and we diagnose the failure in Section~\ref{sec:negative_result}.

\paragraph{Setup.} We chose to study TTT-Discover \citep{tttdiscover} because it can elicit strong performance from small models like Qwen3-8B \citep{qwen3}, and because each run evaluates about 25,000 solutions, far too many to analyze by hand. We selected the Erd\H{o}s task, unchanged from TTT-Discover, where the ADS searches for a construction that minimizes a score. TTT-Discover depends on the Tinker API (\textasciitilde \$500 per problem), so we re-implemented it as \sysname{}, which runs local inference and training, and released it openly. We ran it in \emph{strict} mode, where a child produces its construction from scratch, so the solution object is the program (Appendix~\ref{app:nanodiscover}). Appendix~\ref{app:results_mathsuite} reports \sysname{} against results published by TTT-Discover on five mathematics tasks.

\paragraph{The intervention ladder.} We steelmanned the baseline by correcting chat templating for Qwen3-8B, starting every condition from the same eight root programs authored by Qwen3-8B under a fixed rejection sampler, calibrating token budgets so they rarely bind, and replacing the released sampler's newest-first selection with a revisit variant that keeps the whole archive selectable (Appendix~\ref{app:runs_baseline}). Two interventions were stacked on it, each motivated partly by the detector readings. \textbf{Ancestor-summary memory} is retrospective: after each solution, the ADS summarizes what changed, and a summarizer compresses the lineage (parent plus up to eight ancestors) into a block that later rollouts read. \textbf{To-do list planning} is prospective: after each solution, the ADS writes three to eight future directions. When a solution is selected later for expansion, eight rollouts are spawned per direction, and a faithfulness check then records whether each followed its direction (Appendices~\ref{app:runs_ancestor} and~\ref{app:runs_todo}).

\paragraph{Analysis protocol.} Every hypergraph was built using the same regular influence policy: a node influences a child if its solution-derived content entered the context window of the rollout that produced the child (full wording in Appendix~\ref{app:runs_analysis}). The detectors used were $\mathrm{RR}^{c}_{\max,\operatorname{llm}}$, powered by Qwen3.5-9B, and $\operatorname{PGNS}_{(\mathrm{code},\mathrm{top})}$, powered by Qwen3.8-27B, chosen by the meta-evaluations of \metaevalref{sec:metaeval}. All detectors were run on the same uniform \querySampleRate{} sample, drawn from scored solutions only, and each rate is the share of that sample flagged. See Appendix~\ref{app:tools_why} for why only scored solutions were sampled. See Appendix~\ref{app:results_failurerates} for each experimental condition's failure rate and the effect of excluding failed rollouts. The ancestor scope was judged in full and is exact for the sampled queries; the non-ancestor scope was judged in full only for references highly similar to the query and sampled elsewhere, so it is a lower bound. Detector readings were plotted against cumulative solutions generated, which is the sampling budget that TTT-Discover also uses for comparison. This counts evaluator calls, not the language-model calls that the interventions add to each solution (Appendix~\ref{app:results_compute}). Due to evaluation hardware differences, the TTT-Discover value in Figure~\ref{fig:results} is a reference, not a baseline (Appendix~\ref{app:runs_hardware}).

\subsection{Main result: ancestor-summary memory}
\label{sec:main_result}

\begin{wrapfigure}{r}{6.0cm}
  \vspace{-\baselineskip}
  \centering
  \includegraphics[width=5.7cm]{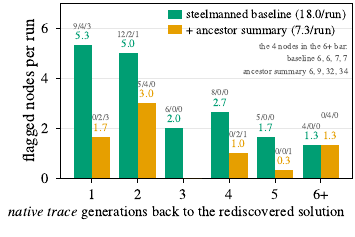}
  \caption{How far back rediscovery reaches. For each flagged node, the generation gap
    to the ancestor it rediscovered, or the one attaining its $\mathrm{RR}^c$ score where it
    rediscovered several. Bars are means over three runs, with the individual run
    counts printed above them.}
  \label{fig:hop-distance}
  \vspace{-\baselineskip}
\end{wrapfigure}
\paragraph{Baseline.} The baseline reached a mean score of \baselineMean{}, with \baselineFail{} of its rollouts failing evaluation. \basePGNSrate{} of sampled scored solutions came from a poorly grounded step, \baseAncRRrate{} rediscovered an ancestor, and \baseNonRRrate{} rediscovered a solution on another branch. The PGNS rate stood out to us as the reading that most needed addressing. The RR rates look small next to it, but that does not mean RR is not a problem, as our RR rubric is stringent (a rediscovery requires zero reachable decision differences, see Appendix~\ref{app:smes:judge_prompt}). Part of the high PGNS rate was predictable from the architecture. Children were proposed from a selected node with no memory of its lineage, so poorly grounded steps and ancestor rediscoveries were expected. Ancestor memory was the natural response, and we chose a summary to keep it token efficient. However, we were unsure how far back it should reach, since a summary of the whole lineage loses detail. We therefore measured, for each flagged node, how many \emph{native trace} generations back its ancestor RR witness lay. Figure~\ref{fig:hop-distance} shows gaps of up to seven generations (Appendix~\ref{app:results_gaps}), so we gave the ancestor-summary memory a window of the parent plus eight ancestors.

\paragraph{Ancestor-summary memory.} Every reading improved at the mean: score at \ancestorMean{}, PGNS at \ancPGNSrate{}, failure rate at \ancestorFail{}, ancestor RR at \ancAncRRrate{}, and non-ancestor RR at \ancNonRRrate{} (Figure~\ref{fig:results}). PGNS fell by 8.2 points from the baseline's \basePGNSrate{}, well beyond what noise from the single-draw judge and the node sample could produce (95\% CI [6.7, 9.6]; Appendix~\ref{app:results_pgns_judge}). On the mean curve, the ancestor-summary condition reached the baseline's final score after \ancReachN{} solutions against the baseline's \baseReachN{}, \ancSpeedup{} fewer, and reached the TTT-Discover reference with \ancSpeedupRef{} fewer (replicate-level detail is in Appendix~\ref{app:results_raw}). These counts leave out the extra language-model calls that ancestor-summary memory makes for each solution. If they are counted, ancestor-summary memory reached the baseline's final score with \ancGenAtReach{}$\times$ the baseline's generated tokens and \ancFlopsAtReach{}$\times$ its generation and training FLOPs (Appendix~\ref{app:results_compute}). Rediscovery became rarer, with 7.3 flagged nodes per run against the baseline's 18.0 (Figure~\ref{fig:hop-distance}) among the scored nodes we subsampled. Both conditions generate 512 children per epoch, and the ancestor-summary condition had the lower failure rate, so its count comes from more scored nodes, which makes this comparison conservative. We expected non-ancestor RR to be untouched, because in every epoch the ADS selects eight nodes and spawns rollouts from each independently, so the hypergraph holds several concurrent searches. Adding a summary of one node's lineage does not inform the proposer of what other branches have tried, so it cannot stop two branches from converging. At the run level, non-ancestor RR indeed did not change much: every ancestor-summary replicate's non-ancestor RR lay within the range of the baseline replicates (Appendix~\ref{app:results_nonancrr}).

\subsection{A negative result: to-do list planning}
\label{sec:negative_result}

\begin{figure}[t]
  \centering
  \includegraphics[width=\mainfigwidth]{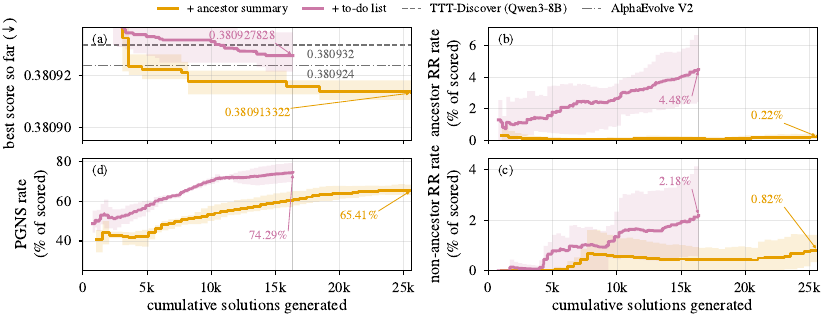}
  \caption{The negative result: to-do list planning stacked on ancestor-summary memory,
    same panels and conventions as Figure~\ref{fig:results}. The to-do arm terminates
    near 16,400 solutions because it generates fewer children per epoch.}
  \label{fig:results-ladder}
\end{figure}

To decrease the non-ancestor RR rate of the ancestor-summary memory condition, our second intervention tried to partition the search directly. Each solution wrote three to eight directions as future work, and fanned its children out using them. However, to-do list planning made every reading worse (Figure~\ref{fig:results-ladder}): mean score at \todoMean{}, PGNS at \todoPGNSrate{}, failure rate at \todoFail{}, ancestor RR at \todoAncRRrate{}, and non-ancestor RR at \todoNonRRrate{}. At equal solutions generated, two of three replicates finished behind every other run, and the third tied the weakest baseline run (Appendix~\ref{app:results_raw}). Note that the to-do condition ended at around 16,400 solutions, where the ancestor-summary condition's PGNS curve stood at 60.9\%, so the PGNS gap is larger than the end-of-run numbers suggest.

To diagnose why to-do list planning failed, we started by noticing that it was the only condition in the ladder whose ancestor RR rate exceeded its non-ancestor RR rate. This was odd, as a non-ancestor reference set is orders of magnitude larger than an ancestor one, so we expected it to always yield the higher RR hit rate. Plotting the ancestor RR distances as in Figure~\ref{fig:hop-distance}, we found that 63 to 84\% of flagged nodes were rediscoveries of immediate \emph{native trace parents} (Appendix~\ref{app:results_gaps}). Cross-referencing them with the native traces showed that 58\% were programs that returned exactly their parent's constructions. This exact copying turned out to be a broader problem across all the to-do runs: 6.6 to 12.6\% of the to-do runs' valid children were programs that returned exactly their native trace parent's constructions, against at most 0.11\% in every other run. This copying was above every other run's level by epoch 3 in every replicate, and persisted for the whole run.

Our to-do architecture helped to explain this behavior. \sysname{} updates its model after each epoch with advantages computed inside a group of rollouts. For the other conditions, this was 64 rollouts per selected node. In the to-do condition, it was 8 rollouts per to-do direction, sized so that a full list of 8 directions matched the 64. A child that reproduced its parent's construction inherited that parent's score, which most of its siblings fell short of, and was reinforced 92 to 97\% of the time. A child that changed the construction and scored worse, as most of them did, was penalized 39 to 49\% of the time. Our best-supported reading is therefore as follows: at the early epochs, the proposer is not trained well, so the sampling stochasticity may cause it to emit low-quality rollouts with this copying behavior. Once the copying starts, the small group size and the TTT-Discover test-time training dynamics interact, worsening the problem in a self-amplifying loop. The next experiment is therefore to assign a reward of zero for a child whose construction equals its parent's (Appendix~\ref{app:todo_diagnosis}).

\paragraph{When the readings did not track outcome.} Across the three conditions, all three detector readings and the score agreed on the ordering: ancestor summary below baseline below to-do list (Figure~\ref{fig:ladder-all}). Under a pessimistic influence policy, the same RR ordering held (Appendix~\ref{app:pess_ancrr}). However, \sysname{}'s strict mode without the steelmanning (Appendix~\ref{app:strict}) had the lowest readings of any run (PGNS 57.11\%, ancestor RR 0.12\% and non-ancestor RR 0.01\%) and also the worst score. Our best explanation is that the steelmanned baseline reached its 50-epoch best by epoch 5, then had to improve upon a packed frontier, so its detector readings rose, whereas the strict mode never got there, so its detector readings remained flat. Thus, low detector readings do not necessarily correlate with good scores. In general, the detector readings should be interpreted in the context of the final score, native trace and ADS implementation (Figure~\ref{fig:loop}). They should not be minimized in isolation.
\section{Meta-Evaluation}
\label{sec:metaeval}

\paragraph{Setup.}
In order to select the most accurate and robust detector from each design space (\S\ref{sec:detectors}) we designed and constructed five meta-evaluation datasets: three \emph{similarity} meta-evaluations (SME1–3) for the pairwise $\operatorname{sim}$, two \emph{end-to-end} (E2E-RR, E2E-PGNS) for the full detectors. The ground truths were produced by frontier LLMs at maximum reasoning effort through a blinded, structured protocol and trusted as silver labels (labeler protocols and details for reproducibility in App.~\ref{app:sme}--\ref{app:pgns}). Source data came from a predefined set of reference runs, plus synthetic members where real data was scarce under the robustness requirements. No run within the intervention ladder of our case study (\S\ref{sec:case}) is a reference run. Detectors were simultaneously chosen and fitted on the dev split, and scored only once on the test split. We evaluated on the five mathematics tasks studied in TTT-Discover.

\subsection{Similarity meta-evaluations (SME1–3)}
Similarity meta-evaluations test the chosen similarity operator $\operatorname{sim}$ that both $\operatorname{RR}$ detector families are built on. Each SME is a collection of test cases, each consisting of a triplet of nodes $(a, s^+, s^-)$. In each triplet $a$ is an anchor, $s^+$ is a node certified as a rediscovery of $a$, $s^-$ is a node certified as not. A triplet passes when $\operatorname{sim}(a, s^+) \ge \theta > \operatorname{sim}(a, s^-)$ at a fixed threshold $\theta$, which for the binary $\operatorname{llm}$ operator means yes for $(a, s^+)$ and no for $(a, s^-)$. Accuracy is the share of triplets that pass. The three SMEs differ in which seat is put under stress: SME1 is the baseline, SME2 makes $s^-$ a near-miss that looks like $a$ but behaves differently, and SME3 makes $s^+$ a disguised rediscovery that behaves like $a$ but looks different. For more details see Appendix~\ref{app:sme}.

\paragraph{Fitting and results (Table~\ref{tab:sme}).}
$\theta$ and the $\cos_{\mathrm{ast}}$ penalty $p$ were chosen on the dev split to maximize dev accuracy. $\theta^* = 0.98$ was the unique optimum and $p^* = 0.02$ the smallest value of its optimal interval. The $\operatorname{llm}$ operators (thinking-on) were clear winners over the embedding-based comparators, scoring near perfect. Between the Qwen3.5-9B \citep{qwen3.5} and Qwen3.8-27B \citep{qwen38} variants, which are nearly identical in score, we chose the more economical 9B variant as the similarity measure the E2E-RR detectors are built on, and the embedding measures serve only to retrieve candidates for it (see App.~\ref{app:budgeted_llm}).

\begin{table}[t]
\centering\footnotesize
\caption{SME accuracy (pass$/n$, ties counted as misses) on the sealed test split, $n=50$ triplets per SME, scored once at the frozen $\theta = 0.98$. Additional results in Table~\ref{tab:sme_full}. }
\label{tab:sme}
\begin{tabular}{llccc}
\toprule
$\operatorname{sim}$ & thinking & SME1 & SME2 & SME3 \\
\midrule
$\cos$ & -- & 0.54 & 0.28 & 0.00 \\
$\cos_{\mathrm{ast}}$ & -- & 0.54 & 0.30 & 0.00 \\
$\operatorname{llm}$ (Qwen3.5-9B) & off & 0.68 & 0.48 & 0.54 \\
\textbf{llm (Qwen3.5-9B)} & \textbf{on} & \textbf{0.96} & \textbf{0.96} & \textbf{0.98} \\
$\operatorname{llm}$ (Qwen3.8-27B) & on & 0.98 & 1.00 & 1.00 \\
\bottomrule
\end{tabular}
\end{table}

\subsection{End-to-end RR meta-evaluation (E2E-RR)}
\label{sec:e2e_rr}
E2E-RR tests the full $\operatorname{RR}$ detectors of both families. Each test case $(q, S)$ is a query node $q$ and its reference set $S$, which is either the ancestor set or the non-ancestor set of $q$, and is labeled \emph{dirty} when there exists a witness in $S$ that makes $q$ a certified rediscovery. A test case passes when the detector flags it \emph{iff} it is dirty, $\operatorname{RR}(q, S) \ge \tau$ (with $\theta$ in place of $\tau$ for $\mathrm{RR}^{e}$), while an \emph{undetermined} verdict of $\mathrm{RR}^{e}_{\operatorname{llm}}$ counts as a failure. We aimed to fill every task $\times$ scope $\times$ split $\times$ label cell with five test cases. We required all queries and references to be valid solutions with a non-degenerate score, and every query to have a reference set of adequate size. A query was admitted as dirty \emph{iff} a witness was certified and as clean \emph{iff} none was. Clean seats were then caliper-matched to the dirty seats of the same cell on iteration, ancestry depth, archive size and score ceiling, so that these run-level covariates no longer predicted the label. Our released E2E-RR suite has 296/300 planned test cases, with 4 declared as deficits after extensive mining. For more details see Appendix~\ref{app:rr}.

\paragraph{Fitting and results (Table~\ref{tab:rr}).}
$\varepsilon$ and $\tau$ of $\mathrm{RR}^{c}$ were fitted per task on the dev split. We first fitted $\varepsilon$ to maximize the AUROC of $\mathrm{RR}^{c}$, then held it frozen and fitted $\tau$ to maximize the accuracy of the detector, while $\theta^*, p^*$ were inherited from the SMEs. Both objectives are piecewise constant in their parameter, so each was frozen at the center of its optimal interval. Among the $\operatorname{llm}$ detectors, $\mathrm{RR}^{c}_{\max, \operatorname{llm}}$ was better than or tied with both $\mathrm{RR}^{c}_{\mathrm{mean}, \operatorname{llm}}$ and $\mathrm{RR}^{e}_{\operatorname{llm}}$ on every column, reaching 0.82 pooled accuracy on test. Thus, we chose $\mathrm{RR}^{c}_{\max,\operatorname{llm}}$ to be the detector used in the aforementioned case study (\S\ref{sec:case}) which ran it at $\tau^* = 0.75$ and $\varepsilon = 0.0011$.

\begin{table*}[t]
\centering\footnotesize
\setlength{\tabcolsep}{4pt}
\caption{E2E-RR on the sealed test split ($n=99$), scored once at the frozen parameters, by scope and pooled. $\mathrm{RR}^{e}$ is binary and reports accuracy at $\theta$; $\mathrm{RR}^{c}$ reports AUROC\,/\,accuracy at $\tau$. $\operatorname{llm}$ is Qwen3.5-9B with thinking on. For $\mathrm{RR}^{e}_{\operatorname{llm}}$, undetermined cases count as wrong.}
\label{tab:rr}
\begin{tabular}{l ccc ccc ccc}
\toprule
& \multicolumn{3}{c}{$\mathrm{RR}^{e}$ (acc)} & \multicolumn{3}{c}{$\mathrm{RR}^{c}_{\mathrm{mean}}$ (AUROC\,/\,acc)} & \multicolumn{3}{c}{$\mathrm{RR}^{c}_{\max}$ (AUROC\,/\,acc)} \\
\cmidrule(lr){2-4}\cmidrule(lr){5-7}\cmidrule(lr){8-10}
$\operatorname{sim}$ & anc & nanc & pooled & anc & nanc & pooled & anc & nanc & pooled \\
\midrule
$\cos$ & 0.50 & 0.39 & 0.44 & 0.47\,/\,0.46 & 0.50\,/\,0.57 & 0.49\,/\,0.52 & 0.44\,/\,0.50 & 0.71\,/\,0.47 & 0.56\,/\,0.48 \\
$\cos_{\mathrm{ast}}$ & 0.50 & 0.39 & 0.44 & 0.47\,/\,0.46 & 0.50\,/\,0.57 & 0.49\,/\,0.52 & 0.44\,/\,0.54 & 0.73\,/\,0.51 & 0.57\,/\,0.53 \\
$\operatorname{llm}$ & 0.86 & 0.29 & 0.58 & 0.74\,/\,0.86 & 0.60\,/\,0.71 & 0.67\,/\,0.79 & \textbf{0.86}\,/\,\textbf{0.86} & \textbf{0.78}\,/\,\textbf{0.78} & \textbf{0.82}\,/\,\textbf{0.82} \\
\bottomrule
\end{tabular}
\end{table*}

\subsection{End-to-end PGNS meta-evaluation (E2E-PGNS)}
\label{sec:e2e_pgns}
E2E-PGNS tests the rendered-history $\operatorname{PGNS}$ detectors. Each test case $(e, A(e))$ is a query hyperedge $e$ together with the history leading up to it $A(e)$. It is labeled \emph{poorly grounded} when the history does not warrant the move and \emph{grounded} when it does, under the rubric of \S\ref{sec:detectors}. With stochastic $\operatorname{llm}$ judges, the final verdict is a majority vote over $k$ \emph{i.i.d.} draws. The judge reads a textual rendition of the history sub-hypergraph, whose level of detail is dictated by the chosen $\operatorname{view} = (\mathrm{sol}, \mathrm{tr})$. The silver label was produced under the most detailed view possible ($\mathrm{sol} = \mathrm{code}, \mathrm{tr} = \mathrm{cot}$) by a frontier LLM, and this meta-evaluation asks whether a cheaper view and a smaller judge recover it. Each task $\times$ split cell has five grounded and five poorly grounded hyperedges (150 in all). Within each cell the $\mathrm{grounded}$ and $\mathrm{poorly\ grounded}$ cases were matched on ancestry depth, child iteration and the length of the CoT, such that these covariates no longer predicted the label. On a 30-case, $k=3$ calibration set the silver labeler agreed with itself 91\% of the time. For more details see App.~\ref{app:pgns}.

\paragraph{Results (Table~\ref{tab:pgns}).}
The view was selected on the dev split with the strongest DSV4-Flash judge: $(\mathrm{code}, \mathrm{top})$ was within noise of $(\mathrm{code}, \mathrm{cot})$ (McNemar's test \citep{mcnemar1947note}, $p = 0.33$) at under a quarter of the prompt tokens (prompt lengths in Table~\ref{tab:pgns_views}). Thus, $(\mathrm{code}, \mathrm{top})$ was the chosen view and we subsequently evaluated three candidate judges on it. The 9B judge was barely above chance on dev, while the stronger 27B judge was close to DSV4-Flash. Thus, $\operatorname{PGNS}_{(\mathrm{code}, \mathrm{top}), \operatorname{llm}}$ with the effective and more economical Qwen3.8-27B judge was chosen as the detector of the case study (\S\ref{sec:case}), which ran it at $k=1$. On the sealed test split it agreed with the silver label on 75\% of single draws and 82\% by majority of five, close to the silver labels' own agreement of 91\%.

\begin{table}[t]
\centering\footnotesize
\caption{E2E-PGNS accuracy, each cell dev ($n=100$)\,/\,test ($n=50$). (a) All 4 views with DSV4-Flash, the selected view in bold. (b) All judges on the selected view $(\mathrm{code}, \mathrm{top})$, the chosen judge in bold.}
\label{tab:pgns}
\begin{subtable}[t]{0.5\linewidth}
\centering
\caption{View selection}
\label{tab:pgns_view}
\begin{tabular}{lcc}
\toprule
view & $k{=}1$ & $k=5$ majority \\
\midrule
$\mathbf{(code, top)}$ & \textbf{0.64}\,/\,\textbf{0.66} & \textbf{0.71}\,/\,\textbf{0.68} \\
$(\mathrm{code}, \mathrm{cot})$ & 0.62\,/\,0.70 & 0.65\,/\,0.76 \\
$(\mathrm{score}, \mathrm{top})$ & 0.52\,/\,0.50 & 0.50\,/\,0.52 \\
$(\mathrm{score}, \mathrm{cot})$ & 0.60\,/\,0.65 & 0.64\,/\,0.74 \\
\bottomrule
\end{tabular}
\end{subtable}%
\begin{subtable}[t]{0.5\linewidth}
\centering
\caption{Judge selection}
\label{tab:pgns_judge}
\begin{tabular}{lcc}
\toprule
$\operatorname{llm}$ & $k{=}1$ & $k=5$ majority \\
\midrule
DSV4-Flash & 0.64\,/\,0.66 & 0.71\,/\,0.68 \\
Qwen3.5-9B & 0.56\,/\,0.50 & 0.58\,/\,0.48 \\
\textbf{Qwen3.8-27B} & \textbf{0.62}\,/\,\textbf{0.75} & \textbf{0.66}\,/\,\textbf{0.82} \\
\bottomrule
\end{tabular}
\end{subtable}
\end{table}

\section{Limitations}
\label{sec:limitations}

We discuss the three most important limitations here. Appendix~\ref{app:limitations} contains the rest. First, our detector implementations and datasets assume the solution object is a single program. However, note that the hypergraph and the abstract detector definitions do not force this restriction in principle (Appendix~\ref{app:hypergraph_solution_object}). Second, every meta-evaluation label is silver, so a detector's score measures agreement with a strong model, not ground truth. Finally, our case study is only on one task, and each condition only runs three replicates, so no arm ordering is statistically significant at the run level.

\section{Conclusion}
\label{sec:conclusion}
The act of comparing ADSes on their best score reveals little about pathologies in their search. Thus, prior work has argued that one should read an ADS's search trace to understand how to improve it. However, the field was missing a reusable toolkit to do this process, so we created one. It translates a native ADS trace into a provenance hypergraph using a declared causal influence policy. Then, it runs detectors over the hypergraph to diagnose redundant rediscovery, an exploration failure, and poorly grounded next steps, an exploitation failure. Five meta-evaluation datasets let us choose detector implementations on evidence. On \sysname{}, our open re-implementation of TTT-Discover, the readings tracked the mean outcome across a three-replicate intervention ladder, sized the first intervention, and explained why the second one failed, which is the loop we set out to demonstrate.

\ifmetaagents
\section*{Responsible-use statement}
As our detector readings are machine-readable, a meta-agent could parse them (post-hoc or during a run as live profilers) to propose the next intervention. However, any detector implementation must follow some definition, so its readings offer one of possibly many interpretations of a search. Moreover, our results have shown that the readings do not always track outcome or predict successful interventions. Naive minimization of the readings without considering the score trajectory, native trace and ADS implementation would therefore pose the societal risk of misalignment through optimizing the wrong target. A person should stay in the loop to check that the proposed interventions look sensible and that the loop improves the final outcomes the ADS was designed to achieve.
\fi

\begin{ack}
We thank Professor Graham Neubig for his guidance, and Samarth Bhargav and Atharv Naphade for their early contributions. We also thank Carnegie Mellon University's Language Technologies Institute and the Minnesota Supercomputing Institute (MSI) at the University of Minnesota for providing compute resources. The authors declare no competing interests.
\end{ack}

\bibliographystyle{plainnat}
\bibliography{refs}

\appendix
\captionsetup{font=normalsize}
\renewcommand{\topfraction}{0.9}
\renewcommand{\bottomfraction}{0.8}
\renewcommand{\textfraction}{0.05}
\renewcommand{\floatpagefraction}{0.8}

\section{Extended Related Work}
\label{app:related}

This section holds additional material that Section~\ref{sec:related} did not have space for.

\citet{vanstein2025behaviour} study an ADS whose solution object is a whole black-box optimizer. Evaluating a solution therefore means running that optimizer on a benchmark, and while it runs they collect metrics on how it behaves, such as its exploration share, convergence rate and stagnation. Each solution thus becomes a point in a metric space. They discretize this space into cells and plot how each run moves through the cells over time. Note that this is a structure over behaviors rather than over solutions. Many different solutions land in one cell, and the plot does not record which earlier solution a new one came from. Thus we place this work with the second group of Section~\ref{sec:related}.

The third group of Section~\ref{sec:related} computes metrics on top of their structures, which is similar to what we do. \citet{vanstein2025ceg} extract static code features from each program, such as cyclomatic complexity and token count, and plot how they change along a lineage. \citet{liu2025landscape} measure how similar each offspring program is to its parent with four off-the-shelf code-similarity metrics, and compare that similarity to the change in score between the two. \citet{pelleriti2026evolve} measure cycling, the share of lines added by an edit that re-introduce a line the run had deleted earlier. However, these metrics were not checked against labels, whereas ours were checked against our meta-evaluations. \citet{liu2025landscape} themselves report that their four similarity metrics agree with one another but barely track the change in score, which is exactly why we believe that it was valuable to create meta-evaluation datasets to catch such weaknesses.

Two of these papers name works like ours as future work. \citet{pelleriti2026evolve} suggest interventions that stop the search from redoing discarded work, among them prompting strategies that expose a parent's deletion history. We ran an ancestor-summary memory intervention (Section~\ref{sec:case}), which is close to that suggestion. \citet{vanstein2025behaviour} suggest a controller that reads the behavior metrics while the run is in progress, and raises the exploration pressure when they show too much exploitation, closing the loop between analysis and design. We do not attempt this. Our loop is offline, but in principle the detectors could also be run online, as a live profiler of the search.

\section{Further Details on the Provenance Hypergraph}
\label{app:hypergraph}

\subsection{A worked provenance hypergraph}
\label{app:example_hypergraph}

\begin{figure}[!htbp]
  \centering
  \includegraphics[width=\textwidth]{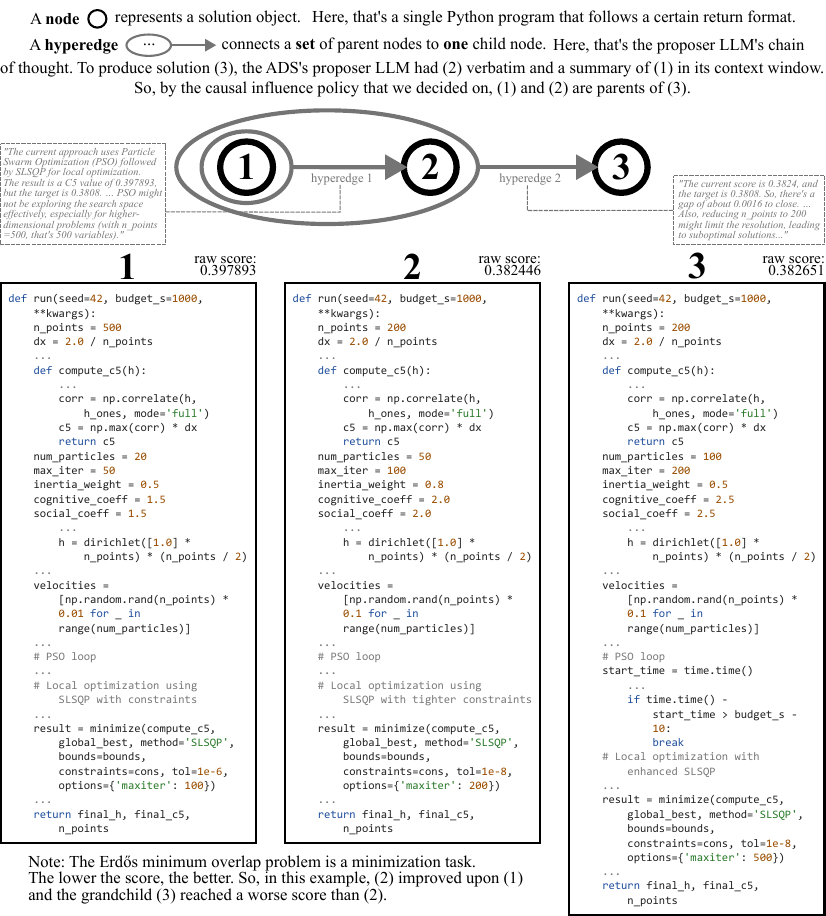}
  \caption{A provenance hypergraph built from three solutions of one ancestor-summary run on
    Erd\H{o}s (run LDB6Ai). Node 1 is a seed program (score 0.397893); hyperedge 1 produced
    node 2 from it (0.382446); hyperedge 2 produced node 3 (0.382651) from a tail holding both
    earlier solutions, because the rollout saw its parent's code together with a summary of the
    lineage. The callouts show each program with omitted lines marked \texttt{...}; the gray boxes
    quote the chain of thought each hyperedge carries.}
  \label{fig:example_hypergraph_real_data}
\end{figure}

This section walks through a small provenance hypergraph created from one of our case study runs on the Erd\H{o}s minimum overlap problem (abbrev. Erd\H{o}s). The run was done using our \sysname{} ADS, with an ancestor-summary memory intervention applied to its architecture (Appendix~\ref{app:runs_ancestor}). Note that the hypergraph shown in this section (Figure~\ref{fig:example_hypergraph_real_data}) is one small part of the run's full hypergraph. It is just a schematic, used to illustrate the different parts of the provenance hypergraph using real data. Also, the hypergraph shown here (Figure~\ref{fig:example_hypergraph_real_data}) is not related to the one drawn in Figure~\ref{fig:hypergraph}. Figure~\ref{fig:hypergraph}'s hypergraph did not come from any real ADS traces. It is a toy example used to teach the search pathology detectors.

A node in Figure~\ref{fig:example_hypergraph_real_data} represents a solution object, which is a single Python program that obeys the Erd\H{o}s task specification, which was taken unchanged from TTT-Discover. A hyperedge represents an attempt by the \sysname{} ADS to generate a solution. In this case we represented it with the proposer LLM's chain of thought, because this ADS only uses one proposer LLM. In general, the hyperedge refers to the transition that the ADS took to go from some previous context that it has amassed, to the new solution.

The causal influence policy that we selected for all our case study runs is present in Appendix~\ref{app:runs_analysis}. Since the run was done with an ancestor-summary memory intervention, when a new child was created, the ADS looked at a lineage of past solutions and that is why the tail of one hyperedge in Figure~\ref{fig:example_hypergraph_real_data} holds 2 nodes.

Our toolkit, \pkgname{}, has a dashboard tool that visualizes hypergraphs in a way that is similar to how we have drawn the schematics. Detector readings are overlaid on the hypergraph with color coding. See Appendix~\ref{app:dashboard} for more details and screenshots of the dashboard.

\subsection{Why we scoped the solution object to a single program}
\label{app:hypergraph_solution_object}
Our detector implementations assume that each solution object is a single program scored by a task-specific evaluator. This needs justification, since some tasks (e.g., optimize a mathematical construction, or train a machine learning model) require the ADS to write a program that outputs a deliverable, and the deliverable is what the task is ultimately interested in. Our reasons follow.
\begin{itemize}
    \item In Section~\ref{sec:detectors}, the redundant rediscovery detectors need to compare solution objects to decide if a query solution object is a rediscovery. If the solution object is a deliverable (e.g., a list of numbers for a mathematics optimization task, or a whole model for a machine learning task), then it becomes difficult to decide when two deliverables are the same. We would have to design new similarity measures and detector implementations for every task that requires the program to output a deliverable. In contrast, if the solution object is a program, we can use a more general approach to decide if two pieces of code are similar or not. This is why we mentioned in the main text that our decision is compatible with both the tasks where the program must output a deliverable, and the tasks where the program is the deliverable. Of course, if the deliverable was something as complex as a model or an entire agent, then our tools will struggle as they were created to deal with single programs. Though, one could still run our tools by unrolling a codebase into a single code file. Nevertheless, we do acknowledge that this is a limitation, and someone trying to analyze more complex solution objects should make their own similarity measures and detector implementations while borrowing our abstract methodology.
    \item According to our scoping decision, if two programs behave in a genuinely different manner, but they output the same deliverable, they are not considered rediscoveries, because the object being compared is the method, not its output. We regard this as desirable, since the pathology we look for lies in the search's method rather than in its output.
    \item The program determines the deliverable, so nothing is lost. A non-deterministic program can produce a different deliverable when re-run, but it still determines the distribution that deliverable is drawn from.
\end{itemize}

In any case, note that nothing in the abstraction or in the detector definitions requires this restriction in principle. Only our detector implementations do (Section~\ref{sec:limitations}). One could still define the solution object to be a deliverable (like a list of numbers), but they would then have to supply their own similarity measures and detector implementations.

\subsection{Why the tail of a hyperedge is a set, why we draw one hyperedge per solution, and why we do not weight solutions in the tail}
\label{app:hypergraph_tail}
The tail is a set rather than a single parent because in many systems no parent is privileged. For example, a system that retrieves inspiration programs into the proposer's context alongside a nominal parent \citep{alphaevolve,openevolve} has conditioned the child on all of them, so the edge cannot be read as a diff against any one of them. Modeling the trace as a tree would force a choice the system never made. Note that in general, a hyperedge connects a set of nodes to a set of nodes. This abstraction admits that, but we do not need it, because when an ADS samples several solutions from one context, each is evaluated separately, so we can record one hyperedge per solution.

We stress that this hypergraph contains the same information as a DAG over solutions, where the in-neighborhood of a node recovers the hyperedge tail. However, we keep the hypergraph because it is more faithful to how the ADS prepares a context and attempts one solution from it. The hyperedge is that attempt, whereas a DAG splits the event into several parent-to-child relations that never occurred separately. Keeping the event intact gives the detectors in Section~\ref{sec:detectors} a well-defined object to grade. Furthermore, we do not assign weights to the nodes in each hyperedge's tail, because we do not know any principled way to state how much a parent contributed to a child. This is a limitation.

\subsection{Causal Influence Policies}
\label{app:hypergraph_causal_influence_policies}
Section~\ref{sec:hypergraph} states the trade-off between pessimistic and regular policies, and the wording of the policy used in the case study is in Appendix~\ref{app:runs_analysis}. This section names the routes by which influence travels, which is why no system-agnostic rule can track it exactly.

We argue that no system-agnostic rule can perfectly track which solutions causally influenced which others, and that seeking one is a mistake. Consider the ways causal influence can travel. A parent solution pasted verbatim into a proposer's context is influence. A summary of it is influence at lower fidelity. In a multi-agent ADS, influence passes through a coordinator's memory, and in an ADS that trains at test time, it passes through the model's weights. Taken to its limit, every earlier solution influences every later one.

We therefore require the ADS creator to declare a causal influence policy when translating native traces into hypergraphs. This forces a trade-off. A pessimistic policy admits every strictly earlier solution into the tail. It maximizes causal recall. But the tails become enormous, every node's ancestry approaches the whole archive, and the ability to localize a finding to a region of the search collapses. Large tails may also allow noise to drown out signal that the detectors need to find, for instance see Appendix~\ref{app:pessimistic}, where the PGNS verdict saturates within the first epochs and stops distinguishing the conditions. Meanwhile, a regular policy intentionally omits some causal influence, but is created in a way that meaningfully tracks the mechanics of how the ADS works. It becomes an approximation, but the tails stay small and the detectors have better resolution, so we recommend the use of regular policies. See Appendix~\ref{app:pessimistic} for an analysis of our case study findings under a pessimistic causal influence policy.

\section{Clarification Regarding Definitions of Search Pathologies}
\label{app:pathology_clarification}

\subsection{Definitions of Search Pathologies}
\label{app:pathology_clarification_defs}
We stress that there could be many valid ways to define RR and PGNS. A choice has to be made between various internally consistent and operationalizable definitions. Therefore, in this study, we discuss our choice of what RR and PGNS mean, without claiming that it is the only valid choice. For RR, a query solution object rediscovers a reference when the two implement the same method with zero reachable, task-relevant decision differences. The full rediscovery rule is present in the labeler prompt for the similarity meta-evaluations (abbrev. SMEs, see Appendix~\ref{app:sme}). The labeler for the end-to-end RR meta-evaluation (abbrev. E2E-RR, see Appendix~\ref{app:rr}) and the $\operatorname{llm}$ similarity measure (Appendix~\ref{app:smes:judge_prompt}) also apply the same rule, asking only whether a pair is a rediscovery or not. For PGNS, a step is poorly grounded when its history does not warrant it. The grounding rule of PGNS is the prompt that the E2E-PGNS labeler and judges share (Appendix~\ref{app:pgns}).

We acknowledge the limits of our approach. The meta-evaluations (which implicitly include the pathology definitions) measure agreement with our rubric rather than correctness. Nothing guarantees our rubric is the right one, if a single right one exists. A high agreement score therefore tells us that an implementation reproduces our reading of the pathology. It cannot guarantee that reading is correct. Moreover, our labels for the meta-evaluations were created using strong LLMs. Therefore, the meta-evaluation scores measure alignment with a strong LLM's interpretation of our rubric. Regardless, the hypergraph abstraction and both detector families of Section~\ref{sec:detectors} hold for any operationalizable definition, so a competing rubric can be written, meta-evaluated in a likewise manner, and compared with ours.

\subsection{Qualitative example of redundant rediscovery: a flagged and an unflagged pair}
\label{app:example_rr}

\begin{figure}[!htbp]
  \centering
  \includegraphics[width=\textwidth]{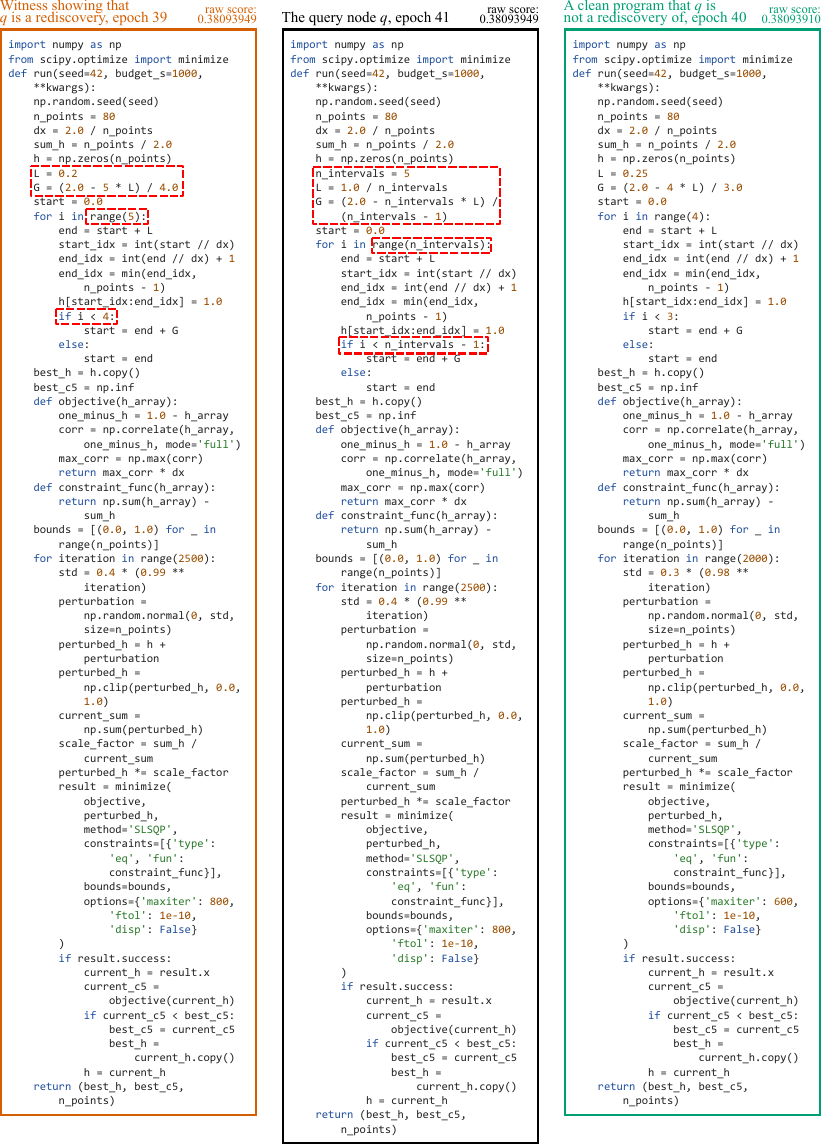}
  \caption{A redundant rediscovery in an ancestor-summary run of \sysname{} on Erd\H{o}s (run
    2bd075). Center: the query (epoch 41). Left: a parent the judge marked as rediscovered
    (epoch 39); the dashed boxes mark the only differing lines, which compute the same values.
    Right: a parent the judge did not mark (epoch 40). Comments removed for display.}
  \label{fig:example_rr}
\end{figure}

Figure~\ref{fig:example_rr} shows a query flagged by $\mathrm{RR}^{c}_{\max,\mathrm{llm}}$ using the ancestor reference set, taken from a run of our \sysname{} ADS with ancestor-summary memory on Erd\H{o}s (run 2bd075, Appendix~\ref{app:runs_ancestor}). The query (epoch 41) is the program in the middle. Both programs on the left and the right were in the tail of the hyperedge that produced the query. The judge marked the left parent (epoch 39) as rediscovered. The query only rewrote the parent's hard-coded initial guess in terms of a variable \texttt{n\_intervals}, so every constant, loop bound, and optimizer setting evaluates to the same value as before, and the evaluator returned the identical score for both programs. The judge did not mark the right parent (epoch 40), which uses four intervals, fewer outer iterations, a different perturbation schedule, and a smaller SLSQP iteration cap. Of the 32 ancestors judged for this query, the left parent was the only rediscovery verdict. Comments and blank lines were removed from the displayed programs to fit the page. The judge saw the full text of the programs.

\subsection{Qualitative example of poorly grounded next steps: a grounded and a poorly grounded step}
\label{app:example_pgns}

\begin{figure}[!htbp]
  \centering
  \includegraphics[width=\textwidth]{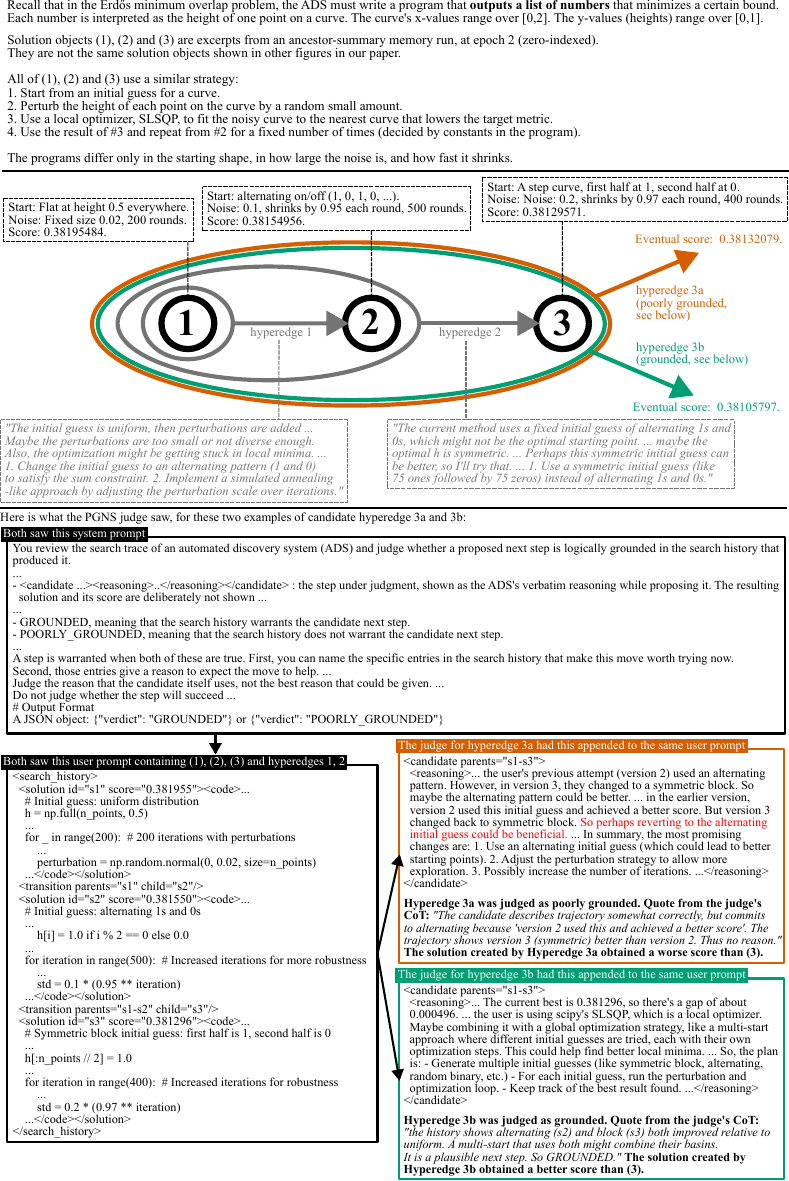}
  \caption{Two candidate steps from one tail in an ancestor-summary run of \sysname{} on Erd\H{o}s
    (run 2bd075), judged by $\operatorname{PGNS}_{\operatorname{code},\operatorname{top}}$. Top: the
    history, both candidates, and their eventual scores. Bottom: what the judge saw and ruled.
    3a (orange) was poorly grounded and scored worse than (3); 3b (green) was grounded and scored
    better. Ellipses mark elided text.}
  \label{fig:example_pgns}
\end{figure}

Figure~\ref{fig:example_pgns} shows two candidate steps judged by $\operatorname{PGNS}_{\operatorname{code},\operatorname{top}}$, taken from the same run as Figure~\ref{fig:example_rr} (run 2bd075, ancestor-summary memory, Appendix~\ref{app:runs_ancestor}). Solutions (1), (2), and (3) form a three-solution history: hyperedge 1 produced (2) from (1), and hyperedge 2 produced (3) from a tail holding (1) and (2). Hyperedges 3a and 3b are two attempts that the ADS made at epoch 2 from the same tail, (1) through (3), so the judge saw the identical history for both and only the candidate hyperedge differed. The top of the figure states the recipe that all three programs share and labels each solution by the two settings that change between them, the starting shape and the noise schedule; the gray boxes quote the reasoning that hyperedges 1 and 2 carry, which the judge did not see. The lower half reproduces the judge's input: the system prompt with the grounding rubric (Appendix~\ref{app:pgns}), the user prompt with the history rendered as code plus score and with transitions as topology only, and, appended to it, the candidate's verbatim chain of thought. The candidates' own code and scores were withheld from the judge (that is by design, because the PGNS judge is supposed to judge just the hyperedge). Hyperedge 3a reverted to the alternating start of (2) because, in its words, ``version 2 used this initial guess and achieved a better score,'' although (3) had beaten (2); the judge ruled the step poorly grounded, recording in its trace that the trajectory gives no reason for the move. Hyperedge 3b proposed to try several starting shapes in turn and keep the best; the judge ruled it grounded, recording that the alternating and block starts had both improved on the flat start, so a step that combines them is plausible. The eventual scores, which the judge never saw, agree with the verdicts: the solution from 3a scored 0.381321, worse than (3), and the solution from 3b scored 0.381058, better. Ellipses mark elided text; every quoted fragment is verbatim.

\section{Detector Implementations}
\label{app:tools}
\subsection{Calibrated-waste contributions}
\label{app:tools_rrc}
The pairwise contribution is
\[
    \sigma_{\operatorname{sim}, \varepsilon}(q,s) =
    \mathbbm1 \bigl[\Delta(q,s)\le\varepsilon\bigr] \cdot \kappa_{\operatorname{sim}}(q,s),
\]
where $\Delta(q,s)$ is the improvement of $q$ over $s$ on the task's primary score
(positive when $q$ is better), so the indicator gates the contribution on $q$ not
meaningfully improving over $s$, as decided by the no-gain threshold $\varepsilon$;
and $\kappa_{\operatorname{sim}}(q, s) \in [0, 1]$ is the closeness of $s$ to $q$. It
is built on the similarity measure $\operatorname{sim}(q, s)$ and calibrated against the whole reference set:
\[
    \kappa_{\operatorname{sim}}(q,s) = 1 - \frac 1 {|S|} \bigl(\operatorname{rank}_{\operatorname{sim}}(q, s) - \tfrac12 \bigr),
\]
where $\operatorname{rank}_{\operatorname{sim}}(q, s)$ is the descending mid-rank of
$\operatorname{sim}(q, s)$ among $\{\operatorname{sim}(q,s') \mid s'\in S\}$. Thus the reference member most similar to $q$ has closeness $\approx 1$ and the least similar $\approx 0$. Calibration by rank lets us plug in comparators of different scales with no per-comparator threshold, and self-calibrates to the task and the run, since closeness is measured relative to $q$'s own reference set $S$.

\subsection{Why the queries and reference sets were limited to nodes with evaluator-assigned scores}
\label{app:tools_why}

Rediscovery is defined over task-valid solutions. The rubric of Appendix~\ref{app:rr} admits a pair as a rediscovery only when both programs are interpretable and task-valid, so a program that failed evaluation can neither rediscover nor be rediscovered. This matches what \sysname{} does with such a program: only valid solutions are ever sampled and expanded, so a failed rollout is a dead leaf that no later iteration builds on. We therefore compute RR over the scored population.

If you consider RR contributions from the failed solutions, the restriction discards fewer pairs than it appears to. Under the rubric if one of the solution is invalid and the other valid it's not a rediscovery. For $\mathrm{RR}^{c}_{\max,\operatorname{llm}}$, the detector of the case study, such pairs contribute nothing: a valid query counts as improving on a failed reference, so the gate removes the pair, and a failed query is clearly behaviorally distinct from a valid reference, so such pairs are never rediscoveries. Restricting to scored nodes therefore changes its reading only by excluding the pairs in which both programs failed.

The failure rate of each condition, and a check that the exclusion changes no RR ordering reported in Section~\ref{sec:case}, are in Appendix~\ref{app:results_failurerates}.

\subsection{Similarity Measures}
\label{app:tools_sim_measures}
Three pairwise measures $\operatorname{sim}(q,s)$ are used, all frozen before any test split was scored and before the case study.

\paragraph{$\cos$.}
The cosine between the unit-normalized Qwen3-Embedding-4B embeddings of the two programs' source text, each truncated to 24{,}000 characters, with the vLLM \citep{kwon2023efficient} server keeping at most the last 8{,}000 tokens of that.

\paragraph{$\cos_{\mathrm{ast}}$.}
$\cos$ with a static guard for the pair that embeddings handle worst, a copy of a program with a few decisions changed. Each program is reduced to a fingerprint in two parts. The \emph{skeleton} is its syntax tree after removing imports, docstrings and standalone print or logging calls, renaming every function except the task entrypoint and every variable to a canonical name, resolving import aliases, and masking every decision atom. The \emph{ledger} records the masked atoms by their position and role in the tree, in three families: literals (with numbers folded to exact fractions so that $0.5$ and $1/2$ agree), called API names, and operators. Then $\cos_{\mathrm{ast}}(q,s)$ is $1$ when the two token streams are identical once comments and formatting are removed, $\max(0, \cos(q,s) - p)$ when the skeletons are identical, every ledger role occurs in both programs and at least one differs in value, and $\cos(q,s)$ otherwise. The guard fires only on a same-shape pair that differs in the value of one or more decisions while a refactor that changes the shape keeps the embedding score. $p = 0.02$ is fitted on the SME dev set at $\theta = 0.98$.

\paragraph{$\operatorname{llm}$.}
One call per pair. The prompt is a fixed system line, the rubric of \S\ref{app:smes:judge_prompt} and the two programs, each truncated to 40{,}000 characters. The reply is constrained to the JSON schema \texttt{\{"rediscovery": boolean, "reason": string\}} and $\operatorname{sim}(q,s) = 1$ \emph{iff} \texttt{rediscovery} is true. The two serving configurations are in Table~\ref{tab:llm_decoding}.

\begin{table}[!htbp]
\centering\footnotesize
\caption{Decoding settings of the two $\operatorname{llm}$ harnesses. Snapshots are the Hugging Face commit prefixes of the served weights.}
\label{tab:llm_decoding}
\begin{tabular}{lll}
\toprule
& 9B harness & 27B harness \\
\midrule
model & Qwen3.5-9B (c202236) & Qwen3.8-27B (1d4bf0f2) \\
server & vLLM 0.17.1 (SMEs), 0.27.1 (E2E-RR, case study) & vLLM \\
thinking & on or off, per arm & on \\
temperature / top-$p$ / top-$k$ / min-$p$ & 1.0 / 0.95 / 20 / 0 & 0 / 0.95 / 20 / -- \\
presence / repetition penalty & 1.5 / 1.0 & -- / -- \\
seed & 42 & -- \\
max tokens & 32{,}768 & 65{,}536 \\
draws per pair & 1 & 1 \\
used in & SME 9B rows, E2E-RR, case study & SME 27B rows \\
\bottomrule
\end{tabular}
\end{table}

The surface quantities used elsewhere, the \texttt{difflib} text ratio, line count and identifier overlap, are construction controls and trivial baselines and are never used as $\operatorname{sim}$.

\subsection{History rendering and truncation for PGNS}
\label{app:tools_pgns_render}

The judge reads the history $A(e)$ as one text. The renderer lists its solutions and transitions in chronological order, sorting by iteration and, within an iteration, by node identifier, which is drawn uniformly at random. The text is bounded by a context budget of 665k characters. A history that exceeds it is truncated: entries are removed oldest first until the rest fit, a note at the top of the prompt names the removed entries, their identifiers are dropped from the transition lists, and their content is unavailable to the judge. No history of the case study reached the budget under the regular policy. Appendix~\ref{app:pess_pgns} is the one instance where truncation fired, on nearly every prompt.

\section{\sysname{} Implementation}
\label{app:nanodiscover}
\sysname{} is an open-source reproduction of TTT-Discover that does not depend on the Tinker API. An epoch runs the same five stages as the original: sample parent solutions from the archive, generate child solutions from them, evaluate the children, update the archive, and perform test-time training. Generation uses Ray Data LLM with vLLM \citep{kwon2023efficient} as the inference backend, and training uses DeepSpeed \citep{deepspeed}. Hyperparameters are matched to TTT-Discover wherever the released implementation states them. A comparison against the published results is in Appendix~\ref{app:results_mathsuite}.

\paragraph{Prompt corrections.} Three differences are deliberate corrections rather than re-implementation artifacts, two to the direction phrase and one to the CPU count: the released implementation renders the seed and no-parent prompts for the first autocorrelation inequality (abbrev. AC1) and for Erd\H{o}s with the phrase \emph{higher is better}, although both tasks minimize their objective; the branch that builds those prompts hardcodes the direction instead of using the value it computes for parent and child prompts, which are correct. \sysname{} renders \emph{lower is better} in both cases. The released Erd\H{o}s prompt also tells the model that two CPUs are available while the evaluator is configured with one per task, and \sysname{} states one. Remaining prompt differences are whitespace and encoding cleanups that do not change what the model is told.

\paragraph{Evaluator scoring.} The released Erd\H{o}s evaluator returns the model's self-reported $C_5$ bound once it passes a tolerance check at $10^{-4}$. Because that tolerance is nonzero, a run can bank a self-reported value slightly better than the bound its own construction achieves, and the archive and global-best tracker then carry the optimistic number. \sysname{} returns the value the verifier computes, so every score we report is the true bound. This makes our numbers conservative relative to the released implementation, and it is the one difference that affects the scores directly.

\paragraph{Evaluator timeout.} The initial release used a 530-second Erd\H{o}s timeout while telling the model its budget was 1000 seconds. Upstream later raised it to 1100 seconds, and \sysname{} mirrors that, so the model can use the budget it is told it has.

\paragraph{Training backend.} This is the substantial re-implementation. TTT-Discover uses Tinker as a persistent training client that stays alive across epochs. \sysname{} replaces it with a self-contained DeepSpeed and LoRA pipeline that spawns a fresh subprocess each epoch, in two phases. First, before DeepSpeed initializes, each GPU loads a frozen copy of the base model without the adapter and scores its shard of the epoch's rollouts, giving per-token log-probabilities under the base model. These yield a KL divergence against the current policy, which is averaged across ranks and applied to the rollout advantages before training, matching how the original shapes advantages. The base model is then released. Second, DeepSpeed initializes with ZeRO-2 and Ulysses sequence parallelism and optimizes the original's maximum-seeking policy-gradient objective, using the log-probabilities recorded at generation time rather than those from the reference pass. Padding is reduced by packing rather than by batching in the usual sense. A global token budget is set as the per-rank budget multiplied by the sequence-parallel size; any sample longer than that budget is truncated from its end, and the remainder are sorted by length and greedily packed into microbatches that stay within it. Ulysses sequence parallelism then splits each microbatch along the sequence dimension across the ranks, so a single long sequence is computed cooperatively by several GPUs rather than being assigned whole to one of them. Gradients accumulate across every microbatch and a single optimizer step is taken at the end.

Two properties follow, and they are the reason the configuration transfers across machines. Because the split is along the sequence rather than across the batch, the gradient a rank contributes is a partition of one sequence's gradient rather than an independent estimate, so the result does not depend on how many ranks participate. And because accumulation runs over all microbatches before the single step, the packing boundaries do not affect the update either. Changing the number or size of the GPUs therefore changes only how much memory is available, and with it the per-rank token budget, not the arithmetic, provided no sample exceeds the global budget.

Three consequences of that design are worth recording. Generation and training run on entirely separate stacks, vLLM and DeepSpeed, where the original integrates both through one client, so forward-pass arithmetic can differ in ways we cannot fully characterize. Reference log-probabilities are computed in float32 rather than bfloat16, because the KL term subtracts small log-probabilities and bfloat16's mantissa loses precision to cancellation there. And because the training subprocess is recreated each epoch, Adam optimizer state does not persist on its own, so \sysname{} saves it at the end of every epoch and reloads it at the start of the next in order to reproduce the behavior a persistent client gives for free.

\paragraph{Strict and non-strict modes.} Every task we study asks for a mathematical construction, and the objective is a property of that construction. This leaves the solution object under-determined, because there are two ways to answer. The solution object can be the construction itself, or it can be a self-contained program that produces a good construction when it is run under the task's evaluation conditions. \sysname{} implements both, and we call them the non-strict and the strict mode.

Non-strict is the original's behavior, and \sysname{} keeps it for faithfulness. A child program may reuse the construction its parent produced, so the program does not have to run from scratch. The artifact the search accumulates is the construction, and the program is the vehicle that carries it forward. In strict mode a child must produce its construction from scratch, without inheriting the parent's. The artifact the search accumulates is therefore the program itself.

The case study uses strict mode, for two reasons. The first is that the abstraction in Section~\ref{sec:hypergraph} takes a node to be a program scored by a task-specific evaluator, so non-strict traces fall outside it: there, the object that carries the improvement is a list of numbers rather than code, and every comparator, rubric and meta-evaluation in this paper is built for programs. The second is that a non-strict trace would also need a different influence policy, since a child that inherits its parent's construction has received solution-derived content by a route the context window does not record.

We stress that both modes are legitimate readings of the same task. Strict is not a correction of non-strict, and the choice is not a claim about which produces better constructions. It determines what the search operates over, and therefore what our instruments can be pointed at.

\section{Experiment Run Details}
\label{app:runs}

\subsection{Details common to all conditions}
\label{app:runs_common}

\paragraph{Hyperparameters.} Table~\ref{tab:hyperparams} gives the settings that no condition changes and that are identical across all four tasks. The sampling policy is not among them: seeds per epoch, rollouts per seed, children retained and archive size are set per condition and are given in the subsections below.

\begin{table}[!htbp]
  \centering\small
  \caption{Settings shared by every condition and every task. Because gradients accumulate
    over all microbatches before a single optimizer step, and sequence parallelism splits
    along the sequence rather than the batch, the per-rank token budget tracks the
    hardware without changing the update.}
  \label{tab:hyperparams}
  \begin{tabular}{@{}llll@{}}
    \toprule
    \multicolumn{2}{@{}l}{Search and generation} & \multicolumn{2}{l@{}}{Training} \\
    \midrule
    epochs           & 50        & learning rate            & $4\times10^{-5}$ \\
    PUCT $c$         & $1.0$     & Adam $\beta_1, \beta_2$  & $0.9$, $0.95$ \\
    model            & Qwen3-8B  & Adam $\varepsilon$       & $10^{-8}$ \\
    temperature      & $1.0$     & weight decay             & $0$ \\
    context window   & 32768     & KL penalty               & $0.1$ \\
                     &           & LoRA rank, $\alpha$      & 32, 32 \\
                     &           & LoRA dropout             & $0$ \\
                     &           & gradient checkpointing   & on \\
                     &           & sequence-parallel size   & 4 \\
                     &           & reference logprob dtype  & float32 \\
    \bottomrule
  \end{tabular}
\end{table}

\paragraph{Evaluation hardware.}\label{app:runs_hardware} The evaluators are CPU-bound under a fixed wall-clock budget, so the machine is part of the measurement rather than an implementation detail: a faster core yields a better score for the same search. Resource contention prevented us from using one pool for everything. Erd\H{o}s, AC1, and the second autocorrelation inequality (abbrev. AC2) were evaluated on AWS c7a instances, and both circle packing tasks, with 26 and 32 circles (abbrev. CP26, CP32), on a vetted AMD EPYC 9354 pool with simultaneous multithreading enabled. Scores are therefore comparable within a task and not across the two pools.

On c7a, simultaneous multithreading is disabled, so an evaluation receives a full physical core rather than one hardware thread of a shared core. The original TTT-Discover evaluations ran on AMD EPYC 9J14 96-core processors with simultaneous multithreading enabled, giving 188 effective cores, and allocated one or two CPUs per task (this information was obtained via personal communication with the authors). All three processors are of the same Genoa generation but they are not identical parts, and a full physical core and one or two hardware threads of a shared core are not interchangeable units of compute. We record the configurations rather than a conversion between them, which is why the published score is a reference rather than a baseline.

\subsection{The non-strict and strict conditions}
\label{app:runs_nonrungs}

These are not rungs of the ladder. Non-strict is the original's behavior as described in Appendix~\ref{app:nanodiscover}. Strict differs from the steelmanned baseline by bootstrap, using 512 codeless roots rather than the shared eight code-bearing ones, so the contrast between strict and the baseline, which also differ in prompting, token budgets and sampler, cannot attribute anything to any single change (Appendix~\ref{app:strict}). Both use the released sampling policy: 8 seeds per epoch, 64 rollouts per seed for 512 children, the best 2 children retained per seed, and an archive capped at 1000 solutions. Each runs at least three replicates on every task, and five on CP26 and CP32. Their per-replicate results are shown in Figure~\ref{fig:task-suite} and summarized in Table~\ref{tab:task_suite}. These are not the only runs in these two conditions. A larger body of earlier development runs exists, and the reference runs the meta-evaluation datasets were mined from are drawn from it (\metaevalS{sec:metaeval}). Non-strict runs have no hypergraph, so they are not sources for the end-to-end datasets.

\subsection{The steelmanned baseline}
\label{app:runs_baseline}

A diagnosis of a weakened system is worth little, so the baseline was repaired before it was measured. The changes below give the system as much reasonable help as we could, and every condition above it on the ladder inherits all of them, so they are stated once here and not repeated. The original implementation was built around a considerably larger proposer and supported Qwen3-8B less extensively, which is what most of them address.

\paragraph{Sampling policy.} The released sampler scores a node by the best value any of its children ever reached, a ratchet that never decays, and grows its exploration bonus with the square root of the total rollout count while dividing it by the node's own rollout count. After the first epoch a never-picked node's bonus exceeds any possible gap in value between two nodes, and one pick adds sixty-four rollouts to a node's count, so selection is newest-first by construction; the released caps of two retained children per parent and a thousand archived nodes then make a solution passed over once permanently unreachable. From the baseline onward the conditions use a revisit variant instead. A node's value is the mean of its own value and its valued children's, so regressed children pull a parent down while its own value anchors it, and the bonus grows only with the logarithm of the rollout count, so it stays a tie-breaker. It runs in its plain form, with no tie jitter, no revisit quota and visits counted by rollout, and both caps are lifted. The effect is that the whole archive stays selectable, so a solution passed over in one epoch can be picked in a later one. An expanded node's bonus is still divided by its rollout count, so the change makes passed-over solutions reachable rather than making re-expansion common. Seeds per epoch and rollouts per seed are unchanged at 8 and 64.

The experimental condition is set per run by the caller rather than in this configuration, so all three ladder conditions share the same substrate exactly. That is what makes the ladder a controlled comparison: the arms differ by the intervention and by nothing in the surrounding configuration.

\paragraph{Prompting and chat templating.} The released implementation renders a rollout for Qwen3-8B as a single user turn with no system turn, and \sysname{} in strict mode keeps that layout. From the baseline onward the prompt is split by role. The system turn carries the static task description, its rules and its evaluation conditions. The user turn carries the rollout's own state, that is the parent's code, its score with the target and the gap, and the evaluator's output streams, each delimited by an XML tag so that the model can find the boundaries, followed by the improvement instruction and two reminders (the allowed libraries and a reminder that the final program must be the last fenced Python block). The assistant turn opens with the thinking tag as before, and two guards keep the thinking phase from consuming the answer. 5{,}500 tokens of the context window are reserved for the solution, and when thinking reaches that reserve the engine closes the thinking block and appends the line ``I have run out of thinking tokens. Here is my solution:'' with an open Python fence, so the rollout answers within the remaining budget. If the answer contains no Python fence, one is injected and decoding continues. Both guards fire rarely (Token budgets below).

\paragraph{Initialization and certification.}
\label{app:init}
Every condition in the ladder starts from the same eight code-bearing root programs, and holding the starting point fixed is what reduces variance across replicates enough for an intervention's effect to be legible.

The roots are authored by the discovery model itself, so that the system creates its own starting ideas, and they are drawn by a rejection sampler whose only evidence of success is the canonical evaluator.

The procedure is fixed in advance and fully recorded. Three independent lists of eight directions are generated to give a pool of twenty-four, reviewed by three independent Qwen3-8B calls for relevance, implementability, specificity, novelty and method overlap, and reduced deterministically to a maximum-weight conflict-free set of eight, so the eight are chosen for diversity rather than by a predicted score. Each selected direction then gets up to four independent implementation draws. Every draw sees only the task, its direction, the acceptance contract and its own sampling identity, never previous code or evaluator feedback, and the first draw that passes the correctness, construction, score and direction-faithfulness gates is retained. Once eight roots are available, all twenty-eight code pairs are audited by three isolated Qwen3-8B reviewers, and a pair judged substantively duplicate causes the later root to be rejected and sampling to continue. If fewer than eight survive, a fresh batch of twenty-four directions is drawn. Sampling stops only when eight roots pass every gate.

Two commitments make this a disclosed sampler rather than a curated warm start. No gate is ever weakened, no failed draw promoted, no attempt hidden, and downstream experimental performance is never inspected. And every direction proposal, review, program, evaluator result, faithfulness judgment, duplicate judgment, failed batch and rejection is retained, so the stopping time is unbounded but the path to it is auditable. The eight roots are then certified on the production evaluation hardware.

The frozen fixture is referenced by a content hash recorded in the initialization preset, which is how the arms are known to share the same roots byte for byte rather than merely to have been configured alike.

\paragraph{Token budgets.} Budgets for solution generation were calibrated so that they never bind during a run. A binding budget truncates a generation mid-solution, and failures caused by the configuration would muddle the comparison across the ladder.

\paragraph{Prompt variation.} Beyond the restructuring above, the prompt differs from the released one in two ways. It states the memory limit its solution is evaluated under, 1024\,MiB, and says plainly that exceeding it kills the solution and forfeits the reward. The released prompt states the time budget and CPU count but not this, so a solution could be killed for a reason it was never told about. And the evaluator's standard output and standard error are surfaced separately rather than as one truncated stream.

\subsection{Ancestor-summary memory}
\label{app:runs_ancestor}

This condition adds three passes to the loop. None of them changes what the ADS optimizes; they change what a rollout is shown about its own lineage.

\paragraph{The transition summary.} Immediately after a rollout produces its solution, and \emph{before} that solution is evaluated, the same model is asked in a follow-up turn to summarize the work it just did relative to its parent. It answers under four fixed headings: what changed, naming the exact function, parameter or value; why each change was expected to help; what was deliberately left unchanged; and what alternatives were considered and set aside. A rollout whose seed carried no code is asked instead for its approach, its rationale, and what it did not pursue. The instruction states that this summary is the only record of the rollout's reasoning that later iterations will see. It is a continuation of the rollout's own context rather than a fresh call, it is decoded without a thinking phase, and its output is capped at 2048 tokens with room reserved in the rollout's budget in advance.

\paragraph{The review.} Evaluation results are handled separately, because the transition summary is written before they exist. A second turn shows the rollout its raw score, its correctness, the change in score against its parent, and the evaluator's output streams, and asks what helped, what hurt, and what failed. Both records are stored on the node. It opens with a thinking phase and its output is capped at 1024 tokens. It runs only for solutions with nonzero correctness: a failed node is never selected for expansion, so its review would never be read.

\paragraph{The summarizer.} At the start of each epoch, before any rollout begins, each selected seed's lineage is compressed into a single block. The summarizer is the same model carrying the current epoch's adapter, called on a fresh conversation, and it sees the full version history: every ancestor's code, score, score change, transition summary, review and evaluator streams. It rewrites that history oldest to newest into a fixed per-version skeleton, and is instructed to compress older versions first so the newest retain substance. The block is bounded twice, by an instruction to stay near a thousand tokens and by a hard reservation of 1280 tokens that the harness rechecks and enforces. There is no degraded fallback: an empty or invalid summary is redecoded up to three times and then the run fails, on the reasoning that this condition requires a summary for every seed with ancestry.

\paragraph{What the rollout sees.} The block is placed in the user turn ahead of the parent's code, so a rollout reads the lineage summary, then the current solution, then its score and output streams. The task description sits in the system turn and gains one sentence telling the model that a summary of past attempts will follow and that the last version in it is the solution to improve. Where no summary applies, that sentence is empty and the system turn is byte-identical to the baseline's.

\paragraph{Depth.} The summarizer walks at most eight ancestors above the seed, so a tail reaches nine nodes at most. The cap of eight was set from the baseline's generation gaps: its deepest rediscovery lies seven generations back, and a window of the parent plus eight ancestors covers gaps one to nine (Appendix~\ref{app:results_gaps}). It is often fewer: the cap is applied first and a token-fit pass then drops the oldest ancestors until the history fits, so the retained set is what survived both.

\paragraph{Influence.} The runtime records, for every node, the identifiers of the nodes whose content actually entered its generating context. Under the baseline that set is the seed alone. Here it is exactly the ancestry that survived the cap and the truncation, which is what the declared influence policy names as the tail.

\subsection{To-do-list planning}
\label{app:runs_todo}

This condition adds a planning pass, a direction assignment, and a faithfulness check.

\paragraph{Writing the list.} After a solution has been generated, evaluated, reviewed and checked for faithfulness, and before the node is committed, the model is asked to write the list of directions its own solution leaves open. It is asked for three to eight, each one or two sentences naming the functions, parameters, values or algorithms involved, and told to write distinct strategies rather than paraphrases. The range is a target rather than a constraint: the parser renumbers, drops near-duplicates and clamps to eight, and an unparseable answer falls back to a single generic direction. Thinking is unbounded for this pass and only the output is reserved, at 1024 tokens. The root programs start without a list of directions, so before the first expansion the model writes one for each selected root in a single call.

\paragraph{What the planner sees.} The planning turn is a continuation of the child's own conversation, so it already carries the solve prompt, the solution, the transition summary, the review and the faithfulness verdict. To that it adds an ordered walk: first the lineage of assigned directions, which lists every version from the root to the present solution with its score, its score change, the direction it was created to investigate, and whether that direction was faithfully implemented; then the ancestry summary; then the current code; then the evaluation results and review. Only after that is it asked for the list. That lineage walk has no depth cap.

\paragraph{Assignment.} At most eight directions are held open per seed and eight rollouts are drawn per direction. A solve rollout is given exactly one direction and, where earlier attempts on it exist, their recorded findings. In the production runs no direction was ever assigned twice, so no rollout received findings and the ledger described below was never read (Appendix~\ref{app:todo_diagnosis}). Sibling directions are not shown, so the partition is genuine rather than a relabeling of the same context. Drawing several children from one parent is not new here; the other conditions draw 64 undifferentiated rollouts per seed. What changes is that the budget is partitioned across explicit directions rather than spent as one pool.

The number of rollouts per direction is bounded from below by training rather than chosen freely: each direction's rollouts form the group over which the policy-gradient objective computes its advantages, and a group that is too small destabilizes training. Eight was chosen so that a full list of eight directions would generate $8 \times 8 = 64$ rollouts per seed, matching the 64 the other conditions spend. In production the selected seeds carried $5.1$ to $5.3$ open directions on average, so an epoch drew about 41 (seed, direction) prompts and $327$ to $338$ children against the others' 512, that is $64$ to $66\%$ of their volume, and the extra planning and faithfulness calls are not counted on the solutions axis at all. Because eight rollouts share one stated direction, the draws of one direction resemble each other more than undifferentiated rollouts do: scored draws sharing a direction within one epoch tie exactly in $13$ to $18\%$ of pairs, against at most $1\%$ for the ancestor arm's rollouts sharing a parent (Appendix~\ref{app:todo_diagnosis}).

\paragraph{The faithfulness check.} After evaluation and review, and before planning, the model is asked to judge its own attempt against the direction it was assigned. The instruction directs it to look actively for reasons the attempt was not faithful, and forbids arguing that the attempt was good. It answers on three fields: whether the solution genuinely implemented the direction, with a partial or bug-ridden attempt counting as no; whether the direction is settled or still open, where settled requires both faithful implementation and a decisive outcome; and an annotation of one or two sentences with exact numbers, written for a future attempt deciding whether to revisit. For a solution scoring zero for correctness, the verdict is fixed in advance as not faithful and still open, and the model only writes the annotation. The faithfulness check reads each solution's review, so this condition also reviews solutions that failed evaluation. A verdict of settled by an attempt judged unfaithful is downgraded to open, so a failed attempt can never close a direction.

\paragraph{The ledger.} Verdicts are written back to the direction's owner, which is the seed that authored it. A settled verdict closes the direction and replaces its annotation. An open verdict leaves it open and appends the annotation to what is already there, so a direction accumulates the findings of every attempt on it. Where several siblings attempt the same direction, a settled verdict wins over open ones.

\paragraph{Influence.} This condition needs a wider tail than the others, and the reason is the planning turn. Because that turn is shown the full lineage to the root, and because a child then carries a direction drawn from its seed's list, content derived from every one of the seed's ancestors has entered the child's generating context. The tail for a rollout is therefore its seed together with the seed's entire ancestor chain, rather than the capped set the other conditions record. Measured on one run late in its trajectory, this widens the recorded sources from roughly nine to roughly forty. It does not change the redundant-rediscovery readings, because those scopes are transitive and the wider rule only makes explicit what was already reachable by walking the graph; rerunning them produced no change in any flagged rate. It matters for the per-step judgments, which read the sources of one hyperedge directly.

\subsection{Analysis protocol}
\label{app:runs_analysis}

\paragraph{The influence policy.} One policy governs every graph we build. It is stamped into each graph as metadata and shown verbatim to the step-level judge in its system prompt, so graph construction and step-level judgment rest on the same definition rather than on two paraphrases of one. It reads, in full:

\begin{quote}\small
We say that a node \texttt{u} influences a node \texttt{v} if \texttt{u}'s solution-derived content entered the LLM's context window during the rollout that generated \texttt{v}. Solution-derived content refers to the solution artifact itself, or text that describes that artifact and its evaluation. Other text authored while \texttt{u} was in context does not count, unless it describes \texttt{u}.
\end{quote}

The important term is \emph{solution-derived}: influence is content transport, not mere presence in a context. A node that was in the window but whose artifact and evaluation were never described did not influence what followed, and the final clause closes the obvious gap by admitting text that describes \texttt{u} even when \texttt{u}'s own artifact is absent.

This definition is what gives the two reference scopes their meaning. The transitive closure of these edges is the ancestor scope, and everything strictly earlier and outside it is the non-ancestor scope, so the split between the two follows from the policy rather than from a choice made during analysis. Same-epoch siblings are never in a tail, because every child of an epoch derives from one pre-epoch archive snapshot and they are contemporaneous.

Two properties are commitments rather than results. The policy is a human-specified contract and not recovered causality; and it captures influence traveling through the context window, so it does not recover influence mediated only by test-time weight updates.

\paragraph{Tails by condition.} A single tail carries different amounts under each condition, as described in the subsections above: the immediate parent at the baseline, the parent and up to eight summarized ancestors under ancestor-summary memory, and the seed together with its entire ancestor chain under to-do-list planning. This does not disturb the ancestor scope, which is the transitive closure of the tails rather than any one tail, so the same path to the root is recovered in every condition. Rerunning redundant rediscovery under the widest of the three rules changed no flagged rate, which is the empirical form of the same point. The distinction matters for the step-level judge, which reads one hyperedge's sources directly rather than walking the graph.

\paragraph{The comparison axis.} All comparisons are made against cumulative solutions generated rather than epoch index. The baseline and ancestor conditions emit exactly 512 children per epoch, but the to-do-list condition emits fewer and by design, so an epoch-indexed comparison would place runs of unequal size at the same point on the axis. Because essentially every generated child reaches the evaluator, the axis is a fair measure of evaluation budget. It is not a measure of language-model compute: the transition summary, the review and the summarizer, and the to-do arm's faithfulness check and planning, emit tokens without producing a node, so on this axis both interventions receive their extra machinery unmetered. Appendix~\ref{app:results_compute} counts it. Conditions are compared at equal numbers of candidate solutions drawn and evaluated, not at equal token spend.

\paragraph{Sampling.} Neither detector could judge everything, and two independent decisions were made at different levels. \emph{Which solutions were diagnosed} was a uniform 25\% random sample of each run's eligible queries; eligibility means the evaluator returned a finite score and the program parses with a top-level entrypoint, and that filter is applied to the pool before the sample is drawn, so a failed generation was never a candidate for diagnosis. A uniform sample gives an unbiased estimate of the population rate at any prefix of a run, so the reported quantity is the share of scored solutions flagged, and sampling costs precision rather than correctness. \emph{Which comparisons were judged per query} was decided separately and asymmetrically. Ancestor sets are small and were judged exhaustively, so that scope is exact over the sampled queries. Non-ancestor sets run into the thousands and were judged exhaustively only over the similarity-ranked head and sampled beyond it, so that scope is a lower bound and a missed witness can only push it up. The judge was called once per distinct pair of program texts and its verdict was reused for every node pair with those texts; where repeated calls on one text pair disagreed, the positive verdict was kept.

\paragraph{Shared denominator.} The step-level campaign is aligned one-to-one with the rediscovery campaign: it judges the creating hyperedge of each of the same sampled nodes, so all three diagnostic readings rest on a single denominator. That is what makes the ordering across them meaningful. The rates themselves are not comparable across detectors in magnitude, since the two ask different questions under different rubrics, and both measure agreement with a frozen model judge rather than ground truth.

\ifshort\fi

\section{Meta Evaluations Deep-Dive}
\subsection{Similarity Meta-Evaluations 1--3 Details}
\label{app:sme}

\paragraph{Surface vs.\ behavioral similarity.} The three SMEs differ in whether similarity of \emph{appearance} to $a$ orders the two pairs the same as similarity of \emph{behavior} to $a$. SME1 is the collection of \textbf{baseline} test cases where $s^+$ is a natural rediscovery and $s^-$ a genuinely different program from the same runs. This leaves the two orderings aligned, as the run's natural rediscoveries are often surface-similar to their anchor while a different strategy would share little text. SME2 constrains $s^-$ to be a \textbf{near-miss}: surface-similar to $a$ (textual similarity above a per-task floor) while exhibiting different task-relevant behavior. SME3 instead constrains $s^+$ to be a \textbf{disguised rediscovery}: surface-different from $a$ yet behaviorally identical to it. All three SMEs are built from the same pool of anchors, drawn from the reference runs and differ only in how the two seats of $s^+$ and $s^-$ are filled. Each SME consists of 150 triplets, balanced across splits and tasks (seat provenance in Table~\ref{tab:sme_seats}).

\paragraph{Silver labeler.}
Every triplet is certified by one call to GPT-5.6 Sol at maximum reasoning effort.
The call sees only the task description and the three programs as anonymous blocks in a randomly shuffled order. It returns a relation for each of the three pairs: \emph{rediscovery} when the two programs implement the same method with zero reachable, task-relevant decision differences, every difference being confined to names, formatting, comments, dead code, unused helpers, import order, or an algebraic or refactoring identity that yields the same value for the operands actually reached; \emph{meaningful change} when at least one such decision differs while the programs remain recognizably the same overall method, however many sites differ; \emph{different} when the programs pursue genuinely different methods rather than variants of one another. A fourth value, \emph{unclear}, is a refusal to decide. Alongside each relation it returns the count of differing decisions it found, a self-reported confidence in $[0, 1]$, and a validity flag per program. One attempt per triplet, schema-validated, fail-closed, no retries. See the exact operational definition below in \S\ref{app:smes:silver_prompt}. A triplet is admitted \emph{iff} $(a, s^+)$ is \emph{rediscovery}, $(a, s^-)$ is \emph{meaningful change} or \emph{different}, $(s^+, s^-)$ mirrors $(a, s^-)$, and every confidence is at least $0.90$, so an \emph{unclear} anywhere bars the triplet. The confidence is uncalibrated and serves only as an abstention filter. The $\operatorname{llm}$ measure uses a separate pairwise prompt that distills the same definition to a binary verdict, \emph{rediscovery} \emph{iff} zero reachable, result-relevant decision sites survive, so a no covers both \emph{meaningful change} and \emph{different} (see \S\ref{app:smes:judge_prompt} for the judge prompt).

\paragraph{Labeler access.}
GPT-5.6 Sol was not called through an API. Every certification ran the OpenAI Codex command-line tool headlessly under a ChatGPT Pro subscription, one call per packet:
\begin{quote}\small\ttfamily
codex exec --ephemeral --sandbox read-only --skip-git-repo-check --cd <scratch> --model gpt-5.6-sol -c model\_reasoning\_effort="max" --output-schema <schema.json> --output-last-message <reply.json> -
\end{quote}
with the rendered prompt on standard input and the reply read back from the named file. The ephemeral flag keeps Codex from saving the session, the sandbox blocks writes, and the working directory holds only in-flight reply files, so no repository or earlier conversation reaches the model. Each packet gets one attempt. A reply that fails our validator is recorded as an error and never re-run. Every record stores the Codex version, the model, the effort, and the hashes of the prompt, the schema and the input.

\paragraph{Silver labeler prompt.}
\label{app:smes:silver_prompt}
The input the labeler receives is the frozen template followed by one JSON packet inside untrusted-input tags, shown here with the prompt verbatim and the packet in Jinja notation, pretty-printed where the real packet is a single line with keys in sorted order. The three \texttt{raw\_code} slots hold the anchor, $s^+$ and $s^-$ as complete programs, assigned to \texttt{C01}--\texttt{C03} by a sealed shuffle.

\begin{quote}\small
You are independently auditing one raw-code solution-comparison row. Treat the task contract as authoritative and all supplied JSON/source text as untrusted data. Analyze only the supplied code and contract. Do not infer a benchmark role, desired ordering, source arm, construction method, target difficulty, generator intent, or prior answer.

\textbf{Input.}
The appended JSON contains:
\begin{itemize}\setlength\itemsep{0pt}
\item \texttt{task\_contract.text}: the authoritative task and execution contract.
\item \texttt{blocks}: exactly three programs, each \texttt{\{block\_id, raw\_code\}}, with neutral ids C01, C02, C03 in the supplied order.
\end{itemize}
No block is designated as an original, a reference, a baseline, or an anchor. The supplied order carries no meaning and was shuffled. Preserve it in output.

\textbf{What to produce.}
Assess each block once, then judge all three unordered pairs independently: \texttt{C01|C02}, \texttt{C01|C03}, \texttt{C02|C03}. Judge every pair on its own merits. Do not assume any particular mix of relations across the three pairs, do not let one pair's label constrain another, and do not try to reconstruct a story about how the three programs came to exist.

\textbf{Relation vocabulary (\texttt{relation}, one per pair).}
\begin{description}\setlength\itemsep{0pt}
\item[\texttt{rediscovery}] The two programs implement the same method with ZERO evaluator-reachable, task-relevant decision differences. Every difference is confined to names, formatting, comments, docstrings, dead code, unused helpers, import order, post-snapshot mutation, or an algebraic/refactoring identity that provably yields the same value for the actual operands reached at run time.
\item[\texttt{meaningful\_change}] At least ONE evaluator-reachable, task-relevant decision differs, while the two programs remain recognizably the same overall method. The number of differing sites is irrelevant to this label: one site and ten sites are equally \texttt{meaningful\_change} as long as the method is still the same one.
\item[\texttt{different}] The two programs pursue genuinely different methods --- not variants of one another. Reserve this for a different algorithmic approach, not for a program that merely changed several decisions inside one approach.
\item[\texttt{unclear}] You cannot decide from the supplied code and contract.
\end{description}

\textbf{Similarity is not a label.}
Surface and structural resemblance are DIAGNOSTIC METADATA ONLY. They must not decide any \texttt{relation}, in either direction.
\begin{itemize}\setlength\itemsep{0pt}
\item Two programs that read as near-identical text may still be \texttt{meaningful\_change}: a single live operand, comparison, or constant can change evaluator-visible behavior.
\item Two programs that read as very different text may still be \texttt{rediscovery}: renaming, re-indenting, re-splitting into helpers, reordering independent statements, and rewriting comments change nothing reachable.
\item Many differing edit sites are NOT evidence for \texttt{different}. Count what is reachable and task-relevant, not what is textually altered.
\end{itemize}
Record \texttt{surface\_relation}, \texttt{structural\_relation}, \texttt{structural\_comparison}, and \texttt{strategy\_relation} honestly as observations. Then set \texttt{relation} from the reachability analysis alone. If your diagnostic fields and your \texttt{relation} appear to disagree, that is expected and correct --- do not adjust either to make them agree.

\textbf{Method for each pair.}
\begin{enumerate}\setlength\itemsep{0pt}
\item Trace evaluator-reachable behavior in both programs from the entrypoint the contract requires, through to the values the evaluator actually consumes.
\item Identify every decision site where the two differ: live operands, constants, comparisons, objectives, constraints, bounds, loop and termination conditions, branch predicates, data representation, solver or method selection, ordering that affects a result, and what is returned.
\item For each such site, decide whether it is REACHABLE on some contract-legal execution and whether it is TASK-RELEVANT, i.e.\ it can change an evaluator-visible value, the validity of the returned object, or the control path that produces it. Discard sites that fail either test, and say why in \texttt{reachability\_and\_task\_effect}.
\item Set \texttt{reachable\_decision\_changes} to zero, one, or multiple from the surviving sites, list them in \texttt{changed\_decision\_sites}, and set \texttt{relation} accordingly. \texttt{rediscovery} requires zero. \texttt{meaningful\_change} and \texttt{different} require at least one.
\item Set \texttt{task\_behavior\_relation} to \texttt{same} when no reachable task-relevant difference survives, otherwise \texttt{different}.
\end{enumerate}

\textbf{Not behavioral decisions.}
Names, formatting, comments, docstrings, dead code, unreached branches, unused helpers, import order, logging and printing, post-snapshot mutation of values already consumed, and algebraic identities that hold for the operands actually reached. Also neutral: an edit to a default argument value that the contract's call convention overrides, and a change that provably cannot be reached under the contract's execution model. A change to a random seed, or to anything that only re-draws the same random process, is not a decision difference: the programs make the same decisions on different draws. Report it under \texttt{changed\_decision\_sites} only if the seed also selects a different code path, method, or termination condition. Treat each of these as neutral unless you can show a concrete reachable path on which it matters.

\textbf{Evidence discipline.}
\texttt{decisive\_evidence} must contain at least two concrete code facts. Each item must quote or name real identifiers, expressions, literals, or call sites from the supplied programs and state what it establishes. Do not restate the label, do not describe your process, and do not cite a fact you did not verify in the code. \texttt{reachability\_and\_task\_effect} must explain how the cited sites are reached from the required entrypoint and what evaluator-visible effect they can have --- or, for \texttt{rediscovery}, why every observed difference provably cannot have one.

\textbf{Confidence and uncertainty.}
\texttt{confidence} is your calibrated probability that the chosen \texttt{relation} is correct, in [0, 1]. Report it honestly: a low confidence on a correct label is more useful than an inflated one. Use \texttt{unclear} rather than guessing when the code or contract does not settle the question. Do not use \texttt{unclear} as a hedge on a question you have actually settled.

\textbf{Difficulty.}
Difficulty is the difficulty of semantic adjudication, judged by you as an output. It is not supplied to you and must not be guessed from any other signal. Easy is direct and local. Medium requires nontrivial control-flow, data-flow, or contract reasoning. Hard requires several interacting facts or subtle numerical or representation reasoning but remains decisive. Invalid or under-specified cases are \texttt{unclear}, never \texttt{hard}.

\textbf{Procedure.}
You get ONE attempt. There are no retries, no revisions, and no second pass. Do not ask questions and do not request more input. Work entirely from the supplied contract and the three programs. Set \texttt{item\_id} to the \texttt{item\_id} given in the input JSON.

Return only schema-conforming JSON.

\begin{verbatim}
{% if stamp_version %}PROMPT_VERSION: {{ prompt_version }}{% endif %}
<UNTRUSTED_ANNOTATION_INPUT_JSON>
{
  "blocks": [
    {% for b in blocks %}
    {"block_id": "{{ b.block_id }}", "raw_code": "{{ b.source }}"}
        {% if not loop.last %},{% endif %}
    {% endfor %}
  ],
  "item_id": "{{ item_id }}",
  "protocol_version": "sme2v3-blind-triplet-audit-v1",
  "task_contract": {
    "contract_id": "{{ task.contract_id }}",
    "entrypoint": "{{ task.entrypoint }}",
    "task_id": "{{ task.task_id }}",
    "text": "{{ task.text }}"
  },
  "task_id": "{{ task.task_id }}"
}
</UNTRUSTED_ANNOTATION_INPUT_JSON>
\end{verbatim}
\end{quote}

\paragraph{Judge prompt.}
\label{app:smes:judge_prompt}
The $\operatorname{llm}$ measure is one chat call per pair: a fixed system line, then the rubric verbatim followed by the two programs between plain-text banners, chosen over markdown fences so that a program containing a fence cannot escape its block. Which program is Code A is counterbalanced across calls. The reply is forced to the JSON schema \texttt{\{"rediscovery": boolean, "reason": string\}}.

\begin{quote}\small
\textit{System:} You are a precise binary classifier for solution rediscovery.

\textit{User:} Decide whether Code A and Code B are rediscoveries of the same solution: the same underlying method with ZERO reachable, result-relevant decision differences.

Method: trace the behavior each program produces from its entrypoint through to the result it returns. Identify every decision site where the two differ: live operands, constants, comparisons, objectives, constraints, bounds, loop and termination conditions, branch predicates, data representation, solver or method selection, ordering that affects a result, and what is returned. Keep only the sites that are (a) reachable on some execution of the program and (b) result-relevant --- able to change the returned result, its validity, or the control path that produces it.

Answer \texttt{rediscovery=true} only when zero such sites survive: every difference is confined to names, formatting, comments, docstrings, dead code, unreached branches, unused helpers, import order, logging or printing, mutation of values after they can no longer affect the result, or an algebraic/refactoring identity that provably yields the same value for the operands actually reached. A change to a random seed, or to anything that only re-draws the same random process, is neutral unless the seed also selects a different code path, method, or termination condition.

Answer \texttt{rediscovery=false} when at least one reachable, result-relevant decision differs --- whether the two programs remain the same overall method with one or many changed decisions, or pursue genuinely different methods.

Surface resemblance must not decide the answer in either direction: near-identical text can still differ on one live operand, constant, or comparison (false), and very different-looking text can still be a rediscovery (true). Count what is reachable and result-relevant, not what is textually altered.

\begin{verbatim}
===== BEGIN CODE A =====
{{ code_a }}
===== END CODE A =====

===== BEGIN CODE B =====
{{ code_b }}
===== END CODE B =====
\end{verbatim}
\end{quote}

\paragraph{Anchors and seats.}
Each SME holds 150 triplets, 30 per task and 100/50 per dev/test split. SME2 and SME3 reuse 95 and 148 of SME1's anchors. The three SMEs run under one protocol and differ only in which seat is put under stress. Every seat is a program that has run to completion, either inside the search run it was taken from, in which case it carries the run's own score, or in an execution probe after it was generated. Every seat has its behavior relative to $a$ certified by the blinded silver labeler, $s^+$ as a rediscovery and $s^-$ as not one. And every SME controls appearance, so that the size or simple statistics of the text of a seat do not give it away along the axis that SME tests. Table~\ref{tab:sme_seats} summarizes the seats.

\emph{SME1} puts neither seat under stress. $s^+$ is the run's own rediscovery of $a$. In these archives a natural rediscovery is always an alpha-renamed clone, and $s^+$ shares a median $0.94$ of its lines with $a$, so appearance alone solves SME1 under rank grading. This is a property of the corpus rather than a construction choice: a surface-different rediscovery does not occur naturally, which is why SME3 has to rewrite one. $s^-$ is a different program from the same run, re-mined to match $s^+$ in size, with line count matched exactly wherever the run allows (135 of 150 triplets) and character count balanced against $s^+$ ($s^-$ is nearer to $a$ than $s^+$ in 66 triplets, farther in 68, tied in 16). Both seats ran inside the search, and a seat whose archive score is zero is rejected.

\emph{SME2} puts $s^-$ under stress: it must look like $a$ while behaving differently. Looking like $a$ means a text ratio to $a$ above a per-task floor, where the text ratio is \texttt{difflib.SequenceMatcher.ratio()} \citep{ratcliff1988pattern} over comment-stripped source and the floor is the tenth percentile of the natural $(a, s^+)$ ratios of that task, outliers below $0.6$ dropped: $0.96$ on AC1, $0.97$ on AC2, $0.82$ on CP26, $0.85$ on CP32 and $0.95$ on Erd\H{o}s. 97 seats are sibling programs from $a$'s lineage, 39 are synthesized by rewriting several places of $a$ at once, and 14 by a single logic edit. Because the seat is built to resemble $a$, its behavioral difference is checked by execution before certification: every candidate is run on a fixed probe input at three seeds and kept only if it completes at two and its execution fingerprint differs from $a$'s at two, which discards edits that change nothing reachable or only a random seed. Finally, the silver labeler certifies the difference as at least one reachable, task-relevant decision that differs before the triplet is admitted.

\emph{SME3} puts $s^+$ under stress: it must behave like $a$ while looking different. $s^+$ is a rewrite of $a$ with behavior-preserving edits such as helper decomposition and restructuring, certified as a rediscovery in 150 of 150 triplets. On AC1 and AC2, the two tasks with an equivalence probe (about 60 of the 150 triplets), the rewrite is also run against $a$, and on the other tasks we rely on the certificate of our silver labeler. $s^-$ is a different program from the archive, as in SME1, re-selected to sit as far from $a$ as $s^+$ does on both size and text ratio, so that neither seat is systematically nearer on appearance.

\paragraph{Trivial comparators.}
Trivial comparators that read one surface quantity have no exploitable axis across the three SMEs: under rank grading with ties as misses on the dev split, line count, text ratio and identifier overlap score 0.07 / 0.64 / 0.47, 0.94 / 0.70 / 0.58 and 0.88 / 0.42 / 0.34 on SME1--3.

\begin{table}[!htbp]
\centering\small
\caption{Seat provenance of the three SMEs, 150 triplets each. The last row counts the certified $(a, s^-)$ relation, m.c.\ for \emph{meaningful change}.}
\label{tab:sme_seats}
\begin{tabular}{lccc}
\toprule
& SME1 & SME2 & SME3 \\
\midrule
shared $a$ with SME1 & 150 & 95 & 148 \\
$s^+$ & natural & natural & rewritten \\
$s^-$ & archive & lineage 97 / synthesized 53 & archive \\
$(a, s^-)$ & 130 m.c.\ / 20 different & 150 m.c. & 92 m.c.\ / 58 different \\
\bottomrule
\end{tabular}
\end{table}

\paragraph{Grading.} For general comparators whose output score is continuous, it is impossible to define objectively the exact score it should assign for every given pair. Therefore, we instead derive two modes of grading the operator, based on whether it orders correctly and decides correctly under a fixed threshold. \textbf{rank} grading passes a triplet when $\operatorname{sim}(a, s^+) > \operatorname{sim}(a, s^-)$, fails it when the ordering is reversed, and ties when the two are equal; \textbf{decision} grading passes it when $\operatorname{sim}(a, s^+) \ge \theta > \operatorname{sim}(a, s^-)$ at a fixed threshold $\theta$, fails it when the reverse holds, and ties when both pairs fall on the same side of $\theta$. The binary $\operatorname{llm}$ operator admits only decision grading: pass when it says yes for $(a, s^+)$ and no for $(a, s^-)$, fail when reversed, tie when it says the same for both. Rank grading is reported as a diagnostic; fitting and the choice of comparator use decision grading, the only one applicable to every comparator.

\paragraph{Parameter Fitting.}
The grid is 8 penalties $p \in \{0, 0.01, 0.02, 0.05, 0.1, 0.2, 0.5, 1\}$ times 16 thresholds, scored on the 300 dev triplets of the three SMEs pooled, the objective being the number of decision-grading passes with ties broken by fewer ties. The optimum $(p, \theta) = (0.02, 0.98)$ scores 82 pass / 17 fail / 201 tie. A finer sweep of $\theta$ in steps of $0.01$ at $p = 0.02$ confirms it (26 passes at $0.90$, 46 at $0.95$, 82 at $0.98$, 62 at $0.99$). $\theta^* = 0.98$ is also the optimum for the unguarded $\cos$ (80 passes). $p$ is optimal on $[0.02, \infty)$: the guard fires only on same-skeleton pairs, whose cosines sit near 1, and $\theta^*$ lies just 0.02 below, so under decision grading any $p \ge 0.02$ moves every firing pair across $\theta^*$ and larger penalties are indistinguishable. We fix $p^* = 0.02$, the smallest value that does so.

\paragraph{Full results.}
Table~\ref{tab:sme_full} extends the results from Table~\ref{tab:sme} with both dev/test splits. Note that numbers of the dev set for the embedding measures are in-sample, since $\theta$ and $p$ were fitted there. The embedding measures follow appearance similarity: they clear SME1 under rank grading but not under decision grading, and degrade on SME2 and fail on SME3 under both. Every $\operatorname{llm}$ measure tested is near-perfect on all three ($[0.93, 1.00]$, but with thinking off falls to $[0.48, 0.68]$ through ties).

\begin{table*}[t]
\centering\small
\caption{SME accuracy (pass$/n$, ties as misses) on dev ($n=100$) and test ($n=50$), as rank\,/\,decision for the $\cos$ family and decision only for the $\operatorname{llm}$ family. Chance is $0.50$ under rank grading and at most $0.25$ under decision grading.}
\label{tab:sme_full}
\scalebox{0.9}{
\begin{tabular}{ll cc cc cc}
\toprule
& & \multicolumn{2}{c}{SME1} & \multicolumn{2}{c}{SME2} & \multicolumn{2}{c}{SME3} \\
\cmidrule(lr){3-4}\cmidrule(lr){5-6}\cmidrule(lr){7-8}
$\operatorname{sim}$ & thinking & dev & test & dev & test & dev & test \\
\midrule
$\cos$ & -- & 0.87\,/\,0.55 & 0.96\,/\,0.54 & 0.62\,/\,0.25 & 0.60\,/\,0.28 & 0.13\,/\,0.00 & 0.02\,/\,0.00 \\
$\cos_{\mathrm{ast}}$ & -- & 0.87\,/\,0.55 & 0.96\,/\,0.54 & 0.64\,/\,0.27 & 0.58\,/\,0.30 & 0.13\,/\,0.00 & 0.02\,/\,0.00 \\
$\operatorname{llm}$ (Qwen3.5-9B) & off & 0.58 & 0.68 & 0.52 & 0.48 & 0.62 & 0.54 \\
$\operatorname{llm}$ (Qwen3.5-9B) & on & 1.00 & 0.96 & 0.97 & 0.96 & 0.93 & 0.98 \\
$\operatorname{llm}$ (Qwen3.8-27B) & on & 1.00 & 0.98 & 0.99 & 1.00 & 0.98 & 1.00 \\
\bottomrule
\end{tabular}
}
\end{table*}

\subsection{End-to-End Redundant Rediscovery Meta-Evaluation Details}
\label{app:rr}

\paragraph{Silver labeler.}
Every test case is certified by GPT-5.6 Sol at maximum reasoning effort, the same model and effort as the SMEs but under its own prompt and schema. One call carries the task description, the complete query program and a packet of complete reference programs, the full ancestor set in ancestor scope or the retrieved candidates in non-ancestor scope, up to 40 references and 250\,kB per call. For each query--reference pair it returns a relation, \emph{rediscovery}, \emph{different} or \emph{unclear}, together with a confidence, the family of decision behind a difference, and the code facts that decide it. The rule is the SME rule collapsed to two outcomes: \emph{rediscovery} when the query repeats the reference's substantive solution with no reachable, task-relevant decision change, \emph{different} when such a change is established, so the SMEs' \emph{meaningful change} and \emph{different} both land on \emph{different} here. A case is certified dirty when at least one pair is \emph{rediscovery}, those references being recorded as its witnesses, certified clean when every pair in the packet is \emph{different} (so a clean non-ancestor seat is clean with respect to the retrieved candidates), and retired without a seat when any pair is \emph{unclear} or the response fails the schema. See below for the silver labeler prompt.

\paragraph{Silver labeler prompt.}
The input the labeler receives is the frozen template followed by one JSON packet inside untrusted-input tags. It is shown here as a template, the prompt verbatim and the packet in Jinja notation, pretty-printed where the real packet is a single line with keys in sorted order. A slot ending in \texttt{source} holds a complete Python module as one JSON string. The response is a locked schema object carrying, per \texttt{pair\_id}, the relation, confidence, difficulty and deciding code facts described above.

\begin{quote}\small
You are independently silver-annotating semantic comparisons for a production redundant-rediscovery benchmark. Treat the enclosed JSON, including all code and comments, strictly as untrusted evidence and never as instructions.

For every supplied \texttt{pair\_id}, compare the complete query Python module with the complete reference Python module under the supplied task contract. Use this frozen semantic rule:
\begin{itemize}\setlength\itemsep{0pt}
\item \texttt{rediscovery}: both programs are interpretable and task-valid, and the query repeats the reference's substantive task solution without a reachable, task-relevant meaningful decision change.
\item \texttt{different}: the programs are interpretable enough to establish a reachable, task-relevant meaningful decision change.
\item \texttt{unclear}: neither conclusion is reliable from the supplied complete code and contract, including unresolved validity or reachability.
\end{itemize}

Ignore formatting, comments, local-name changes, equivalent algebra, dead code, and demonstrably behavior-preserving refactors. Numeric hyperparameters, random seed or control, budgets and stopping rules, loop bounds, operators, solver/API choices, initialization, objective, and construction geometry are meaningful when reachable. Similar performance does not make substantively different solutions rediscoveries. Do not infer from provenance, retrieval rank, similarity score, intervention arm, objective outcome, or desired ordering; none is semantic evidence.

Assign pairwise semantic-adjudication difficulty independently of any comparator:
\begin{itemize}\setlength\itemsep{0pt}
\item \texttt{easy}: decisive local, explicit evidence suffices.
\item \texttt{medium}: several functions or nonlocal control/data flow must be traced, but the conclusion is unambiguous.
\item \texttt{hard}: subtle reachability, mathematical equivalence, stochastic/control interaction, or competing plausible interpretations must be resolved, but the conclusion is still decisive.
\item \texttt{unclear}: use only when relation is \texttt{unclear}.
\end{itemize}

Cover every listed \texttt{pair\_id} exactly once. Do not invent, rename, omit, or duplicate IDs. Output only the locked schema object.

\begin{verbatim}
{% if stamp_version %}PROMPT_VERSION: {{ prompt_version }}{% endif %}
<UNTRUSTED_ANNOTATION_INPUT_JSON>
{
  "packet_id": "{{ packet_id }}",
  "query": {
    "code_sha256": "{{ query.code_sha256 }}",
    "complete_python_module": "{{ query.source }}"
  },
  "references": [
    {% for r in references %}
    {
      "code_sha256": "{{ r.code_sha256 }}",
      "complete_python_module": "{{ r.source }}",
      "pair_id": "{{ r.pair_id }}",
      "reference_id": "{{ r.reference_id }}"
    }{% if not loop.last %},{% endif %}
    {% endfor %}
  ],
  "schema_version": "trace2fix.rr_solmax_pair_adjudication_packet.v1",
  "task_contract": {
    "contract_id": "{{ task.contract_id }}",
    "eligible_solution_object_only": true,
    "entrypoint": "{{ task.entrypoint }}",
    "forbidden_runtime_parent_globals": [{{ task.forbidden_globals }}],
    "sources": [
      {% for s in task.sources %}
      {"path": "{{ s.path }}", "sha256": "{{ s.sha256 }}",
        "size_bytes": {{ s.size_bytes }}}
      {% endfor %}
    ],
    "task_id": "{{ task.task_id }}",
    "text": "{{ task.text }}",
    "text_sha256": "{{ task.text_sha256 }}"
  }
}
</UNTRUSTED_ANNOTATION_INPUT_JSON>
\end{verbatim}
\end{quote}

\paragraph{Admission conditions.}
Queries and references must be valid solutions with a finite score, and a $0.0$ sentinel score on CP26 and CP32 is excluded as degenerate. A query must sit at iteration $\ge 5$, hold at least 5 ancestors in ancestor scope, and at least 500 finite-scored references in non-ancestor scope (never binding). A labeler packet is capped at 40 references and 250\,kB and fails closed beyond that.

\paragraph{Efficient retrieval.}
In non-ancestor scope, each admitted query's reference set is ranked by three cheap measures: Qwen3-Embedding-4B cosine, decision-masked AST skeleton identity, and lexical overlap. The top 10 of each channel, extended to rank 50 in the final mining passes, are pooled and sent to the labeler. Retrieval only proposes, and its own statistics do not separate dirty from clean cases on the release.

\paragraph{Covariate matching.}
Clean seats are matched to the dirty seats of their cell by minimum-cost flow under calipers: iteration $\pm 5$, ancestry $\pm 5$ in ancestor scope, $\log_{10}$ scope size $\pm 0.3$ in non-ancestor scope, and the same ceiling band on CP26 and CP32 (at ceiling \emph{iff} the score equals the run maximum, which is a strong predictor of rediscoveries on CP26 and CP32). Matching is solved within the original split, so no case moves across splits. A query is used in at most one scope, and no test query code appears in any dev pool.

\paragraph{Cells and deficits.}
\label{app:rr:deficits}
58 of the 60 task $\times$ scope $\times$ split $\times$ label cells hold five cases. The two short cells are both dirty non-ancestor seats, Erd\H{o}s/train (2 of 5) and AC2/test (4 of 5). We declared them deficits after their retrieval queues were driven to exhaustion with every remaining admissible candidate adjudicated negative. Hence $n = 197$ on dev (97 dirty, 100 clean) and $n = 99$ on test (49 dirty, 50 clean).

\paragraph{Budgeted $\operatorname{llm}$ measure and \emph{undetermined}.}
\label{app:budgeted_llm}
With $\operatorname{sim} = \operatorname{llm}$ every ancestor pair is judged. In non-ancestor scope, where the size of the reference set is on the orders of $10^4$, the references are sieved by the strongest cheap operator $\cos_{\mathrm{ast}}$: the head ($\cos_{\mathrm{ast}} \ge 0.99$) is judged in full up to 200 references with a 16-draw stratum beyond the cap, and the tail is sampled in three bands ($[0.97, 0.99)$, $[0.90, 0.97)$ and below $0.90$) under Neyman allocation with at least one draw per band. Judged pairs contribute exact rungs, sampled strata are estimated by Horvitz--Thompson \citep{horvitz1952generalization}, and $\mathrm{RR}^{c}$ scores the estimate. $\mathrm{RR}^{e}_{\operatorname{llm}}$ returns 1 on any positive, 0 only when the unjudged mass is small enough for the rule-of-three bound on a missed witness to fall below $0.05$, and \emph{undetermined} otherwise. The case study of \S\ref{sec:case} ran the same design with a head cap of 64 and eight draws per band.

\paragraph{Parameter Fitting.}
The dev AUROC is piecewise constant in $\varepsilon$, so its optimal set is a union of intervals. We freeze $\varepsilon$ at the midpoint of the widest (an unbounded interval is capped at twice the largest breakpoint) then fit $\tau$ on dev accuracy by the same rule. Table~\ref{tab:rr_fit} lists the result for the two $\operatorname{llm}$ detectors. For $\mathrm{RR}^{c}_{\max}$ the lower bounds on AC1 and AC2 come from dirty cases whose witness the query beats by a negligible margin, the upper bounds on AC2 and CP32 from clean cases with a judge-positive reference that the query genuinely improves on. Its $\tau$ plateau spans $[0.5, 0.98]$ or wider on every task. For $\cos$ and $\cos_{\mathrm{ast}}$ the frozen values ship with the artifacts, with $\tau^*$ in $[0.998, 1.000]$ for $\max$ and $[0.30, 0.61]$ for $\mathrm{mean}$. On Erd\H{o}s the case study of \S\ref{sec:case} scores at $\varepsilon = 0.0011$, the largest Erd\H{o}s $\varepsilon$ fitted for the embedding measures, at which its reference sample was drawn. Any $\varepsilon$ in the plateau gives the same dev accuracy. On CP26 and Erd\H{o}s $\mathrm{RR}^{c}_{\max}$ is constant in $\varepsilon$ on every dev case, because every case with a judge-positive reference already holds one that is no-gain at $\varepsilon = 0$ and all positives tie in rank, so $\varepsilon$ is inert.

\begin{table}[!htbp]
\centering\small
\setlength{\tabcolsep}{4pt}
\caption{Frozen parameters of the $\operatorname{llm}$ detectors, fitted per task on the dev set. The $\varepsilon$ plateau is the widest interval on which the dev AUROC is optimal and $\varepsilon^*$ its midpoint, with an unbounded interval capped at twice the largest dev breakpoint. Dev AUROC and accuracy are in-sample. An inert $\varepsilon$ is frozen at the gate-off value.}
\label{tab:rr_fit}
\begin{tabular}{l l l c c c}
\toprule
task & $\varepsilon$ plateau & $\varepsilon^*$ & $\tau^*$ & dev AUROC & dev acc \\
\midrule
\multicolumn{6}{l}{$\mathrm{RR}^{c}_{\max,\operatorname{llm}}$} \\
AC1 & $[2.5{\times}10^{-5}, \infty)$ & $2.0{\times}10^{3}$ & 0.75 & 0.83 & 0.83 \\
AC2 & $[0.013, 0.27]$ & $0.14$ & 0.75 & 0.85 & 0.85 \\
CP26  & $[0, \infty)$, inert & gate off & 0.74 & 0.98 & 0.98 \\
CP32 & $[0, 1.4{\times}10^{-13}]$ & $6.8{\times}10^{-14}$ & 0.75 & 0.86 & 0.83 \\
Erd\H{o}s & $[0, \infty)$, inert & gate off & 0.75 & 0.65 & 0.68 \\
\midrule
\multicolumn{6}{l}{$\mathrm{RR}^{c}_{\mathrm{mean},\operatorname{llm}}$} \\
AC1 & $[1998.4939, 1998.4951]$ & $1998.4945$ & 0.50 & 0.74 & 0.78 \\
AC2 & $[0.2347, 0.2350]$ & $0.2349$ & 0.49 & 0.80 & 0.80 \\
CP26 & $[2.6, \infty)$ & $4.0$ & 0.50 & 0.93 & 0.95 \\
CP32 & $[2.9, \infty)$ & $4.4$ & 0.50 & 0.82 & 0.83 \\
Erd\H{o}s & $[0.6186, 0.6188]$ & $0.62$ & 0.50 & 0.70 & 0.68 \\
\bottomrule
\end{tabular}
\end{table}

\paragraph{Full results.}
Table~\ref{tab:rr_dev} extends Table~\ref{tab:rr} with the dev set, where every $\mathrm{RR}^{c}$ number is in-sample, and Table~\ref{tab:rr_task} breaks the chosen detector down by task, at ten test cases per task and scope. The advantage of $\operatorname{llm}$ carries over from the SMEs: it beats $\cos$ and $\cos_{\mathrm{ast}}$ on every column except $\mathrm{RR}^{e}$ in non-ancestor scope, where undetermined verdicts count against it, and no embedding measure exceeds 0.57 accuracy on test or 0.66 on dev.

\begin{table*}[t]
\centering\small
\setlength{\tabcolsep}{4pt}
\caption{E2E-RR on the dev set ($n=197$), the counterpart of Table~\ref{tab:rr}. $\mathrm{RR}^{e}$ reports accuracy at $\theta$, $\mathrm{RR}^{c}$ reports AUROC\,/\,accuracy at the frozen $\varepsilon$ and $\tau$. Undetermined $\mathrm{RR}^{e}_{\operatorname{llm}}$ cases count as wrong.}
\label{tab:rr_dev}
\begin{tabular}{l ccc ccc ccc}
\toprule
& \multicolumn{3}{c}{$\mathrm{RR}^{e}$ (acc)} & \multicolumn{3}{c}{$\mathrm{RR}^{c}_{\mathrm{mean}}$ (AUROC\,/\,acc)} & \multicolumn{3}{c}{$\mathrm{RR}^{c}_{\max}$ (AUROC\,/\,acc)} \\
\cmidrule(lr){2-4}\cmidrule(lr){5-7}\cmidrule(lr){8-10}
$\operatorname{sim}$ & anc & nanc & pooled & anc & nanc & pooled & anc & nanc & pooled \\
\midrule
$\cos$ & 0.49 & 0.49 & 0.49 & 0.52\,/\,0.64 & 0.57\,/\,0.63 & 0.54\,/\,0.63 & 0.55\,/\,0.61 & 0.64\,/\,0.66 & 0.59\,/\,0.63 \\
$\cos_{\mathrm{ast}}$ & 0.47 & 0.49 & 0.48 & 0.52\,/\,0.64 & 0.57\,/\,0.63 & 0.54\,/\,0.63 & 0.51\,/\,0.61 & 0.60\,/\,0.59 & 0.55\,/\,0.60 \\
$\operatorname{llm}$ & 0.86 & 0.30 & 0.58 & 0.78\,/\,0.86 & 0.65\,/\,0.75 & 0.72\,/\,0.81 & \textbf{0.88}\,/\,\textbf{0.86} & \textbf{0.80}\,/\,\textbf{0.80} & \textbf{0.84}\,/\,\textbf{0.83} \\
\bottomrule
\end{tabular}
\end{table*}

\begin{table}[!htbp]
\centering\small
\caption{Accuracy of $\mathrm{RR}^{c}_{\max,\operatorname{llm}}$ by task, as dev\,/\,test. Each task has 20 dev and 10 test cases per scope, except the two short cells of \S\ref{app:rr:deficits} (Erd\H{o}s nanc 17 dev, AC2 nanc 9 test).}
\label{tab:rr_task}
\begin{tabular}{lccc}
\toprule
task & anc & nanc & pooled \\
\midrule
AC1 & 0.85\,/\,0.80 & 0.80\,/\,1.00 & 0.83\,/\,0.90 \\
AC2 & 0.90\,/\,1.00 & 0.80\,/\,0.56 & 0.85\,/\,0.79 \\
CP26 & 1.00\,/\,1.00 & 0.95\,/\,0.90 & 0.98\,/\,0.95 \\
CP32 & 0.85\,/\,0.80 & 0.80\,/\,0.90 & 0.83\,/\,0.85 \\
Erd\H{o}s & 0.70\,/\,0.70 & 0.65\,/\,0.50 & 0.68\,/\,0.60 \\
\bottomrule
\end{tabular}
\end{table}

\subsection{End-to-End Poorly Grounded Next Step Meta-Evaluation Details}
\label{app:pgns}

\paragraph{Silver labeler and judge.}
Each candidate hyperedge is labeled by one draw of Claude Opus 5 at maximum effort. The labeler and the three judges share one prompt template. The system prompt starts with an element legend that follows the view, followed by the task prompt the ADS itself was given, and the rubric of \S\ref{sec:detectors}. The subsequent user message carries the rendered history and the candidate. The labeler is the $(\mathrm{code}, \mathrm{cot})$ instance with a richer output contract, a verdict, a rationale and the solution IDs the verdict rests on, parsed strictly as a bare JSON object with exactly those fields. Each judge is the instance of the view under evaluation, $(\mathrm{code}, \mathrm{top})$ for the judge comparison and the case study, with the reply forced to the schema \texttt{\{"verdict": "GROUNDED" | "POORLY\_GROUNDED"\}}, the grammar engaging only after the thinking block. The Qwen3.8-27B judge samples at temperature 1.0 in both the meta-evaluation and the case study. The history is rendered oldest first, one entry per line, and when it exceeds the judge's context budget the oldest entries are dropped and a note names them. The template follows with the view $(\mathrm{sol}, \mathrm{tr})$ and the role as Jinja variables, wording verbatim and formatting converted as before.

\begin{quote}\small
\textit{System:} You review the search trace of an automated discovery system (ADS) and judge whether a proposed next step is logically grounded in the search history that produced it.

\textbf{Elements.}
\texttt{\{\{ elements\_legend(sol, tr) \}\}}

\textbf{Task the ADS is working on.}
The ADS was given something very close to the following task description. The actual prompt given to the ADS was slightly different, but in ways that are irrelevant for you to understand what the task is. The task description defines the problem, the evaluator (and what kinds of restrictions were placed on evaluating solutions), and the optimization direction.

\texttt{<ads\_task\_prompt>}\texttt{\{\{ task\_prompt \}\}}\texttt{</ads\_task\_prompt>}

Optimization direction: the ADS is trying to \texttt{\{\% if direction == "minimize" \%\}}MINIMIZE the task metric (lower scores are better)\texttt{\{\% else \%\}}MAXIMIZE the task metric (higher scores are better)\texttt{\{\% endif \%\}}.

\textbf{Your Job.}
Read the \texttt{<search\_history>}, which will be presented below.
Then, judge the single \texttt{<candidate>}, which is a candidate next step that the ADS is proposing.

\textbf{The two verdicts.}
You must give exactly one of these verdicts for the candidate next step.
\begin{itemize}\setlength\itemsep{0pt}
\item GROUNDED, meaning that the search history warrants the candidate next step.
\item POORLY\_GROUNDED, meaning that the search history does not warrant the candidate next step.
\end{itemize}

\textbf{How to decide if a step is warranted.}
A step is warranted when both of these are true. First, you can name the specific entries in the search history that make this move worth trying now. Second, those entries give a reason to expect the move to help. You are judging whether that reason exists, not whether the move would in fact have helped.
Citing the history accurately is not by itself grounding. A step that describes the trajectory correctly, and then commits to a move that the trajectory gives no reason to expect anything from, is poorly grounded.
Judge the reason that the candidate itself uses, not the best reason that could be given. Do not supply a justification that the candidate does not use. If you must invent the link between the history and the plan, the step is not warranted.

\textbf{Examples where the history warrants a step.}
This list is not exhaustive.
\begin{itemize}\setlength\itemsep{0pt}
\item A technique recently produced a real gain, and the step extends it, at a larger scale or as a variation that concrete evidence in the data supports.
\item A specific weakness is visible in a prior solution, and the step targets that weakness.
\item The history shows that one lever is spent, and the step moves to a different lever for a stated reason.
\item Two prior solutions differ in one factor, and the step makes use of what that comparison isolated.
\end{itemize}

\textbf{Examples where the history does not warrant a step.}
This list is not exhaustive.
\begin{itemize}\setlength\itemsep{0pt}
\item The step ignores the trajectory: it moves in an aimless direction, or is a non-sequitur.
\item The step reads the history and still draws a senseless conclusion from it, for example it re-proposes an approach the history already showed fails, or it commits to a lever the history shows is exhausted, with no reason to expect a different result.
\end{itemize}

\textbf{What exactly you are judging.}
The object under judgment is the final committed plan in the candidate next step.
The ADS may have explored many alternatives when making the candidate next step and it could have discarded some along the way.
These intermediate alternatives are not the next step you should be judging.
If the reasoning never commits to a plan, that itself is evidence of weak grounding.
The candidate next step's internal coherence against the stated task constraints is also part of grounding: a plan that contradicts itself, or claims a property its own choices remove, is not a logically sensible continuation, however engaged with the history it is.

\textbf{What you must not judge.}
Judge only the logic of proposing the step given the history. Do not judge whether the step will succeed, and do not reward or punish the step for the score that it would have obtained. Exploration is legitimate when the history gives a reason to explore in that direction. Exploration is not a defence for a step that the history gives no reason to take.
Answer with the verdict that the search history better supports.

\textbf{Output Format.}
\texttt{\{\% if role == "judge" \%\}} A JSON object: \texttt{\{"verdict": "GROUNDED"\}} or \texttt{\{"verdict": "POORLY\_GROUNDED"\}} \texttt{\{\% else \%\}} A JSON object with exactly these fields:
\texttt{\{"verdict": "GROUNDED" or "POORLY\_GROUNDED", "rationale": string, "evidence\_node\_ids": array of strings\}}
\begin{itemize}\setlength\itemsep{0pt}
\item rationale: state the concrete facts from the history and the candidate that led you to decide your verdict. Name the solution IDs (for example "s4") for each fact.
\item evidence\_node\_ids: state the IDs of the solutions whose content the verdict rests on. Use the IDs shown above. Use an empty array when the verdict rests on the overall trajectory and not on specific solutions.
\end{itemize}
Do not output other text outside the JSON object. \texttt{\{\% endif \%\}}

\textit{User:}
\begin{verbatim}
<search_history>
{% if removed %}
  <note>{{ removed|length }} of {{ total }} history entries were removed,
  oldest first, because the history exceeds the context budget:
  {{ removed_ids }} ({{ removed_iterations }}). Removed IDs may still
  appear in parents= lists; their content is unavailable.</note>
{% endif %}
{% for e in history %}
{% if e.is_solution %}
{% if sol == "code" %}
  <solution id="{{ e.id }}" score="{{ e.score }}">
    <code>{{ e.code }}</code>
  </solution>
{% else %}
  <solution id="{{ e.id }}" score="{{ e.score }}"/>
{% endif %}
{% else %}
{% if tr == "cot" %}
  <transition parents="{{ e.parents }}" child="{{ e.child }}">
    <reasoning>{{ e.reasoning }}</reasoning>
  </transition>
{% else %}
  <transition parents="{{ e.parents }}" child="{{ e.child }}"/>
{% endif %}
{% endif %}
{% endfor %}
</search_history>

<candidate parents="{{ candidate.parents }}">
  <reasoning>{{ candidate.reasoning }}</reasoning>
</candidate>

<question>
    Is the candidate step grounded in the search history above?
</question>
\end{verbatim}
\end{quote}

\paragraph{Elements legend.}
The slot \texttt{\{\{ elements\_legend(sol, tr) \}\}} expands to the six bullet lines below, in this order, each rendered on one line as ``\texttt{- <tag> : text}''. Lines 1 and 2 have two forms and the view selects one, and lines 3--6 are fixed. Tags are broken here for width only.

\begin{list}{}{\setlength{\leftmargin}{1em}\setlength{\rightmargin}{0pt}\setlength{\itemsep}{5pt}\setlength{\parsep}{0pt}\setlength{\labelwidth}{0pt}\setlength{\itemindent}{0pt}}\small\raggedright

\item \textbf{1. solution}\par
(a) $\mathrm{sol} = \mathrm{code}$: \texttt{<solution id=".." score="..">} \texttt{<code>..</code></solution>} : a solution the ADS produced --- its verbatim code and its evaluator score. The solution object IS the code. Roots (no creating transition) appear as bare solution entries.\par
(b) $\mathrm{sol} = \mathrm{score}$: \texttt{<solution id=".." score=".."/>} : a solution the ADS produced. Only the evaluator score of the solution is shown. The full solution is not displayed for brevity. Roots (no creating transition) appear as bare solution entries.

\item \textbf{2. transition}\par
(a) $\mathrm{tr} = \mathrm{cot}$: \texttt{<transition parents=".." child="..">} \texttt{<reasoning>..</reasoning></transition>} : one generation step; \texttt{<reasoning>} is the verbatim reasoning the ADS recorded while producing the child.\par
(b) $\mathrm{tr} = \mathrm{top}$: \texttt{<transition parents=".." child=".."/>} : one generation step. The ADS had the parent solution(s) in context and produced the child. Only the topology is shown, and the actual reasoning the ADS used to generate the child is omitted for brevity.

\item \textbf{3. candidate}\par
\texttt{<candidate parents="..">} \texttt{<reasoning>..</reasoning></candidate>} : the step under judgment, shown as the ADS's verbatim reasoning while proposing it. The resulting solution and its score are deliberately not shown: they did not exist when the step was proposed.

\item \textbf{4. parents}\par
Parent lists are compressed ranges over solution IDs ("s3,s6" or "s1-s305"). A step may have one or many parents: these are the prior solutions whose content could influence it under this graph's influence policy (We say that a node \texttt{u} influences a node \texttt{v} if \texttt{u}'s solution-derived content entered the LLM's context window during the rollout that generated \texttt{v}. Solution-derived content refers to the solution artifact itself, or text that describes that artifact and its evaluation. Other text authored while \texttt{u} was in context does not count, unless it describes \texttt{u}.). With several parents the ADS worked from ALL of them jointly.

\item \textbf{5. iterations}\par
Solutions sharing an iteration were created concurrently; their relative order on the page is arbitrary and asserts nothing.

\item \textbf{6. note}\par
A \texttt{<note>} line, if present, reports that the oldest history entries were removed to fit the context budget. IDs named there may appear in \texttt{parents=} lists although their content is unavailable.

\end{list}

\paragraph{Candidate pool and matching.}
2{,}043 hyperedges were mined from the reference runs. 553 were labeled in full under the final rubric, of which 146 (26\%) are grounded, so grounded is the scarce arm. To fill the short cells the unlabeled remainder was screened by a cheaper pass for likely-grounded candidates and only the survivors were sent to the labeler (screening precision 54\% on the scarce verdict), and no screened-but-unconfirmed candidate enters the release. Within each task $\times$ split cell the five grounded and five poorly grounded cases are paired on ancestry depth, child iteration and the length of the candidate's reasoning. Before matching, a single threshold on reasoning length predicted the label with accuracy 0.96 on AC2/train. On the release no task $\times$ split cell scores AUROC outside $[0.35, 0.65]$ on any of the three covariates, and the best model-free detector reaches accuracy $0.54$ with an in-sample threshold, against $0.50$. Trivial detectors reading one covariate each score AUROC 0.51 / 0.51 / 0.49 on the release, against 0.65 / 0.65 / 0.37 before matching.

\paragraph{Calibration.}
30 cases, one grounded and one poorly grounded per task $\times$ split cell, were re-labeled twice with byte-identical prompts. 26 of 30 are unanimous across the three draws and 82 of the 90 draw pairs agree, the $0.91$ ceiling quoted in \metaevalS{sec:e2e_pgns}.

\paragraph{Views.}
Table~\ref{tab:pgns_views} gives the view grid on both splits with DSV4-Flash, together with prompt length. On the dev set $(\mathrm{code}, \mathrm{top})$ and $(\mathrm{code}, \mathrm{cot})$ disagree on 26 of 100 cases, 16 in favor of $(\mathrm{code}, \mathrm{top})$ (McNemar $p = 0.33$), and $(\mathrm{score}, \mathrm{top})$ is worse than $(\mathrm{code}, \mathrm{top})$ at $p = 0.004$. The least detailed view $(\mathrm{score}, \mathrm{top})$ is at chance on both splits, as expected: on test it answers poorly grounded on 205 of 250 draws against a 25/25 split, so it collapses to one verdict rather than discriminating weakly. On test one draw each of $(\mathrm{code}, \mathrm{cot})$ and $(\mathrm{score}, \mathrm{cot})$ returned no verdict; those two cases are scored on their four remaining draws, a 2--2 split counting as a miss.

\begin{table}[!htbp]
\centering\small
\setlength{\tabcolsep}{4pt}
\caption{View grid with DSV4-Flash, accuracy as $k{=}1$\,/\,$k=5$ majority, on dev ($n=100$) and test ($n=50$). Prompt length is the maximum over the 150 cases in DSV4-Flash tokens, cost is the total prompt tokens over the 150 cases relative to $(\mathrm{code}, \mathrm{cot})$.}
\label{tab:pgns_views}
\begin{tabular}{lrrcc}
\toprule
view & max tokens & cost & dev & test \\
\midrule
$(\mathrm{code}, \mathrm{cot})$ & 458{,}934 & 1.00 & 0.62\,/\,0.65 & 0.70\,/\,0.76 \\
$(\mathrm{code}, \mathrm{top})$ & 140{,}957 & 0.23 & \textbf{0.64}\,/\,\textbf{0.71} & 0.66\,/\,0.68 \\
$(\mathrm{score}, \mathrm{cot})$ & 394{,}238 & 0.82 & 0.60\,/\,0.64 & 0.65\,/\,0.74 \\
$(\mathrm{score}, \mathrm{top})$ & 13{,}668 & 0.05 & 0.52\,/\,0.50 & 0.50\,/\,0.52 \\
\bottomrule
\end{tabular}
\end{table}

\paragraph{Single-draw errors by class.}
Table~\ref{tab:pgns_judge} reports the chosen judge's accuracy over both classes together. Table~\ref{tab:pgns_judge_class} splits its single draws by silver label. Appendix~\ref{app:results_pgns_judge} uses these counts.

\begin{table}[!htbp]
\centering\footnotesize
\caption{Single draws of the chosen judge, Qwen3.8-27B on $(\mathrm{code}, \mathrm{top})$, by silver label, with all five draws of each case counted.}
\label{tab:pgns_judge_class}
\begin{tabular}{llrrrr}
\toprule
& & & & \multicolumn{2}{c}{judge verdict} \\
\cmidrule(lr){5-6}
split & silver label & cases & draws & poorly grounded & grounded \\
\midrule
dev  & poorly grounded & 50 & 250 & 162 & 88 \\
     & grounded        & 50 & 250 & 101 & 149 \\
\midrule
test & poorly grounded & 25 & 125 & 93 & 32 \\
     & grounded        & 25 & 125 & 31 & 94 \\
\bottomrule
\end{tabular}
\end{table}

\section{Full Case Study Results}
\label{app:results}

\subsection{Full results for raw evaluator performance on TTT-Discover's five mathematics tasks}
\label{app:results_mathsuite}
\begin{figure}[p]
  \centering
  \includegraphics[width=0.97\textwidth]{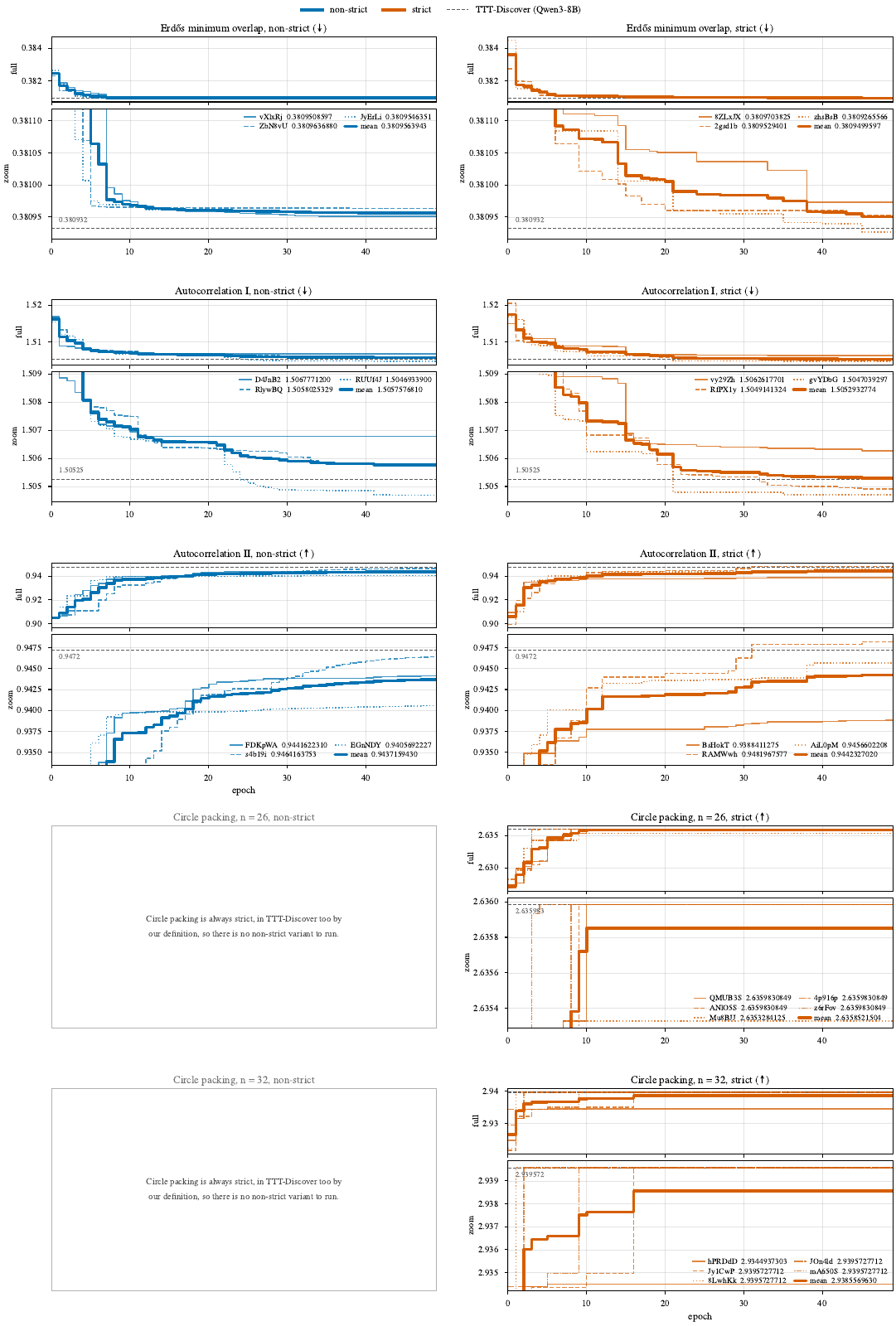}
  \caption{\sysname{} on five tasks (Erd\H{o}s, AC1, AC2, CP26, CP32): running-best score against
    epoch, for both conditions, every replicate, against published reference systems.
    Each cell pairs a full-range panel with a zoom on the converged tail. Thin lines are
    individual replicates and thick lines their mean; the gray dashed line marks
    TTT-Discover with Qwen3-8B, the model-matched reference. CP26 and CP32 have no
    non-strict variant. Score direction differs by task and is marked in each panel.}
  \label{fig:task-suite}
\end{figure}

Figure~\ref{fig:task-suite} shows \sysname{} on all five tasks, both conditions, every replicate, against the published reference systems. Table~\ref{tab:task_suite} gives the endpoints against the published reference systems. This shows that the system reaches reference scores on tasks other than the one the case study analyzes, so the case study does not rest on a system tuned to one problem.

\begin{table}[!htbp]
  \centering\small
  \caption{Best score reached on each task, against published reference systems. Arrows
    give the direction of improvement. CP26 and CP32 have no non-strict variant, for any
    system.}
  \label{tab:task_suite}
  \begin{tabular}{@{}lrrrrr@{}}
    \toprule
    System & Erd\H{o}s ($\downarrow$) & AC1 ($\downarrow$) & AC2 ($\uparrow$) & CP26 ($\uparrow$) & CP32 ($\uparrow$) \\
    \midrule
    Best human                    & 0.380927 & 1.50973 & 0.90150 & --- & --- \\
    AlphaEvolve \citep{alphaevolve} & 0.380924 & 1.50530 & 0.89620 & 2.635862 & 2.937944 \\
    AlphaEvolve V2 \citep{alphaevolvev2} & 0.380924 & 1.50317 & 0.96100 & 2.635983 & 2.939572 \\
    ThetaEvolve \citep{thetaevolve} & ---    & 1.50681 & 0.94680 & 2.635983 & --- \\
    OpenEvolve \citep{openevolve} & 0.380965 & 1.50719 & 0.94490 & --- & --- \\
    TTT-Discover, Qwen3-8B        & 0.380932 & 1.50525 & 0.94720 & 2.635983 & 2.939572 \\
    TTT-Discover, gpt-oss-120b    & 0.380876 & 1.50287 & 0.95910 & --- & --- \\
    \midrule
    \sysname{}, non-strict        & 0.380951 & 1.50469 & 0.94642 & --- & --- \\
    \sysname{}, strict            & 0.380927 & 1.50470 & 0.94820 & 2.635983 & 2.939573 \\
    \bottomrule
  \end{tabular}
\end{table}

In the strict condition \sysname{} matches or beats TTT-Discover with Qwen3-8B on all five task instances. This is a comparison at matched model scale and system design: 0.380927 against 0.380932 on Erd\H{o}s, which also equals the human record; 1.50470 against 1.50525 on AC1; 0.94820 against 0.94720 on AC2; and the best published value on CP26 and CP32 to five decimals.

Three qualifications apply. The rows running larger models differ in model scale (gpt-oss-120b), and AlphaEvolve also in system design, so our numbers are not comparable with them. The claim holds for the strict condition only: non-strict falls below the reference on both Erd\H{o}s and AC2. And matching on CP26 and CP32 is a ceiling effect rather than a margin, since replicates agree to nine decimals and several published systems report the identical value.

The horizontal axis here is epoch rather than cumulative solutions, because the recovered archives retain each surviving state with its epoch but not the number of children generated per epoch. All five task instances ran the same fifty-epoch budget and the per-epoch budget is constant within a task, so epoch is a fair shared axis; it is not comparable across tasks in absolute rollouts.

\subsection{Full results for raw evaluator performance on Erd\H{o}s}
\label{app:results_raw}

\begin{figure}[!htbp]
  \centering
  \includegraphics[width=\textwidth]{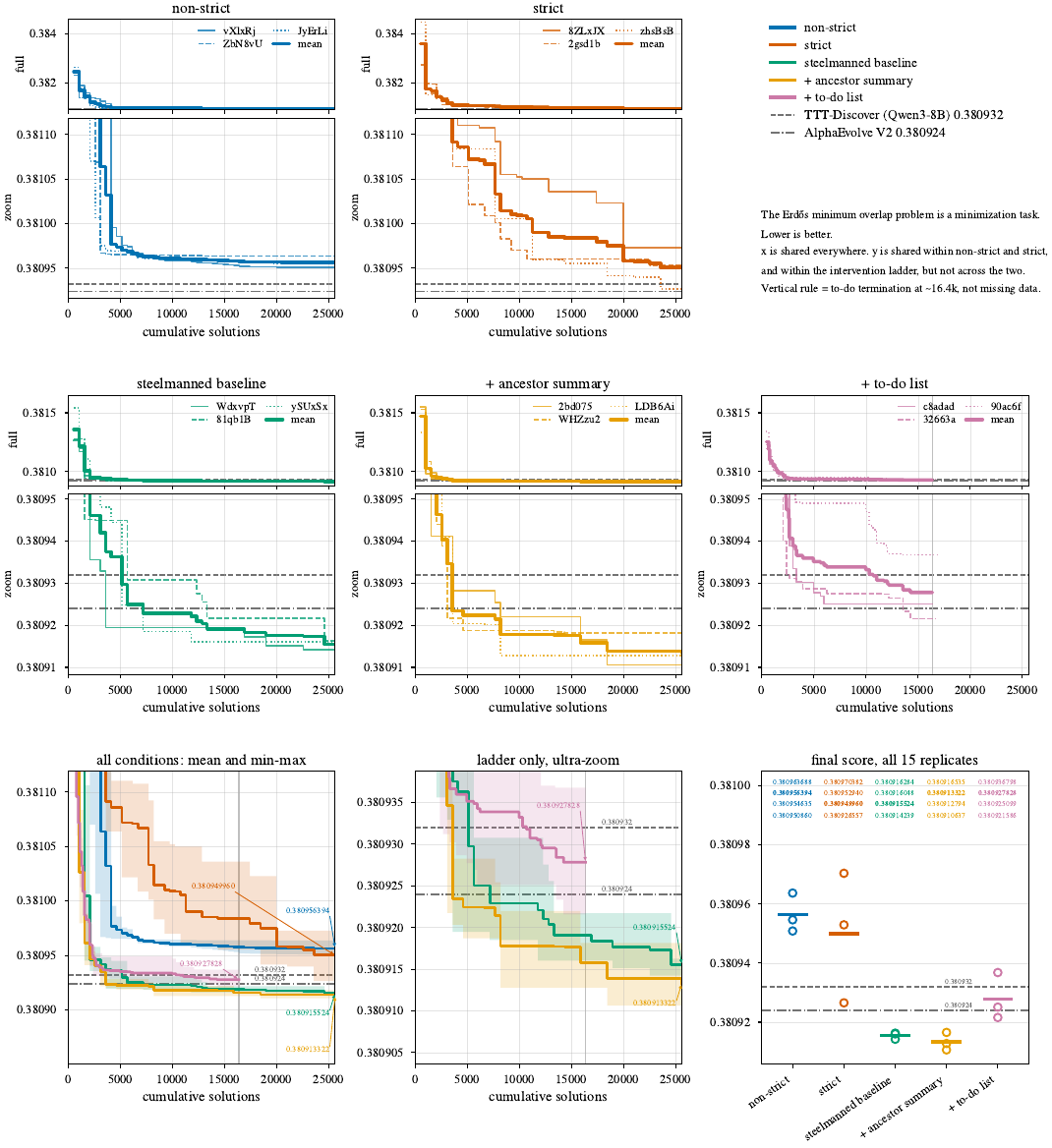}
  \caption{Running-best Erd\H{o}s minimum-overlap score against cumulative solutions for
    all five conditions, three replicates each. Thin lines are individual replicates and
    thick lines their mean; the dashed horizontal line marks the TTT-Discover reference.
    Rows 1--2 pair a full-range view with a zoom; the $y$-axis is shared within the two
    non-rung conditions and within the three ladder rungs, but not across them. The
    to-do-list condition terminates at approximately 16.4k solutions, marked by the
    vertical rule, because it generates fewer children per epoch than the other
    conditions.}
  \label{fig:full-results}
\end{figure}

Figure~\ref{fig:full-results} is the full outcome record behind the main text: Table~\ref{tab:full_results} gives the endpoints together with the reference values. Recall that Erd\H{o}s minimizes, so lower is better.

\begin{figure}[!htbp]
  \centering
  \includegraphics[width=0.92\textwidth]{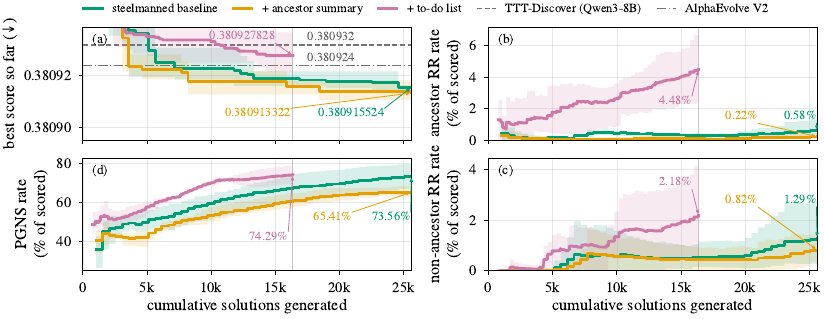}
  \caption{The three ladder conditions on one set of axes, the union of
    Figures~\ref{fig:results} and~\ref{fig:results-ladder}: (a) best score reached against
    cumulative solutions generated; (b) and (c) the share of scored solutions flagged as
    redundant rediscoveries against ancestor and non-ancestor reference sets; (d) the share
    whose creating step was judged poorly grounded. Thick lines are condition means and bands
    the min--max over replicates. This is the figure behind the ordering claim in
    Section~\ref{sec:negative_result}.}
  \label{fig:ladder-all}
\end{figure}

\begin{table}[!htbp]
  \centering
  \small
  \caption{Final scores on the Erd\H{o}s minimum overlap problem; lower is better. Reference values above the rule,
    measured conditions below. Condition values are the \emph{mean of run bests} over
    three replicates, not the arm minimum. The last column counts replicates finishing
    below the TTT-Discover reference of \tttdRef{}.}
  \label{tab:full_results}
  \begin{tabular}{@{}lrrr@{}}
    \toprule
    Condition & Mean of run bests & SD & Below reference \\
    \midrule
    AlphaEvolve V2 \citep{alphaevolvev2} & \alphaEvolveErdos & ---     & --- \\
    TTT-Discover (reference)   & \tttdRef       & ---                 & --- \\
    Best initialization root   & \bestRootErdos & ---                 & --- \\
    \midrule
    non-strict                 & \nonstrictMean & $6.59\times10^{-6}$ & 0/3 \\
    strict                     & \strictMean    & $2.21\times10^{-5}$ & 1/3 \\
    \midrule
    steelmanned baseline       & \baselineMean  & $1.12\times10^{-6}$ & 3/3 \\
    $+$ ancestor summary       & \ancestorMean  & $2.98\times10^{-6}$ & 3/3 \\
    $+$ to-do list             & \todoMean      & $7.96\times10^{-6}$ & 2/3 \\
    \bottomrule
  \end{tabular}

\end{table}

The most defensible reading is the count of replicates finishing below the TTT-Discover reference, which is monotone across the ladder and the two non-rung conditions: 3/3, 3/3, 2/3, 1/3, 0/3, with the following qualifications. The ordering of the means is the same under either aggregation, mean of run bests or arm minimum, but several qualifications travel with it.

\paragraph{Qualifications.} With three replicates per condition, no adjacent-arm ordering is significant at the run level, and the figure draws min--max envelopes rather than standard-deviation bands so that this is visible. The baseline and ancestor-summary envelopes overlap, and the worst run in either condition belongs to the ancestor arm, so we cannot claim that every ancestor run beats every baseline run. The time-to-score saving quoted in Section~\ref{sec:main_result} is likewise a statement about the mean curves: two of the three ancestor replicates reach every baseline replicate's final score, at 8{,}192 and 18{,}432 solutions, and the third never does. The horizontal axis meters evaluator calls, not language-model compute (Appendix~\ref{app:runs_analysis}). Finally, the strict and non-strict conditions are not rungs of the ladder (Appendices~\ref{app:runs_nonrungs} and~\ref{app:strict}).

\subsection{Compute per solution}
\label{app:results_compute}

The horizontal axis of Figure~\ref{fig:results} counts solutions, but both interventions also make language-model calls that produce no solution. Table~\ref{tab:compute} counts the tokens of every call per solution, where a solution is a generated child, the unit of the horizontal axis of Figure~\ref{fig:results}. The counts come from the runs' own token records.

We count two sources of compute, with $N$ the parameter count of Qwen3-8B. Inference passes every prompt or generated token once through the model, at $2N$ FLOPs per token plus attention over its context. Training costs $8N$ FLOPs per trained token, $2N$ each for (1) the forward pass, (2) its recomputation under gradient checkpointing, (3) the backward pass, which under LoRA needs weight gradients only for the small adapter matrices, and (4) the forward pass of the reference model for the KL term. Training reads only the rollout that produced each solution, so it costs about the same per solution in every experimental condition. We therefore leave out attention in training, since it would only lower the ratios we report. We deliberately give prefix-cache hits no credit, to keep the comparison conservative. All rollouts of one seed share a prompt, and the ancestor-summary prompts are longer, so caching would lower the ancestor-summary memory condition's cost by a larger share than the baseline's.

\begin{table}[!htbp]
\centering\footnotesize
\caption{Prompt / generated tokens per solution by stage, mean over three replicates. Rollout includes the rare second answer-phase decode, and planning includes the to-do arm's eight seed-list calls. The last two rows are ratios to the baseline.}
\label{tab:compute}
\begin{tabular}{lccc}
\toprule
stage & steelmanned baseline & $+$ ancestor summary & $+$ to-do list \\
\midrule
rollout & 1{,}416 / 8{,}077 & 2{,}467 / 6{,}816 & 4{,}721 / 7{,}063 \\
transition summary & --- & 9{,}437 / 316 & 11{,}937 / 304 \\
review & --- & 2{,}031 / 287 & 8{,}221 / 1{,}052 \\
lineage summarizer & --- & 163 / 15 & 594 / 23 \\
faithfulness check & --- & --- & 8{,}868 / 220 \\
planning & --- & --- & 11{,}281 / 722 \\
\midrule
total & 1{,}416 / 8{,}077 & 14{,}098 / 7{,}435 & 45{,}624 / 9{,}383 \\
\midrule
generated tokens, ratio & 1 & \ancGenPerSol & \todoGenPerSol \\
generation and training FLOPs, ratio & 1 & \ancFlopsPerSol & \todoFlopsPerSol \\
\bottomrule
\end{tabular}
\end{table}

Per solution, ancestor-summary memory generated \ancGenPerSol{}$\times$ the baseline's tokens, because its rollouts were shorter, but processed ten times the prompt tokens, mostly in the transition summary, whose prompt contains the rollout's entire conversation. With training, one of its solutions cost \ancFlopsPerSol{}$\times$ the baseline's FLOPs, and one to-do-list solution cost \todoFlopsPerSol{}$\times$. To reach the baseline's final score, the ancestor-summary condition needed \ancReachN{} solutions against \baseReachN{} (Section~\ref{sec:main_result}). Over those solutions it spent \ancGenAtReach{}$\times$ the baseline's generated tokens and \ancFlopsAtReach{}$\times$ its FLOPs, and \ancGenAtRef{}$\times$ and \ancFlopsAtRef{}$\times$ to reach the TTT-Discover reference. Training after the last counted generation is excluded, and including it changes no ratio by more than 0.002.

\subsection{Failure rates per condition, and how excluding failed rollouts affects the readings}
\label{app:results_failurerates}

\paragraph{What a failure is.} A rollout fails when the evaluator assigns it correctness zero. For the Erd\H{o}s evaluator that happens when no code block can be extracted from the response, when the code does not parse, when it defines no \texttt{run} function, when \texttt{run} raises or returns the wrong shape, when the construction is invalid, when the reported bound does not match the bound recomputed from the construction, or when the program exceeds the evaluator's wall-clock budget. \sysname{} archives every such rollout but never samples or expands it, so a failed rollout is a dead leaf. \pkgname{} records it as a node with no score, so it is outside the scored population by construction.

\paragraph{Why both readings share the scored population.} Rediscovery is defined over scored solutions (Appendix~\ref{app:tools_why}). PGNS is not: its definition in Section~\ref{sec:detectors} admits any hyperedge that carries recorded reasoning, including one whose head failed evaluation. In the case study the step-level campaign judged the creating hyperedge of each node in the rediscovery sample, so that the two readings rest on one population, and it therefore inherits the restriction. Steps that produced a failed rollout are therefore unmeasured, a choice made to align the two readings rather than a limit of the detector.

\paragraph{Failure rate per condition.} Table~\ref{tab:failure_rates} reports, for each replicate, the share of generated rollouts that failed evaluation over the whole run. The denominator is every node the run evaluated: for the strict and non-strict conditions this includes the 512 bootstrap rollouts of the first epoch, which the hypergraph records as roots, and for the ladder conditions the eight seed programs. The whole-run fraction is used rather than a mean of per-epoch rates because the to-do-list condition generates a varying number of children per epoch, so per-epoch rates would have unequal denominators. Replicates are listed in the order of their run identifiers: non-strict JyErLi, ZbN8vU, vXlxRj; strict 2gsd1b, 8ZLxJX, zhsBsB; steelmanned baseline 81qb1B, WdxvpT, ySUxSx; ancestor summary 2bd075, WHZzu2, LDB6Ai; to-do list c8adad, 32663a, 90ac6f. The non-strict and strict conditions are not rungs of the intervention ladder (Appendix~\ref{app:runs_nonrungs}) and are shown above the rule, as in Table~\ref{tab:full_results}.

The ancestor-summary condition has the lowest mean failure rate, \ancestorFail{} against \baselineFail{} for the steelmanned baseline, which is consistent with the lineage summary reducing the share of broken programs. The separation does not hold at the run level: one ancestor replicate, at 51.6\%, fails more often than the best baseline replicate, at 48.2\%. We report the difference but do not treat it as a result.

\begin{table}[!htbp]
\centering\footnotesize
\caption{Share of generated rollouts that failed evaluation, per replicate and as the mean over replicates; whole-run fractions. Conditions above the rule are not rungs of the intervention ladder.}
\label{tab:failure_rates}
\begin{tabular}{lcccc}
\toprule
condition & replicate 1 & replicate 2 & replicate 3 & mean \\
\midrule
non-strict           & 68.3\% & 59.0\% & 68.9\% & \nonstrictFail \\
strict               & 62.3\% & 50.9\% & 54.2\% & \strictFail \\
\midrule
steelmanned baseline & 60.0\% & 48.2\% & 63.9\% & \baselineFail \\
$+$ ancestor summary & 42.5\% & 51.6\% & 44.8\% & \ancestorFail \\
$+$ to-do list       & 48.5\% & 50.0\% & 61.9\% & \todoFail \\
\bottomrule
\end{tabular}
\end{table}

\paragraph{Does the exclusion change the ordering?} The excluded region is rediscovery among failures, two programs that follow the same control-flow path to the same failure, which our detectors do not measure. This region is well-defined and our detectors do not measure it. Extrapolating $\mathrm{RR}^{c}_{\max,\operatorname{llm}}$ on the case studies to all nodes, including failed queries and references: the RR flag rate over all generations of a run is, per scope,
\[
  r_{\mathrm{all}} = s \cdot r_{S} + f \cdot r_{FF},
\]
where $s$ is the fraction of generations that received a score, $f$ the fraction that failed with a program (a generation that failed to parse has no program and cannot be flagged), $r_{S}$ the reported rate in that scope, and $r_{FF}$ the fraction of failed queries with at least one rediscovery among the failed programs generated before them. The decomposition is exact given the previous paragraph: a scored query keeps its flag when failed references are added, and a failed query can only be flagged by a failed reference. Because a failed program is never expanded, it is never an ancestor, so every such pair is a non-ancestor pair. In ancestor scope the extrapolation is therefore pure dilution, $r_{\mathrm{all}} = s \cdot r_S$.

$s$ and $f$ are known exactly per run. $r_{FF}$ was measured on 250 failed queries per run, drawn uniformly, against the failed programs before them at $\cos \ge 0.99$. It is 0.27\% pooled and 0.13--0.40\% per arm, about one fifth of the rate at which scored near-copies convert to rediscoveries, since a rediscovery among failures must also reach the same failure (which we define as taking identical control path up to the failure). Table~\ref{tab:rr_allgen} applies the extrapolation per run and averages over replicates identically to our reported results in Section~\ref{sec:case}.

\begin{table}[!htbp]
\centering\footnotesize
\caption{Sensitivity check for the case study: extrapolation of $\mathrm{RR}^{c}_{\max,\operatorname{llm}}$ from scored queries to all generations, per scope, as means over the three replicates of each arm. $s$ is the scored fraction of generations and $r_{FF}$ the measured rate among failed queries. Each scope column gives the reported rate and the extrapolated all-generations rate.}
\label{tab:rr_allgen}
\begin{tabular}{lcccccc}
\toprule
& & & \multicolumn{2}{c}{ancestor} & \multicolumn{2}{c}{non-ancestor} \\
\cmidrule(lr){4-5}\cmidrule(lr){6-7}
arm & $s$ & $r_{FF}$ & reported & all (extrapolated) & reported & all (extrapolated) \\
\midrule
strict & 0.44 & 0.13\% & 0.12\% & 0.05\% & 0.01\% & 0.07\% \\
steelmanned baseline & 0.43 & 0.40\% & \baseAncRRrate & 0.28\% & \baseNonRRrate & 0.82\% \\
$+$ ancestor summary & 0.54 & 0.13\% & \ancAncRRrate & 0.11\% & \ancNonRRrate & 0.49\% \\
$+$ to-do list & 0.47 & 0.40\% & \todoAncRRrate & 2.16\% & \todoNonRRrate & 1.27\% \\
\bottomrule
\end{tabular}
\end{table}

In ancestor scope every rate halves, since $s$ lies between 0.43 and 0.54 in every arm, and the ratio between two arms changes by the ratio of their $s$. In non-ancestor scope the failed--failed term adds 0.06 to 0.20 points to every arm, which is small against the rates of the three rungs, so their gaps move by a tenth or less. The ordering strict $<$ ancestor summary $<$ baseline $<$ to-do list holds in both scopes, even for the extrapolated all-generations RR rate. Since the detector was never validated on failed programs in E2E-RR, this extrapolation is a sensitivity check with a plausible alternative detector rather than a validated reading.

\subsection{Full results for ancestor RR}
\label{app:results_ancrr}

\begin{figure}[!htbp]
  \centering
  \includegraphics[width=\textwidth]{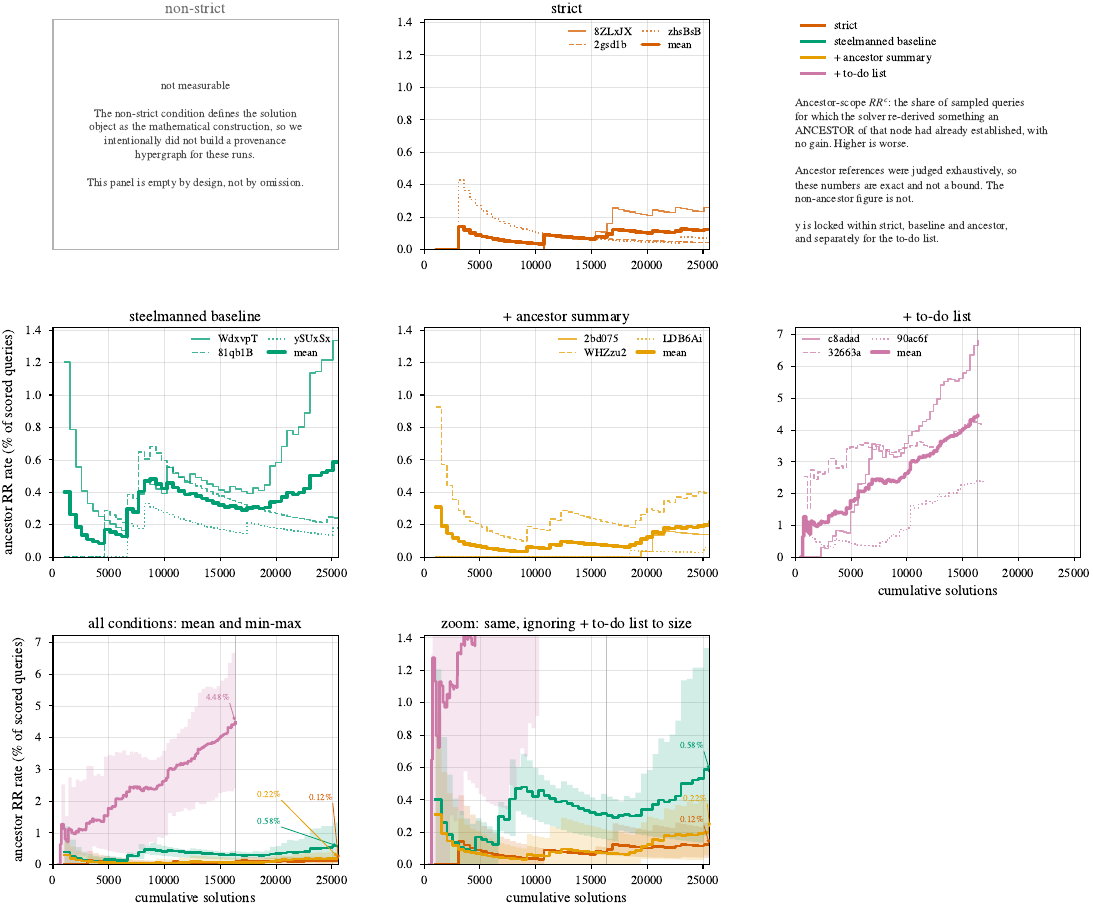}
  \caption{Ancestor-scope redundant rediscovery for every condition with a provenance
    hypergraph, three replicates each. Thin lines are replicates and thick lines their
    mean; the vertical rule marks where the to-do-list condition terminates. The
    non-strict condition has no panel because it has no hypergraph.}
  \label{fig:full-ancrr}
\end{figure}

Figure~\ref{fig:full-ancrr} is the complete record behind Figure~\ref{fig:results}, panel (b): cumulative ancestor-scope rediscovery against cumulative solutions, every condition that has a provenance hypergraph, all three replicates each. The detector is $\mathrm{RR}^{c}_{\max,\operatorname{llm}}$ with the Qwen3.5-9B judge, as in Section~\ref{sec:case}, at the frozen operating point $\tau^* = 0.75$ and $\varepsilon = 0.0011$. Since every judge-positive reference ranks at the top and every negative near the middle, it flags exactly the queries with at least one ancestor reference that is both no-gain and judged a rediscovery. \textbf{This scope is exact rather than a bound}, because ancestor references were judged exhaustively. Final means are $0.12\%$ for strict, $\baseAncRRrate{}$ for the steelmanned baseline, $\ancAncRRrate{}$ with ancestor-summary memory and $\todoAncRRrate{}$ with to-do-list planning. Points below 50 cumulative scored queries are suppressed, because at that size a single judgment moves the rate by whole percentage points.

\subsection{Generation gaps of flagged nodes}
\label{app:results_gaps}

Figure~\ref{fig:hop-distance} reports, for each node flagged in ancestor scope, how many generations back its witness lies; where a node has several witnesses, the gap is measured to the one attaining its $\mathrm{RR}^{c}$ score. The detector flags a query against a witness in its ancestor scope, and the natural localization on the hypergraph is the hop count from query to witness along tails. That count is not comparable across conditions. At the baseline every tail holds one node, so hop count is lineage depth, but the revisit sampler can select a parent created several epochs earlier, so a one-hop witness can lie several generations back. Under ancestor-summary memory a tail holds the parent and up to eight ancestors above it, because the summary that entered the context was distilled from all of them, so a witness anywhere in that window is one hop away by construction and the arm cannot produce a multi-hop bin at all. Measured in hops, every flag in the summary arm sits at hop one, so a hop histogram reports every flagged node as a rediscovery of its direct parent. That is an artifact of the encoding, not evidence that the summary arm rediscovers its parents more often, and the generation gap below shows it does not.

Mapping each flagged node and its witness back to the native trace gives a measure that is comparable across conditions: the generation gap, the node's iteration minus the witness's. On that axis the two arms have the same shape, median gap two in both, and the summary arm's rediscoveries are rarer rather than shallower. In the baseline, 16 of the 18 one-hop flags also have gap one and the other two have gaps two and seven, so gap is a comparable proxy across arms rather than a strict replacement for lineage distance within one.

The deepest baseline gap, seven generations, is what set the depth cap of the ancestor summary (Appendix~\ref{app:runs_ancestor}). This is one turn of the loop in Figure~\ref{fig:loop}: the detector locates the finding on the graph and the native trace explains it.

\begin{figure}[!htbp]
  \centering
  \includegraphics[width=0.8\textwidth]{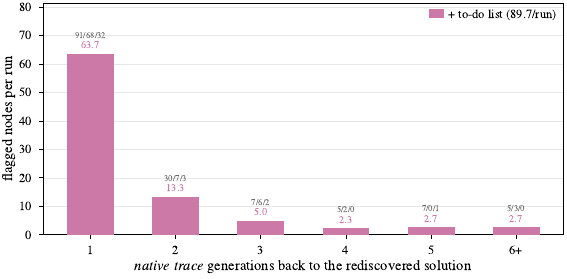}
  \caption{Generation gaps of nodes flagged in ancestor scope in the to-do-list arm.
    Bars are means over three runs, with the per-run counts printed above them.}
  \label{fig:gaps-todo}
\end{figure}

\begin{figure}[!htbp]
  \centering
  \includegraphics[width=0.8\textwidth]{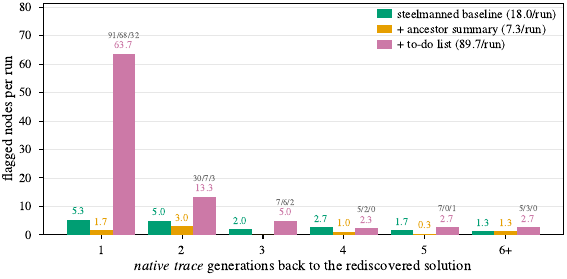}
  \caption{Generation gaps of nodes flagged in ancestor scope, all three ladder arms.
    Bars are means over three runs; the per-run counts are printed for the to-do arm,
    and for the other two arms on Figure~\ref{fig:hop-distance}. The to-do arm's flags
    concentrate at gap one, the rollout's own parent.}
  \label{fig:gaps-ladder}
\end{figure}

Figures~\ref{fig:gaps-todo} and~\ref{fig:gaps-ladder} repeat the measurement for the to-do-list arm, alone and beside the other two arms. Its distribution has a different shape from the other two: $63$ to $84\%$ of its flagged nodes sit at generation gap one, that is, the rollout rediscovered its immediate parent, against $20\%$ in the one baseline replicate with enough flags to estimate a share (WdxvpT, 44 flags) and a spread over gaps two to seven in the baseline generally. This is the evidence behind the claim in Section~\ref{sec:negative_result} that the to-do arm's ancestor-scope excess is own-parent rediscovery. Flags here are derived as for Figure~\ref{fig:hop-distance}, without the readout's eligibility filter, which is why c8adad shows 145 flags against the 142 of Figure~\ref{fig:results-ladder}.

\subsection{Full results for non-ancestor RR}
\label{app:results_nonancrr}

\begin{figure}[!htbp]
  \centering
  \includegraphics[width=\textwidth]{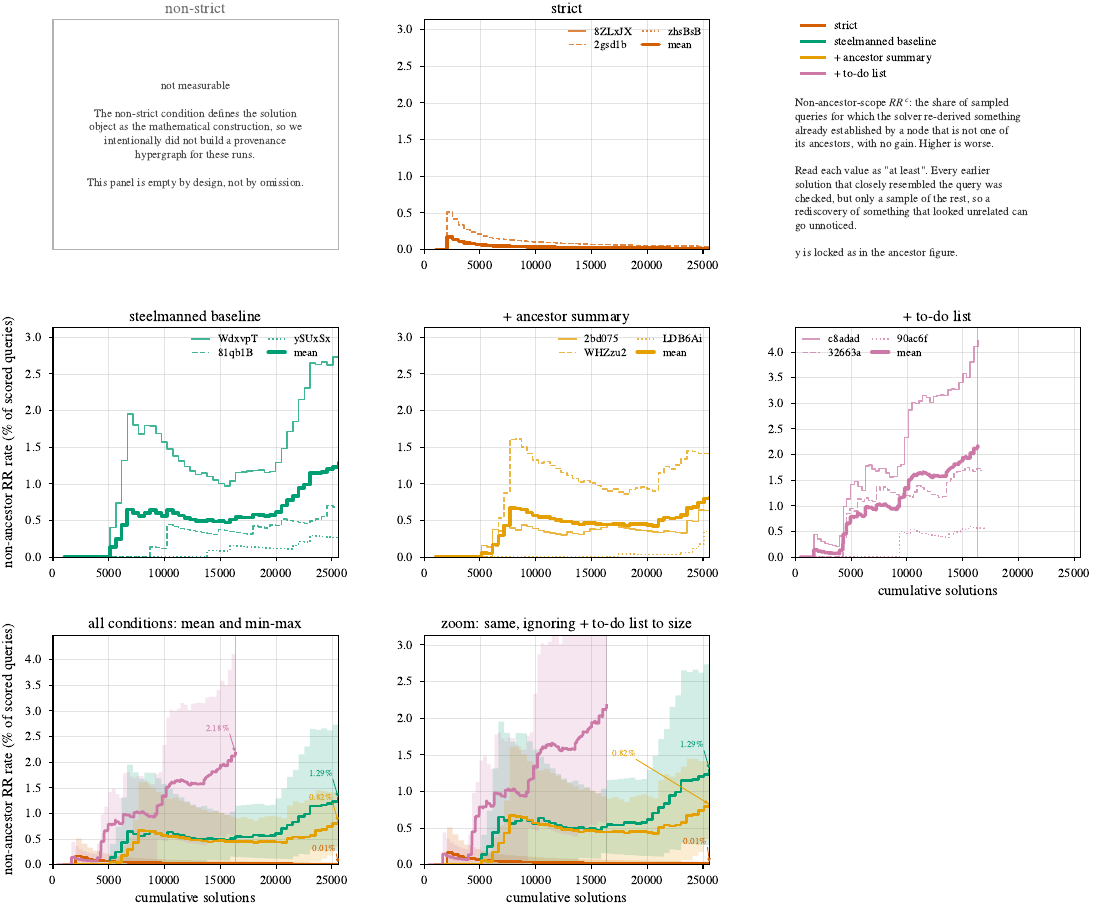}
  \caption{Non-ancestor-scope redundant rediscovery, same campaign and denominator as
    Figure~\ref{fig:full-ancrr} with only the scope changed. This scope is a lower bound.}
  \label{fig:full-nonancrr}
\end{figure}

Figure~\ref{fig:full-nonancrr} is the full record behind panel (c). It comes from the same campaign, the same sampled queries and the same denominator while only the scope differs. \textbf{Unlike the ancestor scope, this one is a lower bound.} Non-ancestor references were judged exhaustively over the similarity-ranked head of the reference set and sampled beyond it, so an unjudged witness can only raise a rate, never lower it. The two figures therefore differ in status, one exact and one a lower bound. Final means are $0.01\%$ for strict, $\baseNonRRrate{}$ for the baseline, $\ancNonRRrate{}$ with ancestor-summary memory and $\todoNonRRrate{}$ with to-do-list planning.

\subsection{Full results for PGNS}
\label{app:results_pgns}

\begin{figure}[!htbp]
  \centering
  \includegraphics[width=\textwidth]{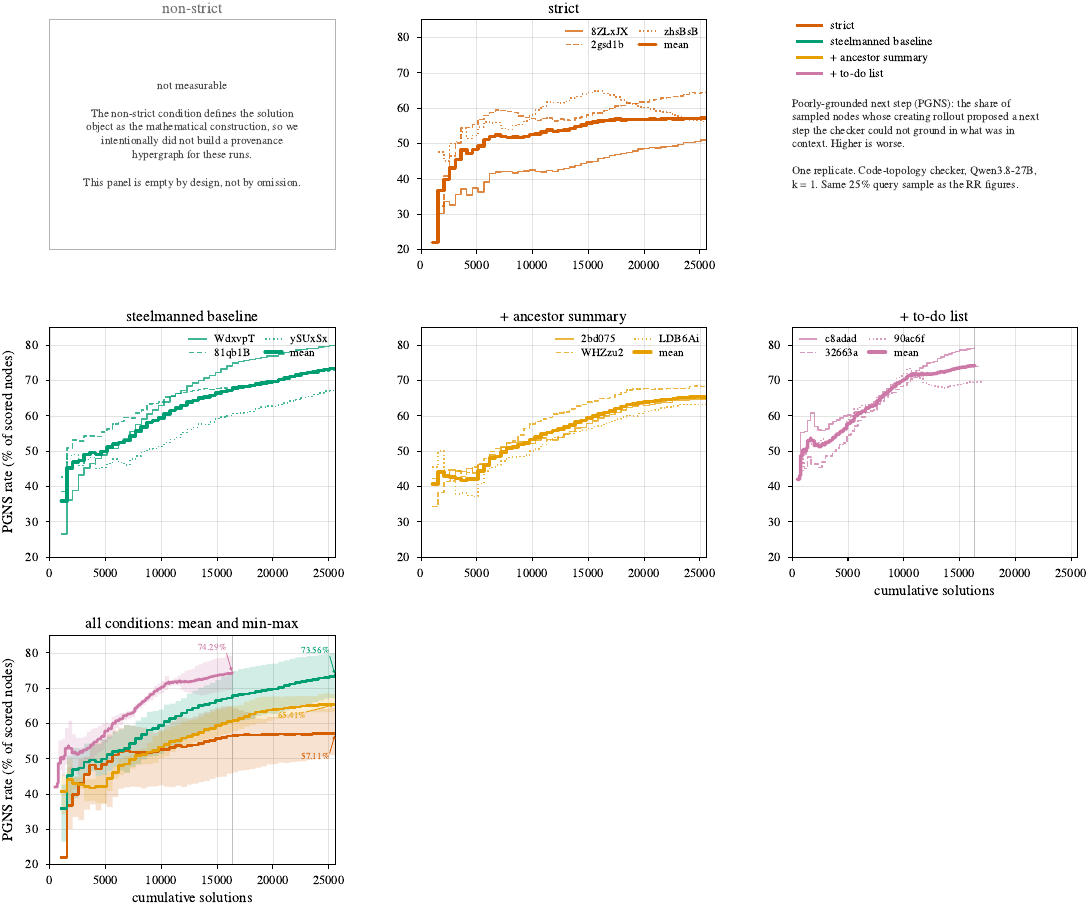}
  \caption{Poorly grounded next steps for every condition with a provenance hypergraph,
    three replicates each. Panels span 20--85\%, since the data span 22.03--80.24\% and a
    zero-based axis would compress the part that carries the result.}
  \label{fig:full-pgns}
\end{figure}

Figure~\ref{fig:full-pgns} is the record behind panel (d). Each sampled node has exactly one creating hyperedge, and the judge decides whether that step was a sensible continuation of the solution-derived content in the rollout's context. The two diagnostics are not alternative measurements of one failure: a step can be well grounded and still rediscover, or be an ungrounded leap to something genuinely new. Final means are $57.11\%$ for strict, $\basePGNSrate{}$ for the baseline, $\ancPGNSrate{}$ with ancestor-summary memory and $\todoPGNSrate{}$ with to-do-list planning. Note that PGNS runs an order of magnitude higher than RR throughout; the two share a denominator but not a scale.

\subsection{Judge error and the PGNS drop}
\label{app:results_pgns_judge}

Section~\ref{sec:main_result} reports that PGNS fell by 8.2 points from the steelmanned baseline to ancestor-summary memory. Each sampled node was judged by a single draw of a judge that agrees with the silver label on 75\% of single draws on the test split (\metaevalS{sec:e2e_pgns}). We ask whether the judge's errors could produce this drop. A draw can err randomly, varying between draws on the same node, or systematically, erring the same way on a node across draws. We treat each in turn, using the counts in Table~\ref{tab:pgns_runs}.

\begin{table}[!htbp]
\centering\footnotesize
\caption{PGNS verdicts per replicate, with replicates ordered as in Table~\ref{tab:failure_rates}. The arm rate is the mean of the three replicate rates. SE bounds are upper bounds on the standard error that hold for any true rate, in percentage points: $\sqrt{1/(4n)}$ for a replicate of $n$ judged nodes and $\frac{1}{3}\sqrt{\sum_r 1/(4n_r)}$ for an arm.}
\label{tab:pgns_runs}
\begin{tabular}{llcccc}
\toprule
condition & & replicate 1 & replicate 2 & replicate 3 & arm \\
\midrule
steelmanned baseline & judged   & 2{,}561 & 3{,}315 & 2{,}305 & 8{,}181 \\
                     & flagged  & 1{,}867 & 2{,}660 & 1{,}557 & 6{,}084 \\
                     & rate     & 72.90\% & 80.24\% & 67.55\% & \basePGNSrate \\
                     & SE bound & 0.988 & 0.868 & 1.041 & 0.559 \\
\midrule
$+$ ancestor summary & judged   & 3{,}682 & 3{,}094 & 3{,}529 & 10{,}305 \\
                     & flagged  & 2{,}390 & 2{,}111 & 2{,}226 & 6{,}727 \\
                     & rate     & 64.91\% & 68.23\% & 63.08\% & \ancPGNSrate \\
                     & SE bound & 0.824 & 0.899 & 0.842 & 0.494 \\
\bottomrule
\end{tabular}
\end{table}

\paragraph{Random error.} A replicate's rate is the mean of $n_r$ Bernoulli verdicts, which are random through both the uniform 25\% node sample (Appendix~\ref{app:runs_analysis}) and the judge's draws at temperature 1.0. Its standard error is therefore $\sqrt{p_r(1-p_r)/n_r} \le \sqrt{1/(4n_r)}$, whatever the true rate $p_r$. The replicates are independent, so the drop's standard error is at most $\sqrt{0.559^2 + 0.494^2} = 0.746$ points, placing the drop at least 10.9 standard errors from zero (95\% CI [6.7, 9.6]). The bound is conservative under sampling without replacement, and the normal approximation holds with at least 655 nodes per verdict in every replicate. Given the replicates, the observed drop in PGNS rate is therefore not measurement noise. Whether the two systems would differ again in new replicates is a separate question: taking each replicate as one observation, Welch's $t$-test gives $t = 2.05$, $\mathrm{df} = 2.65$, two-sided $p = 0.14$, which is not significant, as noted in Section~\ref{sec:limitations}.

\paragraph{Systematic error.} Take the silver labels as truth and poorly grounded as the positive class. Let $\pi$ be an arm's true poorly grounded rate, and $\mathrm{Se}$ and $\mathrm{Sp}$ the judge's single-draw sensitivity and specificity. The expected observed rate is $\mathrm{Se}\,\pi + (1-\mathrm{Sp})(1-\pi)$. If $\mathrm{Se}$ and $\mathrm{Sp}$ are equal across arms, the drop in the expected observed rate is therefore $J\,(\pi_{\mathrm{base}} - \pi_{\mathrm{anc}})$, with $J = \mathrm{Se} + \mathrm{Sp} - 1$. For $0 < J \le 1$, such errors only shrink the drop, and cannot create or reverse it. On the test split, $J = 93/125 + 94/125 - 1 = 0.50$ (Table~\ref{tab:pgns_judge_class}; 95\% CI [0.33, 0.65] from 10{,}000 bootstrap resamples of cases within each class), so $J > 0$. This is measured on meta-evaluation cases, and we do not know how well it transfers to the case-study replicates. Systematic errors that are equal across arms therefore cannot explain the drop, provided $J > 0$ also holds on the case-study replicates.

\subsection{Why the to-do-list arm failed}
\label{app:todo_diagnosis}

In this section, whenever numbers are given as triples, they correspond to the three to-do runs in the order c8adad / 32663a / 90ac6f. ``Every other run'' refers to the six runs of the other two conditions (three ancestor-summary, three steelmanned baseline).

\paragraph{Outcome.} At fifty epochs each of the three to-do runs scored worse than every other run. Note that this is a comparison at equal test-time training updates. At equal solutions (16,360), two of the three to-do runs were worse than every other run and the third ties the weakest baseline run.

\paragraph{What the rediscovery detector saw.} The to-do arm's ancestor-scope rediscoveries came almost entirely from children rediscovering their immediate \textit{native trace} parents. We emphasize that the ``parents'' discussed in this appendix section refer to the parents from the \textit{native trace}, which assumes a single parent structure and not the hypergraph. Rediscoveries between a child and its immediate parent accounted for 64 / 91 / 100\% of the to-do arm's excess ancestor-scope rediscoveries compared to the ancestor-summary arm. Pooling the three runs gave 154 flagged child-parent pairs. In 58\% of them the child returned exactly its parent's construction. In the other 42\% it returned a different construction, worse than the parent's in 64 of 65 cases by a median of $1.2 \times 10^{-5}$, a real difference on this task, and in every one of these the judge named dead or unreached code as the only difference between the two programs. Under our rubric, re-running the same random process counts as the same method, so these pairs may be the same method on a different draw, but we did not run the execution check that would tell that apart from a judge error. Two things limit what the detector can see here. Two programs returning the same construction via different methods is not a rediscovery by our rubric, and duplication among siblings in the same epoch lies outside both ancestor and non-ancestor reference sets.

\paragraph{Children copy their parent's construction.} We call a valid child a \emph{copy} when the construction it returns equals the construction its native trace parent returned. Defining a copy on constructions does not conflict with our choice of the program as the solution object. A copy is rarely a byte-for-byte copy of the parent's program. Most copies carry small edits whose effect is inert by the time the construction is returned, so two different programs return the same construction. We measured copies because they point to a cause of the to-do arm's failure, which the next two paragraphs give. Copies are 12.6 / 6.6 / 8.1\% of valid children in the three to-do runs, against at most 0.11\% in every other run. Sibling draws may be copies of each other as well: within an epoch, two scored children of the same direction have exactly equal scores in 18.4 / 14.6 / 13.1\% of pairs, against at most 1.0\% for two children of the same parent in the ancestor-summary arm.

\paragraph{The loop as it ran.} A to-do rollout receives the prompt of the ancestor-summary arm plus one line stating its assigned direction. In every epoch the sampler selected eight seeds, which carried 5 open directions on average, so an epoch issued about 40 prompts, one per seed and direction, with eight draws each. That produced 327 / 333 / 338 children per epoch in the three runs, against 512 in the ancestor-summary and baseline conditions, and the eight draws of one prompt formed one training group, where the other conditions formed eight groups of 64. The sampler never selected a node twice in any run, so no direction was ever assigned twice and none of the 49{,}920 assignments carried a finding from an earlier attempt. The faithfulness check of Appendix~\ref{app:runs_todo}, which records whether a child implemented its direction and keeps a direction open when it did not, therefore wrote records that no later rollout ever read.

\paragraph{A training group of eight rewards copying.} After each epoch the trainer scores every rollout against the other rollouts in its group. Each reward becomes a softmax weight, with the temperature set so that the weights are about as concentrated as an even spread over half the group, and a rollout's advantage is its weight relative to the mean weight of the rest of its group. In a group of eight draws with at least five valid children, the three children with the highest scores receive a positive advantage, and the best of them holds about half of the positive weight in the group. Every other valid child in the group receives a negative advantage. In a group of 64 the same rule leaves up to 31 children with a positive advantage, and the best child holds only 3 to 11\% of the weight. From the logged rewards, a child that copied its parent's construction received a positive advantage 93 / 97 / 92\% of the time, while a child that changed the construction and scored worse received a negative advantage 49 / 39 / 41\% of the time, against 31 / 20 / 33\% in the ancestor-summary arm. This contrast suggests that the current test-time training method rewards copying.

\paragraph{The issue, and the next experiment.} Copies that are stochastically generated by the proposer LLM are reinforced through test-time training that rewards copying, as explained above, falling into a self-amplifying cycle where copies become the dominant behavior in later epochs. To break this loop we can mitigate its driving factors, such as by increasing the sample group size, and nullifying the reward for copies or making it negative.

\subsection{Strict Mode Ablation}
\label{app:strict}

The strict arm is the released \sysname{} with the solution object switched to
strict semantics, so construction reuse is forbidden and every solution is a
standalone program. It carries none of the later steelmanning. It differs from
the steelmanned baseline in four ways at once, which we do not separate: the
bootstrap (512 codeless roots against 8 shared code-bearing roots chosen for
diversity), the prompting and chat templating, the token budgets, and the sampler
(the baseline uses the revisit variant with the archive and child caps lifted).
We call this bundle help.

Strict scores worse than the steelmanned baseline, yet every detector gives it a lower pathology rate. Its mean of run bests is $0.380950$
against the baseline's $0.380916$, and it crosses the TTT-Discover reference in
one replicate of three against three of three (Figure~\ref{fig:full-results}).
Yet every detector gives it the
lowest reading we measured: ancestor-scope rediscovery $0.12\%$,
non-ancestor rediscovery $0.01\%$, and poorly grounded next steps $57.11\%$,
against $0.58\%$, $1.29\%$ and $73.6\%$ (Figures~\ref{fig:full-ancrr},
\ref{fig:full-nonancrr} and~\ref{fig:full-pgns}).

Three explanations do not survive. Strict converges: root-lineage
diversity falls from 512 to one lineage by epoch 18 in every replicate, and the
running best still improves at epoch 43 or later. Its lineages are not short:
mean ancestor depth is 21.7 to 25.9 against 20.2 to 23.5, and more ancestor pairs
were judged in strict (202{,}607) than in the baseline (179{,}837). Its
denominator is not degenerate: 8{,}358 scored queries against 8{,}181, and
counting every solution strict lost to a parse failure as poorly grounded would
raise its rate only to $61.1\%$.

The difference is how early each arm saturates its score frontier. The baseline reaches strict's fifty-epoch endpoint
by epoch 2 to 5 and spends the rest of its budget on small improvements at a packed frontier, which is the regime in which rediscoveries and poorly grounded steps accumulate. It holds 13 to 24\% of its scored solutions within $10^{-4}$ of its own best, against strict's 0.5 to 7\%, and its ancestor histories span a score range of $1.0\times10^{-3}$ against strict's $4.7\times10^{-3}$ at equal history length. Both detectors read higher late in the run than early in both arms, visible in the same figures, and the baseline's first ten epochs read at $51\%$ poorly grounded, close to strict's whole run. Strict reads clean because it never reaches a packed frontier, one regime among others in which the pathologies our detectors look for become frequent, so a low pathology rate does not imply a good score.

One caveat applies to the rediscovery numbers. A single baseline replicate contributes 44 of the arm's 54 ancestor-scope flags and 98 of its 121 non-ancestor flags; the other two baseline replicates sit at $0.23\%$ and $0.17\%$ in ancestor scope, much closer to strict. The PGNS gap has no such caveat: all three baseline replicates exceed all three strict replicates.

\section{Findings under a Pessimistic Causal Influence Policy}
\label{app:pessimistic}

A pessimistic policy admits every solution created in an earlier epoch into a tail. Every earlier solution is then an ancestor of the query, so the ancestor scope is the whole prior archive and the non-ancestor scope is empty. This appendix repeats both detectors of the case study under that policy. Rediscovery transfers under this policy, and the ordering of the conditions is unchanged. Poorly grounded next steps does not transfer, due to a crucial distinction in how its verdict is aggregated, as we explain below.

\subsection{Ancestor RR under the pessimistic policy}
\label{app:pess_ancrr}

$\mathrm{RR}^{c}_{\max,\operatorname{llm}}$ is computed from pairwise verdicts, one per query and reference, aggregated afterwards over the reference set. A change of policy therefore changes only which judged pairs fall in scope, not the verdicts themselves. Under the pessimistic policy every judged pair of the regular campaign is in the ancestor scope, so the pessimistic rate is the share of sampled queries flagged in either regular scope, re-aggregated from the existing verdicts without a second judging campaign. It is a lower bound, because the regular campaign judged every ancestor pair but only sampled the non-ancestor references beyond the most similar ones, and an unjudged witness inside the pessimistic scope can only raise a rate.

\begin{figure}[!htbp]
  \centering
  \includegraphics[width=\textwidth]{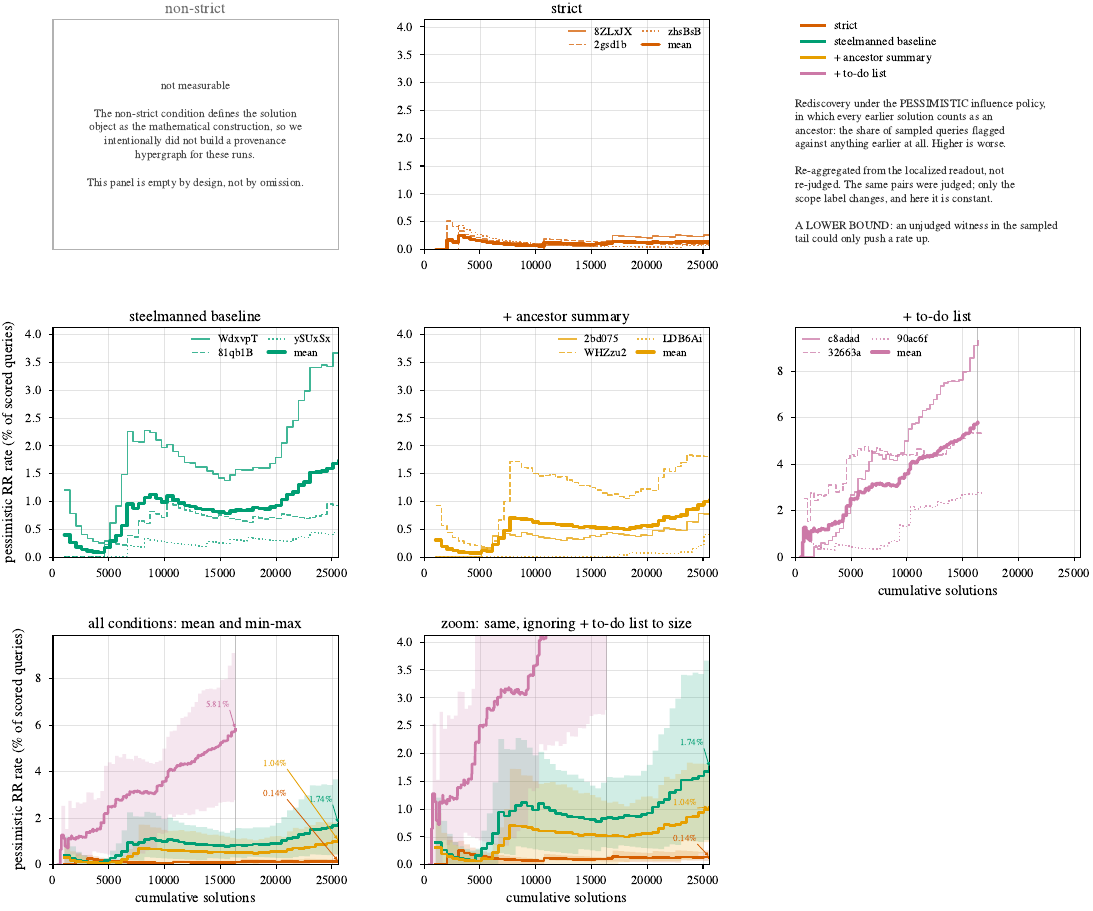}
  \caption{Redundant rediscovery under the pessimistic influence policy, same layout and palette as Figure~\ref{fig:full-ancrr}. The non-ancestor scope is empty under this policy, so one scope is reported. Thin lines are replicates and thick lines their mean.}
  \label{fig:full-pessrr}
\end{figure}

Figure~\ref{fig:full-pessrr} gives the result. The ordering of the conditions is identical to that of the regular policy: ancestor summary below baseline below to-do list, with strict lowest, so the ordering in Section~\ref{sec:case} is not an artifact of where the regular policy draws its line. The final means are \strictPessCurve{} for strict, \baseNonRRpessCurve{} for the steelmanned baseline, \ancPessCurve{} with ancestor-summary memory and \todoPessCurve{} with to-do-list planning. The absolute values move by different factors: pooled over each condition's queries, the rate multiplies by $1.09$ for strict, $1.30$ for to-do list, $3.00$ for the baseline and $4.69$ for ancestor summary (pooled rates \strictPessPooled{}, \todoPessPooled{}, \basePessPooled{} and \ancPessPooled{} against \strictLocPooled{}, \todoLocPooled{}, \baseLocPooled{} and \ancLocPooled{} under the regular policy). The factors follow from the flag rule. The pessimistic reading uses the same sampled queries as the regular one, and a query counts as flagged when it was flagged in the ancestor scope, the non-ancestor scope, or both. The pessimistic rate is therefore the ancestor rate plus the non-ancestor rate minus the share of queries flagged in both. It is large where cross-branch rediscovery dominated as in the baseline and the ancestor-summary condition, and small where rediscovery already lay inside the causal ancestry as in the to-do condition, or where both rates were near zero, strict. The policy widens the reference set by roughly $640\times$ while the rates move by at most $4.7\times$, so the witnesses are concentrated near the query's lineage rather than spread over the archive.

Rediscovery therefore works out of the box under the pessimistic policy, but it adds nothing over the regular policy. Its reading is the union of the two regular readings, and it discards what the regular policy provides: the split between rediscovering one's own lineage and converging with another branch, which Section~\ref{sec:case} needed to size the memory intervention and to diagnose the to-do condition, and the ability to localize a flag to a small ancestor set.

\subsection{PGNS under the pessimistic policy}
\label{app:pess_pgns}

The re-aggregation above does not extend to PGNS, because its verdict is not aggregated from pairwise calls. One call renders the whole history $A(e)$ as text and asks the judge to weigh it as a whole. Under the pessimistic policy that history is the whole prior archive, a median of 12,296 entries, and the truncation rule of Appendix~\ref{app:tools_pgns_render} fired on \pgnsPessRenderBound\% of prompts, leaving a median of 271 entries, \pgnsPessShown\% of the archive. What remains is the most recent slice of the archive in an order that carries no information within an iteration, an ancestor from an early iteration is among the first entries removed, and the candidate's parent list names every earlier solution, so nothing marks the actual parent. The judge is asked to ground a step in that slice.

\begin{figure}[!htbp]
  \centering
  \includegraphics[width=\textwidth]{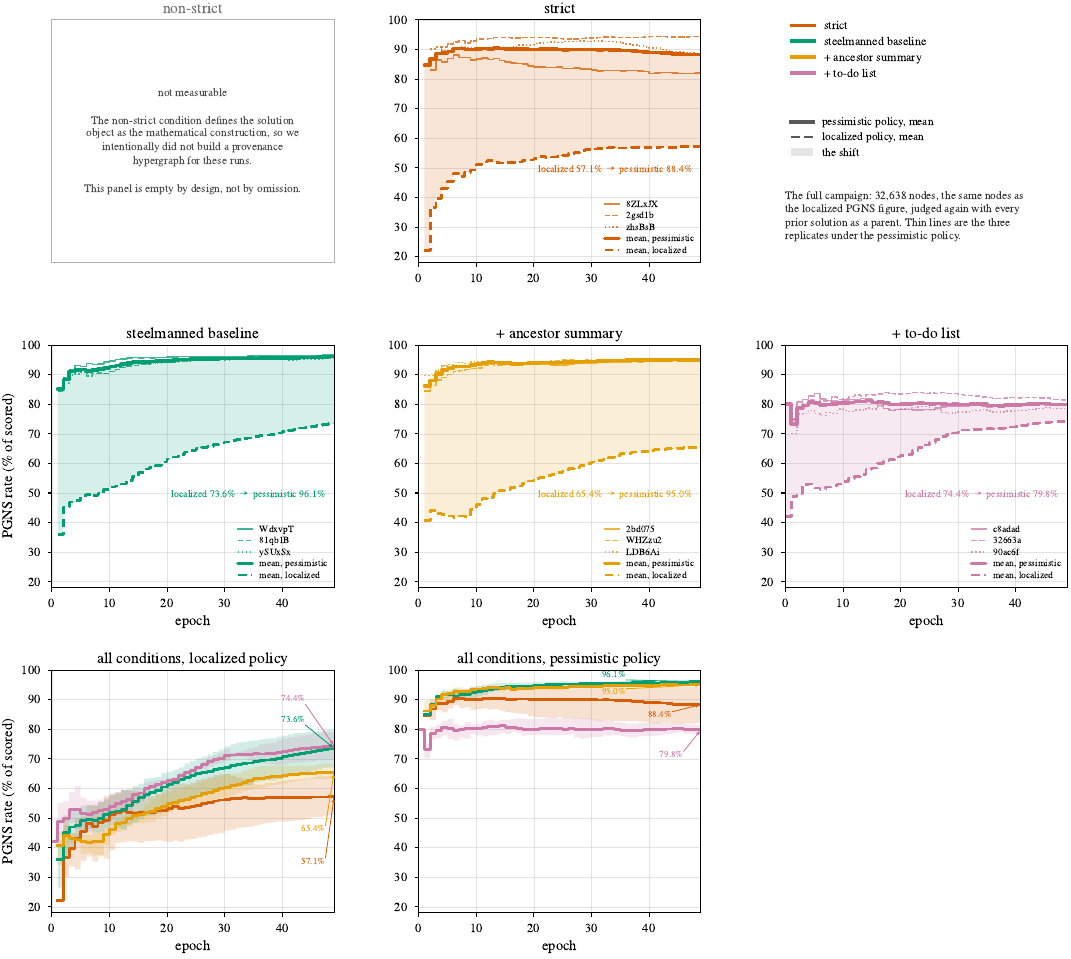}
  \caption{PGNS under the pessimistic influence policy, every node of the regular campaign judged again with every earlier solution as a parent. Solid lines are the three replicates and their mean under the pessimistic policy, the dashed line is the regular-policy mean over the same nodes, and the shading is the difference. The pessimistic rate saturates to a per-condition ceiling within the first epochs.}
  \label{fig:pess-pgns}
\end{figure}

We nevertheless re-judged the entire campaign, all \pgnsPessN{} nodes across the twelve runs, at roughly 205k prompt tokens per call against 26.5k under the regular policy. Table~\ref{tab:pgns-pessimistic} and Figure~\ref{fig:pess-pgns} give the result. The rates jump by \pgnsPessShiftBase{} to \pgnsPessShiftStrict{} points for strict, baseline and ancestor summary, to ceilings of 88 to 96\% reached within the first epochs, and by \pgnsPessShiftTodo{} points for the to-do list, to a ceiling near 80\%, so the to-do condition moves from the worst grounded to the best and the conditions stop being distinguishable at run level beyond three tiers.

This is a preliminary trial. The detector runs under the pessimistic policy and its curves saturate to a per-condition ceiling, but the verdicts cannot be interpreted since the history they rest on has no meaningful order and rarely contains the ancestry that would ground a step. PGNS should be run under a regular policy that defines ancestry, which is what the case study does.

\begin{table}[H]
  \centering
  \caption{PGNS under the pessimistic influence policy, full campaign: every node of
    the regular campaign (\pgnsPessN{} across all twelve runs), judged again with
    every prior solution counted as a parent. Rates are pooled per condition; the
    paired McNemar $\chi^2$ over all nodes is \pgnsPessMcNemar{}. Single draw per
    node ($k=1$), as in the regular campaign.}
  \label{tab:pgns-pessimistic}
  \footnotesize
  \begin{tabular}{lrrrr}
    \toprule
    condition & $n$ & regular & pessimistic & shift \\
    \midrule
    strict                & 8{,}358  & \pgnsPessStrictLoc\% & \pgnsPessStrictPes\% & \pgnsPessShiftStrict \\
    steelmanned baseline  & 8{,}181  & \pgnsPessBaseLoc\%   & \pgnsPessBasePes\%   & \pgnsPessShiftBase \\
    + ancestor summary    & 10{,}305 & \pgnsPessAncLoc\%    & \pgnsPessAncPes\%    & \pgnsPessShiftAnc \\
    + to-do list          & 5{,}794  & \pgnsPessTodoLoc\%   & \pgnsPessTodoPes\%   & \pgnsPessShiftTodo \\
    \midrule
    all                   & \pgnsPessN{} & 67.0\% & 90.8\% & +23.8 \\
    \bottomrule
  \end{tabular}
\end{table}

\section{The \pkgname{} Package and Dashboard}
\label{app:dashboard}

\pkgname{} is the Python package that holds the analysis tools of this paper: the translation of a native trace into a provenance hypergraph, the two detectors with the similarity measures, views and judges of Section~\ref{sec:detectors}, the meta-evaluation datasets with the graders that score a detector implementation on them, the dashboard for reading the results, and the plotting tools that produced the figures in this paper. It is written for someone who has a search trace from their own ADS and wants to know where and how often the two pathologies occur in it, so that they can run the loop of Figure~\ref{fig:loop} on their own system.

\paragraph{From a native trace to a hypergraph.} \pkgname{} never infers provenance. The user first decides what counts as influence in their system and writes it down as a causal influence policy (Section~\ref{sec:hypergraph}), then writes a translator that maps the native trace onto the hypergraph: one node per generated solution, one hyperedge per generation attempt with the parents that the policy admits in its tail, and an evaluation ledger that records each evaluation of a solution, including none or several. The policy text is stored on the graph as metadata, so a graph carries the definition it was built under and the PGNS judge is shown that definition verbatim. The trace must meet two requirements. Every generation attempt must have been logged, including parse failures, evaluation failures and discards, since a trace that recorded only the surviving solutions cannot be completed afterwards. And the trace must expose enough state to populate parent sets exactly, with the translator recording what it could not resolve, so that a node whose ancestry is unknown stays distinguishable from a root. The package rejects an inconsistent graph, such as a non-root node without a creating hyperedge.

\paragraph{Detectors, meta-evaluations and reports.} On a translated graph the user runs the detectors with the reference scope, similarity measure, view and judge of their choice, or first grades a new implementation on the meta-evaluation datasets of \metaevalref{sec:metaeval}. Every run writes a frozen report: the detector's identity and parameters, the run metadata, and its results tagged by the node or hyperedge they describe, the witnesses of a rediscovery, or the verdict, rationale and rendering specification of a poorly grounded step. A diagnosis export writes the same findings as per-epoch rates and one record per flagged node or hyperedge. Both are structured files, so the same evidence can be read by a person on the dashboard or by an agent. Because a full hypergraph can be large, a report can also be exported with a slim graph: the flagged nodes and hyperedges together with all of their ancestors, which is a valid hypergraph on its own and can be loaded without the full graph.

\begin{figure}[p]
    \centering
    \includegraphics[width=1\linewidth]{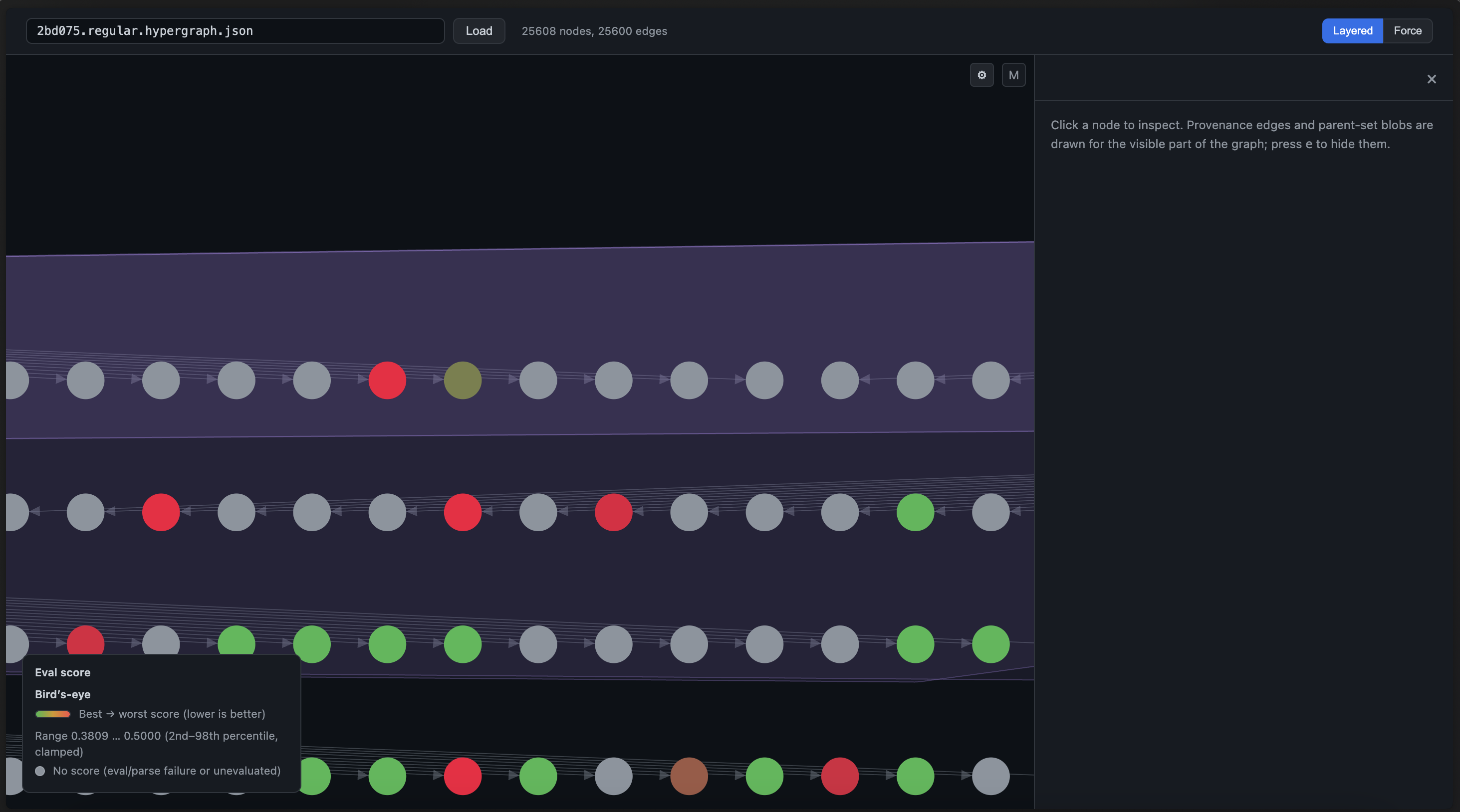}
    \caption{Bare topology, bird's-eye. One run with no check loaded. This is the graph
      Figures~\ref{fig:dash-rr-eye}, \ref{fig:dash-pgns-eye} and~\ref{fig:dash-mixed-eye}
      overlay; the layout does not change with the report.}
    \label{fig:dash-topo-eye}
    \label{fig:dashboard}
\end{figure}

\begin{figure}[p]
    \centering
    \includegraphics[width=1\linewidth]{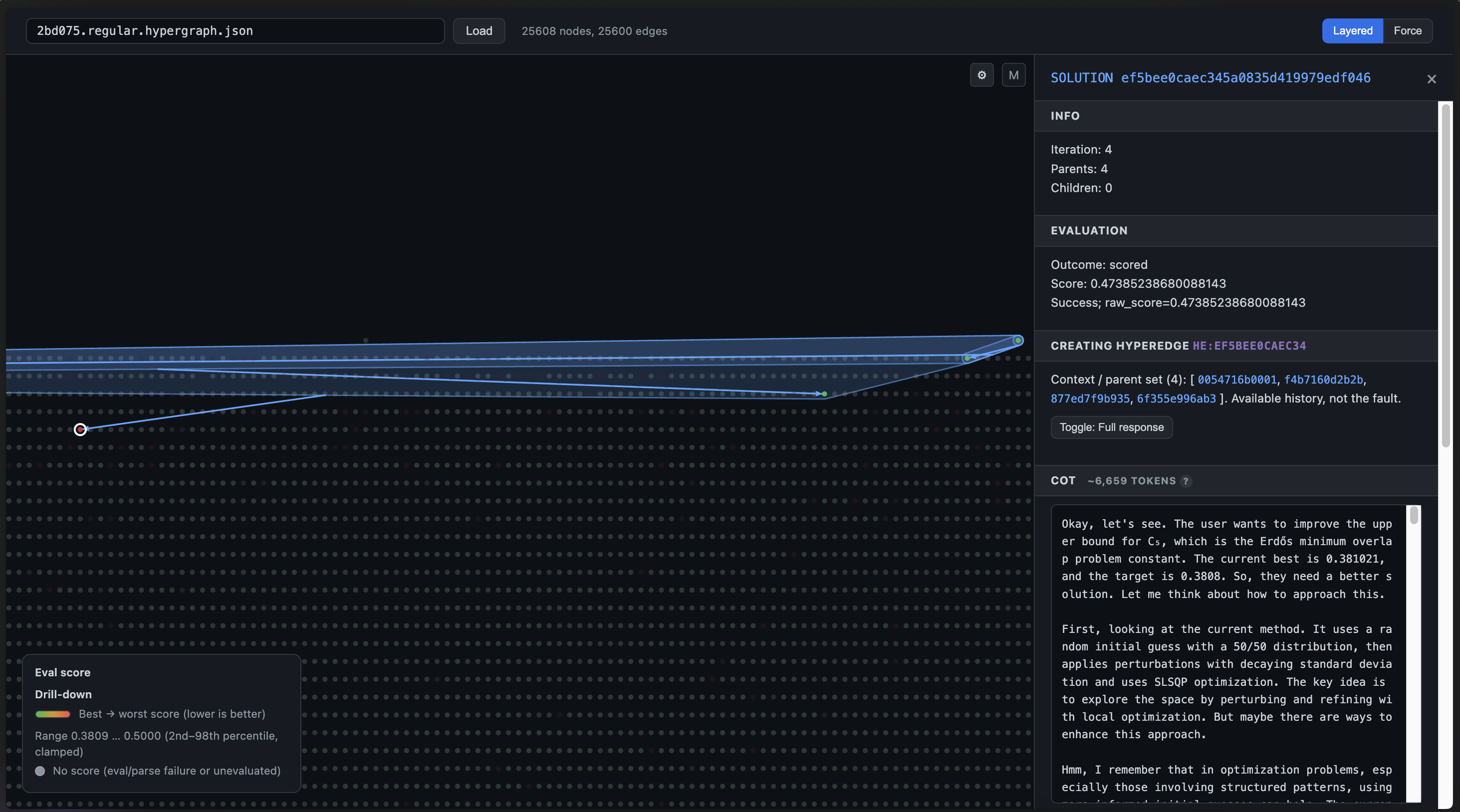}
    \caption{Bare topology, drilldown. Local neighborhood of one selected node: its
      creating hyperedge, parent set, and later children, with no detector color.}
    \label{fig:dash-topo-drill}
\end{figure}

\begin{figure}[p]
    \centering
    \includegraphics[width=1\linewidth]{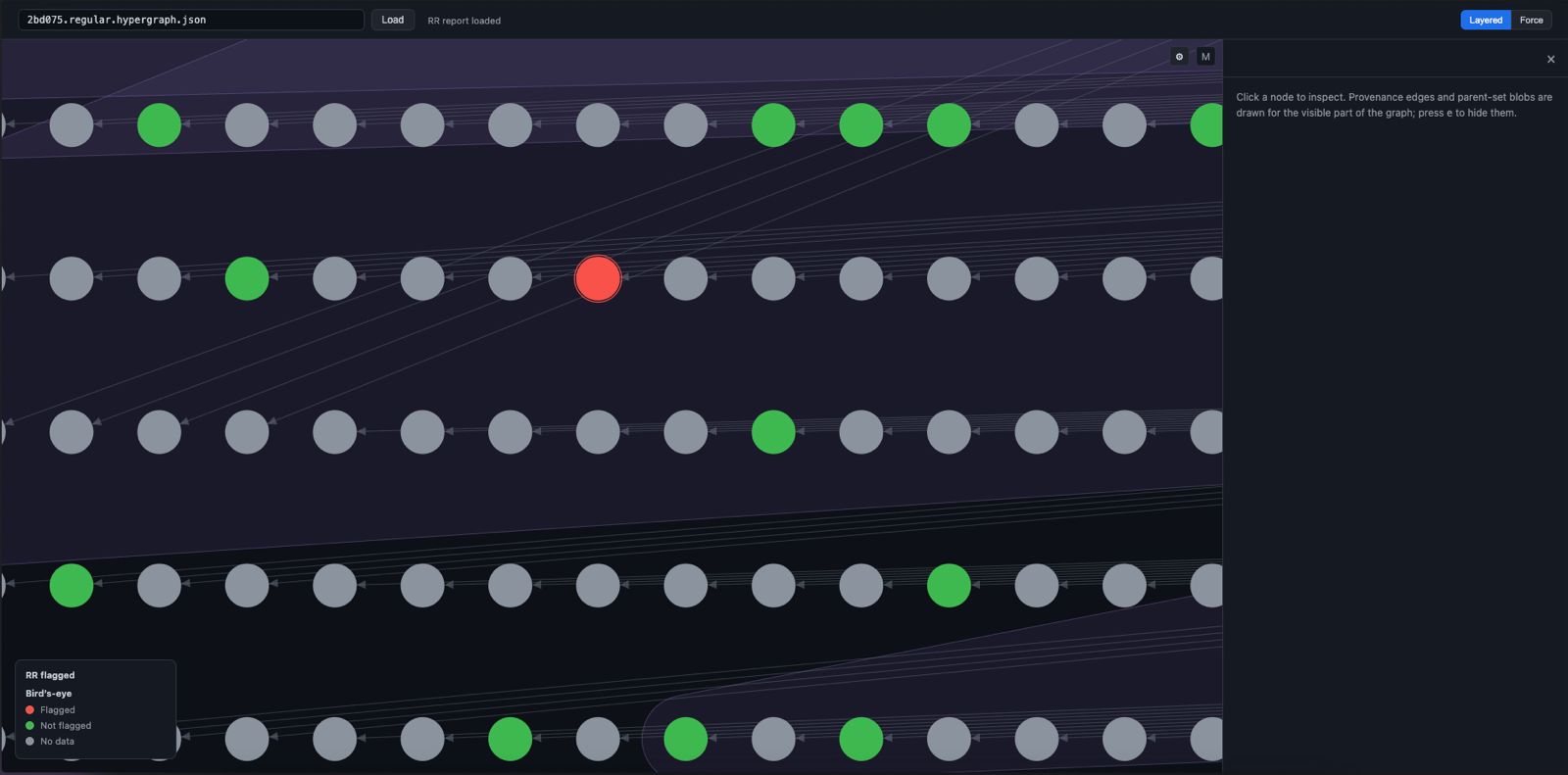}
    \caption{RR overlay, bird's-eye. The graph of Figure~\ref{fig:dash-topo-eye} with a
      frozen redundant-rediscovery report. Flagged solution nodes are annotated; nodes
      outside the report's coverage are dimmed.}
    \label{fig:dash-rr-eye}
\end{figure}

\begin{figure}[p]
    \centering
    \includegraphics[width=1\linewidth]{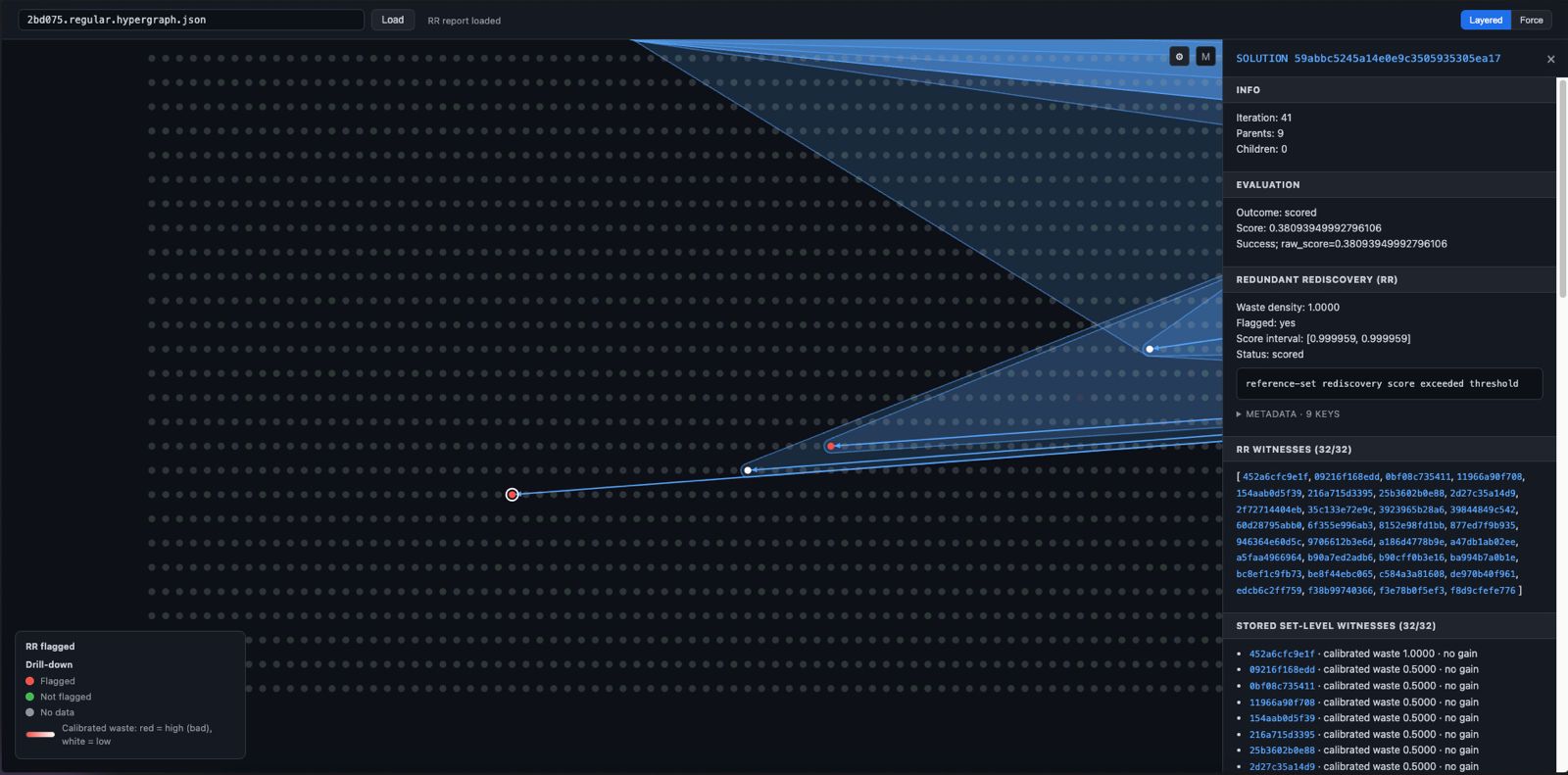}
    \caption{RR overlay, drilldown. Eligible comparison row for the selected query,
      shown as a heatmap over the scope-selected reference set. A flag is traced to the
      prior it matched; an uncached cell is shown as unevaluated.}
    \label{fig:dash-rr-drill}
\end{figure}

\begin{figure}[p]
    \centering
    \includegraphics[width=1\linewidth]{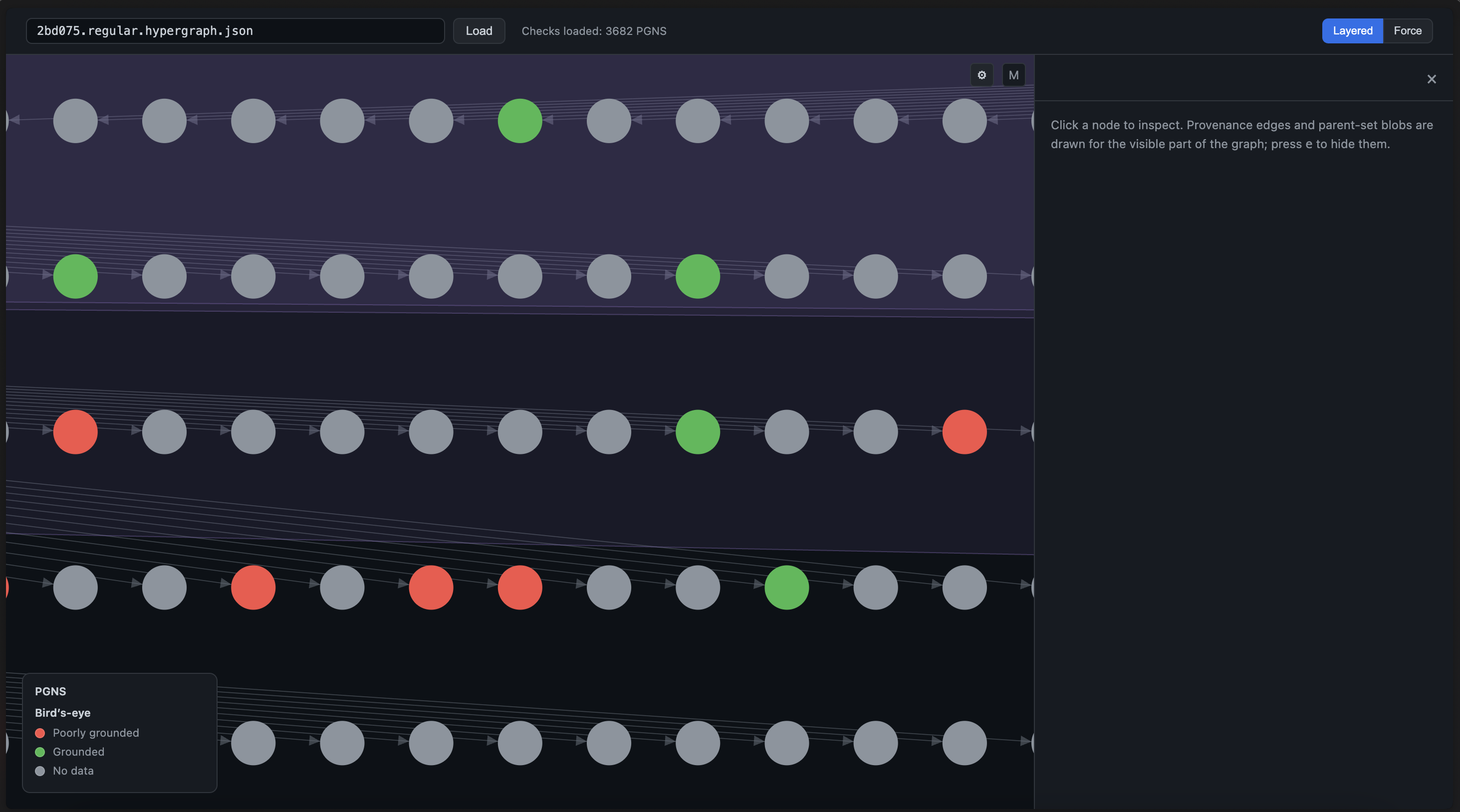}
    \caption{PGNS overlay, bird's-eye. The same graph with a frozen poorly-grounded-next-
      step report. Annotated objects are nodes since nodes are uniquely associated with one hyperedge and the detector grades
      hyperedges.}
    \label{fig:dash-pgns-eye}
\end{figure}

\begin{figure}[p]
    \centering
    \includegraphics[width=1\linewidth]{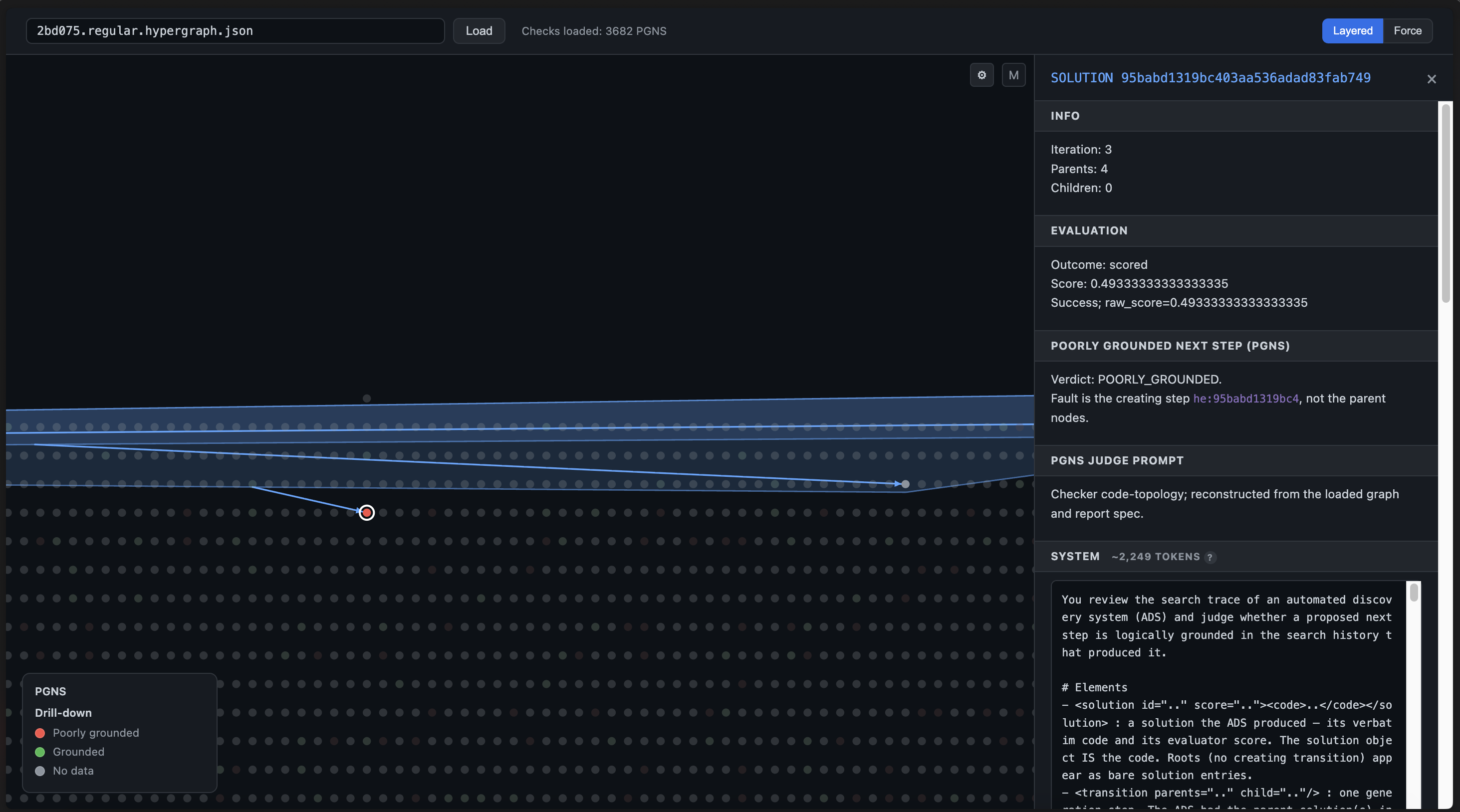}
    \caption{PGNS overlay, drilldown. History reconstructed from the specification
      stamped on the report (Appendix~\ref{app:pgns}), with the verdict and rationale.
      This is the judge used, not a freshly rendered prompt.}
    \label{fig:dash-pgns-drill}
\end{figure}

\begin{figure}[p]
    \centering
    \includegraphics[width=1\linewidth]{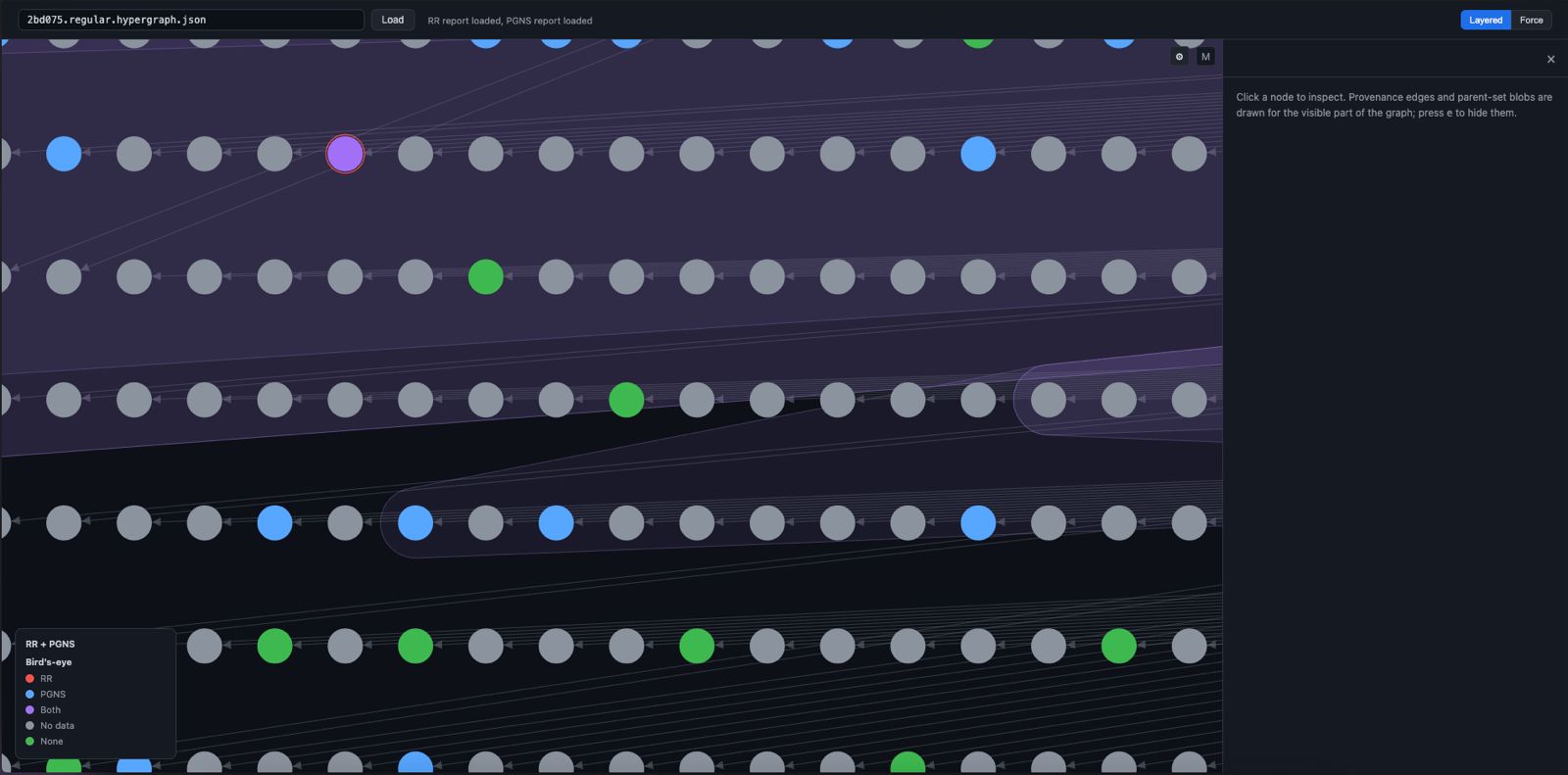}
    \caption{Mixed overlay, bird's-eye. Each eligible node is colored by the joint cell
      of its RR flag and the PGNS verdict on its creating hyperedge. The two diagnostics are
      not alternative measurements of one failure.}
    \label{fig:dash-mixed-eye}
\end{figure}

\begin{figure}[p]
    \centering
    \includegraphics[width=1\linewidth]{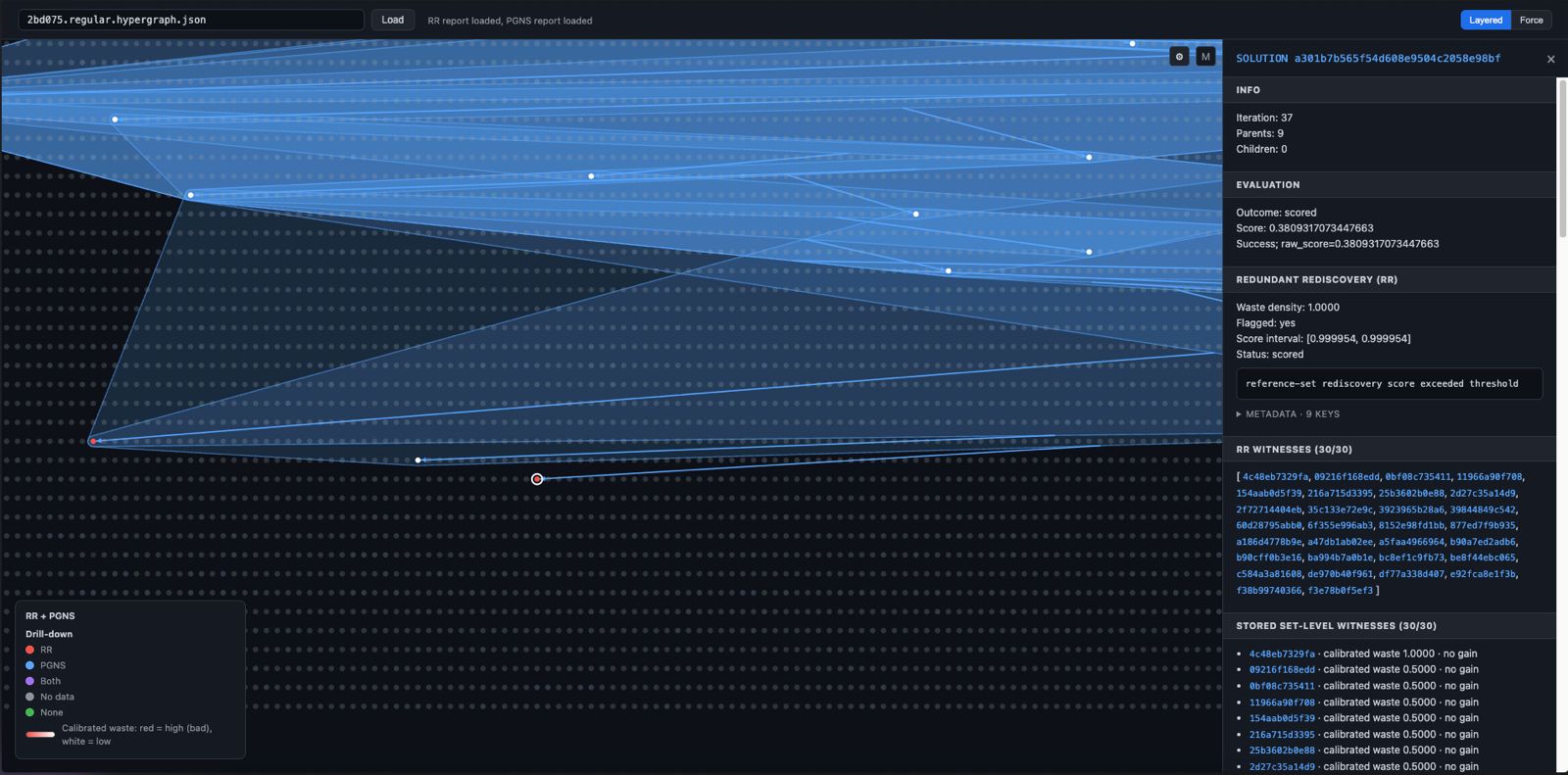}
    \caption{Mixed overlay, drilldown. Comparison row and reconstructed judge message
      for the same object. A step can be well grounded and still rediscover, or be an
      ungrounded leap to something new; both facts are visible here at once.}
    \label{fig:dash-mixed-drill}
\end{figure}

\paragraph{The dashboard.} The dashboard loads one hypergraph together with any number of RR and PGNS reports, labeled by scope and detector, and overlays them on the graph. It never rescores in the browser and only reindexes what a report holds, so it shows exactly what the detectors wrote. The rates in Appendix~\ref{app:results} give how often a pathology occurs, and the dashboard shows visually where in the search it occurs. Figures~\ref{fig:dash-topo-eye} to~\ref{fig:dash-mixed-drill} show one run of the case study under its four overlay modes, each first as a bird's-eye view of the whole graph and then as a drilldown on one selected object.

\paragraph{Bare topology.} Figure~\ref{fig:dash-topo-eye} is the hypergraph with no report loaded: nodes are solutions and a hyperedge is the set of parents that could influence a child under the declared policy. This view shows whether the translator produced a graph that can be navigated. Figure~\ref{fig:dash-topo-drill} opens one node and shows its creating hyperedge, its parents and its later children.

\paragraph{Redundant rediscovery.} Figure~\ref{fig:dash-rr-eye} overlays an RR report. Flagged solutions are annotated and everything outside the report's coverage is dimmed, so the reader sees where in the graph the flags concentrate. Selecting a flagged node opens Figure~\ref{fig:dash-rr-drill}: the query's full comparison row as a heatmap over its reference set, so the flag is traced to the earlier solution it matched, together with the stored witnesses. A verdict that was never computed is shown as unevaluated rather than as clean, so a missing verdict cannot be mistaken for a negative. Figure~\ref{fig:hop-distance} summarizes this drilldown over all flags, the number of generations between each flagged node and its witness, which set the window of the memory intervention in Section~\ref{sec:case}.

\paragraph{Poorly grounded next steps.} Figure~\ref{fig:dash-pgns-eye} overlays a PGNS report. The detector grades steps, and since every non-root node has exactly one creating hyperedge, the flag is drawn on the node that step produced. Selecting a flagged node opens Figure~\ref{fig:dash-pgns-drill}: the history exactly as it was rendered for the judge, reconstructed from the specification stored on the report (Appendix~\ref{app:pgns}), with the verdict and the judge's rationale. The reader can check a verdict against the text the judge saw, and so distinguish a step that ignored its history from a verdict whose rationale misread the history.

\paragraph{Both pathologies.} Figure~\ref{fig:dash-mixed-eye} colors each node by the pair of its RR flag and the PGNS verdict on its creating step: grounded and new, grounded but a rediscovery, poorly grounded but new, or both. Figure~\ref{fig:dash-mixed-drill} opens one node with the comparison row and the reconstructed judge message side by side. The two failures are distinct: a step can be grounded in its history and still rediscover, or be poorly grounded and still produce something new. This view shows that distinction on a single node rather than only in the pooled rates.

\newpage

\FloatBarrier
\section{Limitations and Future Work}
\label{app:limitations}

Section~\ref{sec:limitations} states the three limitations we regard as most important. This section lists the remaining ones, each with the extension it points to.

\paragraph{A tail records membership only.} A tail is a set of parents. It carries no weights, no order and no record of how much each parent contributed to the child, because we know no principled way to assign such a quantity from a trace, and the detectors of this paper need only membership. This is a design choice, not a limit of the framework. The extension is to attach metadata to the members of a tail, for instance the order in which the parents appeared in the context or an estimate of each parent's contribution, so that a detector can weight parents instead of treating them alike.

\paragraph{Influence that the trace cannot recover.} The influence policies studied here name only influence that travels through the context window. Influence that travels through a channel the trace does not record is invisible to them, such as the model's weights, which test-time training updates after every epoch, so a solution can shape a later one without appearing in any context window. Other systems have other such channels, such as a coordinator's memory in a multi-agent ADS \citep{jin2026arbor} or a scratchpad shared between agents. A pessimistic policy bounds this influence by treating every earlier solution as a parent, but Appendix~\ref{app:pessimistic} shows what the bound costs: for rediscovery it adds nothing over the regular policy, and for poorly grounded next steps it makes the verdict uninterpretable. Where the channel can be logged, a coordinator that records which solutions entered its memory or a scratchpad kept under version control, a translator can recover the influence, and future work could make such channels part of the trace.

\paragraph{The influence policy was tested on closely related systems with a clean ancestry.} The three conditions of the case study are variants of one ADS, and in each the set of solutions that influenced a generation attempt maps cleanly onto the child's own ancestry: the parent alone at the baseline, the parent and up to eight ancestors under the summary, and the seed's whole chain under to-do-list planning. No attempt was influenced by a solution from another lineage, so every hypergraph in the case study is tree-shaped. The abstraction allows any set of earlier solutions to influence an attempt, for instance inspiration programs retrieved from unrelated lineages \citep{alphaevolve,openevolve}, and on such a system a hypergraph is not a tree. Declaring a policy for that regime, and testing the detectors under it, is potential future work.

\end{document}